\pdfoutput=1
\documentclass{article}

\PassOptionsToPackage{numbers}{natbib}
\usepackage[dblblindworkshop, final]{neurips_2026}

\usepackage[utf8]{inputenc} 
\usepackage[T1]{fontenc}    
\usepackage{hyperref}       
\usepackage{url}            
\usepackage{booktabs}       
\usepackage{amsfonts}       
\usepackage{nicefrac}       
\usepackage{microtype}      
\usepackage{xcolor}         
\usepackage{amsmath}
\usepackage{amssymb}
\usepackage{mathtools}
\usepackage{amsthm}
\usepackage[capitalize,noabbrev]{cleveref}
\usepackage{algorithm}
\usepackage{algpseudocode}
\usepackage{graphicx}
\usepackage{subcaption}
\usepackage{multirow}
\usepackage{adjustbox}
\usepackage{enumitem}
\usepackage{float}

\theoremstyle{plain}
\newtheorem{theorem}{Theorem}[section]

\theoremstyle{definition}

\theoremstyle{remark}

\title{Correcting Errors, Correctly: Certified Robustness for \\ Error-Correcting Output Codes}
\workshoptitle{TAE (Trust-AI-Eval): Can We Trust AI Evaluation?}

\author{%
  Shijie Liu$^{1\star}$, Tansu Alpcan$^{1}$, Christopher Leckie$^{2}$, Sarah Erfani$^{2}$ \\
  $^{1}$Department of Electrical and Electronic Engineering \\
  University of Melbourne, Melbourne, Australia \\
  $^{2}$School of Computing and Information Systems \\
  University of Melbourne, Melbourne, Australia \\
  $^{\star}$\texttt{jason.liu.9825@gmail.com}
}

\begin{document}

\maketitle

\begin{abstract}
  Error-Correcting Output Codes (ECOC) provide a general foundation for robust structured output encoding, leveraging coding-theoretic redundancy to map class labels into structured codewords rather than fragile one-hot encodings. While this robust encoding paradigm enhances empirical defense in deep learning, it remains a heuristic defense susceptible to adaptive adversaries, and to date no formal certification guarantee exists. We bridge this gap by presenting the first certified robustness framework for ECOC-based models. Leveraging per-bit certification and decoding-aware analysis, we derive closed-form robustness bounds for both hard and soft decoding schemes, enabling efficient and scalable certification for structured multi-class outputs. Extensive experiments show that our approach consistently certifies larger radii and higher certifiable coverage than standard certification of the same model, while significantly increasing resistance to adaptive adversarial attacks. These results establish robust structured output encoding as a principled, verifiable foundation for certified multi-class prediction.
\end{abstract}

\section{Introduction}

Error-Correcting Output Codes (ECOC)~\cite{dietterich1994solving} originated in coding theory as a foundational mechanism for ensuring reliable data transmission over noisy communication channels. When applied to machine learning, ECOC offers a principled paradigm for \emph{robust structured output encoding} as an alternative to standard one-hot classification. While one-hot encoding represents classes via standard basis vectors with trivial separation ($d_{\min} = 2$), robust encoding maps each class label to a unique, redundant binary codeword from a codebook $M \in \{\pm 1\}^{K \times m}$ ($m > K$). A neural network outputs continuous representations for these code bits, with classification performed by assigning the input to the nearest valid codeword. This robust encoding paradigm~\cite{deng2010applying,verma2019error,song2021error,yu2023cola} introduces structural error tolerance: just as a corrupted message can be reconstructed despite transmission noise, an error-correcting model can recover the correct class prediction even if multiple output bits are corrupted or mispredicted.

Due to this intrinsic error resilience, robust output encoding has been widely adopted to defend deep neural networks against adversarial attacks, where imperceptible input perturbations induce incorrect predictions~\cite{goodfellow2015explaining, eykholt2018robust, zou2023universal, yang2024adversarial}. Empirical studies have shown that ECOC-based architectures confer enhanced robustness across diverse vision benchmarks~\cite{verma2019error, song2021error, yu2023cola}. The intuition is that an adversary must simultaneously flip multiple output bits to traverse the minimum Hamming distance $d_{\min}$ between codewords. However, this defense has remained strictly heuristic: recent work~\cite{zhang2020challenging, philippon2023improved, tramer2020adaptive} demonstrates that ECOC classifiers remain vulnerable to targeted attacks specifically designed to exploit codebook geometry. Without formal verification, empirical resilience can often be bypassed by stronger or adaptive optimization attacks.

This highlights the critical need for \emph{certified robustness}, which provides provable guarantees that predictions remain invariant within a bounded perturbation set (e.g., an $\ell_2$ ball of radius $R$). While certified defenses---notably \emph{randomized smoothing}~\cite{cohen2019certified,lecuyer2019certified,salman2019provably,gowal2018effectiveness}---have succeeded for standard classifiers, they cannot be directly applied to ECOC models. Existing certification frameworks inherently assume flat probability distributions (such as softmax outputs over classes) and fail to account for the combinatorial, two-stage decoding process of ECOC inference. Consequently, despite the theoretical promise of robust structured encodings for error tolerance, there is currently no framework to formally certify the adversarial robustness of error-correcting neural classifiers.

\begin{figure*}[t]
  \centering
  \includegraphics[width=1.0\linewidth]{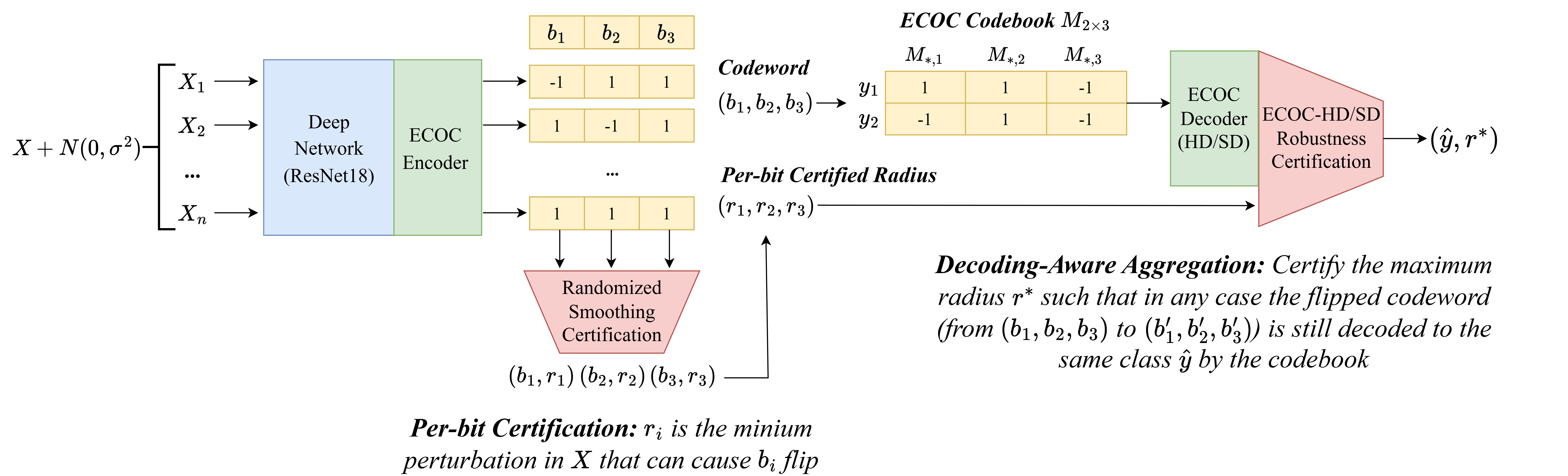}
  \caption{
    Overview of the ECOC classification pipeline and our certified robustness framework. The encoder maps an input $x$ to $m$ latent bit predictions $z_j(x)$, decoded via hard decoding (Hamming distance) or soft decoding (inner product) to determine predicted class $\hat{y}$. Our certification method derives per-bit robustness guarantees and aggregates them through the codebook structure to establish provable, decoding-aware certified radii $R^*$ for multi-class prediction.
  }
  \label{fig:certification}
\end{figure*}

This paper bridges this gap by introducing the first \emph{certified robustness framework} tailored for robust structured output encodings. Unlike standard classification where a single prediction vector is certified, ECOC presents a unique structural challenge: the final class decision is produced through the collective interaction of $m$ correlated binary bit predictions. To address this, we introduce a \emph{per-bit certification} paradigm that evaluates the stability of each individual bit independently via randomized smoothing or median regression. We then establish a \emph{decoding-aware aggregation} theory that maps local bit-level guarantees to a rigorous global certified radius for the overall classifier. Our formulation explicitly integrates codebook distance properties and decoding geometry, establishing closed-form certified bounds for both hard and soft decoding schemes. In summary, our key contributions are:
\begin{itemize}[leftmargin=*, noitemsep, topsep=0pt]
  \item We formulate the first certified robustness framework for ECOC-based neural classifiers, providing formal, instance-wise provable guarantees against $\ell_2$-bounded adversarial perturbations.
  \item We derive closed-form certification bounds and efficient aggregation algorithms for both hard decoding (ECOC-HD) and soft decoding (ECOC-SD), guaranteeing polynomial-time verification.
  \item We evaluate our framework across five benchmark datasets (MNIST, FMNIST, CIFAR-10, CIFAR-100, Tiny-ImageNet) and two backbones (ResNet-18, ResNet-50). Our approach consistently yields substantially larger certified radii and higher certifiable coverage than standard baselines, while simultaneously demonstrating superior resistance to empirical and targeted ECOC attacks.
\end{itemize}

\section{Certified Robustness Framework for ECOC}
\label{sec:Certified Robustness Framework for ECOC}

\paragraph{Problem Formulation.}
We consider supervised multi-class classification where an input $x \in \mathbb{R}^d$ belongs to a class $y \in [K] := \{1, \dots, K\}$. In ECOC, each class $k \in [K]$ is assigned a distinct binary codeword $M_{k,*} \in \{\pm 1\}^m$ from a predefined codebook $M \in \{\pm 1\}^{K \times m}$. While standard one-hot classification is a trivial special case where $M = I_K$ ($d_{\min} = 2$), robust output encodings employ $m > K$ to provide distance redundancy $d_{\min} \gg 2$. The model $f: \mathbb{R}^d \to [K]$ is decomposed into an encoder $z: \mathbb{R}^d \to \mathbb{R}^m$ producing continuous latent features $z(x) = [z_1(x), \dots, z_m(x)]^\top$, and a decoder $d: \mathbb{R}^m \to [K]$ such that $\hat{y} = f(x) = d(z(x))$. We study two canonical decoding schemes:
\begin{itemize}[leftmargin=*, noitemsep, topsep=0pt]
  \item \textbf{Hard Decoding (HD):} Each bit is binarized by sign, $\mathbf{b}_j(x) := \mathrm{sign}(z_j(x)) \in \{\pm 1\}$, and the predicted class maximizes codeword correlation (minimal Hamming distance):
        \(
          \hat{y} = \arg\max_{k \in [K]} \mathbf{b}(x)^\top M_{k,*}.
        \)
  \item \textbf{Soft Decoding (SD):} Each bit provides a continuous confidence alignment $p_j(x) := \tanh(z_j(x)) \in [-1, 1]$, and classes are scored by correlation:
        \(
          \hat{y} = \arg\max_{k \in [K]} \sum_{j=1}^m p_j(x) M_{k,j}.
        \)
\end{itemize}
Under a white-box adversary constrained by an $\ell_2$ ball $B(x, \epsilon) := \{x' \in \mathbb{R}^d \mid \|x' - x\|_2 \le \epsilon\}$, our objective is to compute an instance-specific certified radius $R^* > 0$ such that $f(x') = f(x)$ for all $x' \in B(x, R^*)$.

\subsection{Certified Robustness for Hard-Codeword Decoding}
Under hard decoding, misclassification occurs when perturbations flip enough bits such that a competing class codeword achieves a higher correlation than $M_{\hat{y},*}$. By viewing each bit as an independent binary classifier $h_j(x) = \mathrm{sign}(z_j(x))$, we obtain per-bit certified radii $r_j$ via randomized smoothing~\cite{cohen2019certified}, ensuring $\mathrm{sign}(z_j(x')) = \mathrm{sign}(z_j(x))$ for all $\|x'-x\|_2 \le r_j$.

\begin{figure*}[!t]
  \centering
  \begin{subcaptionbox}{MNIST\label{fig:main_mnist}}[0.24\textwidth]
    {\includegraphics[width=\linewidth]{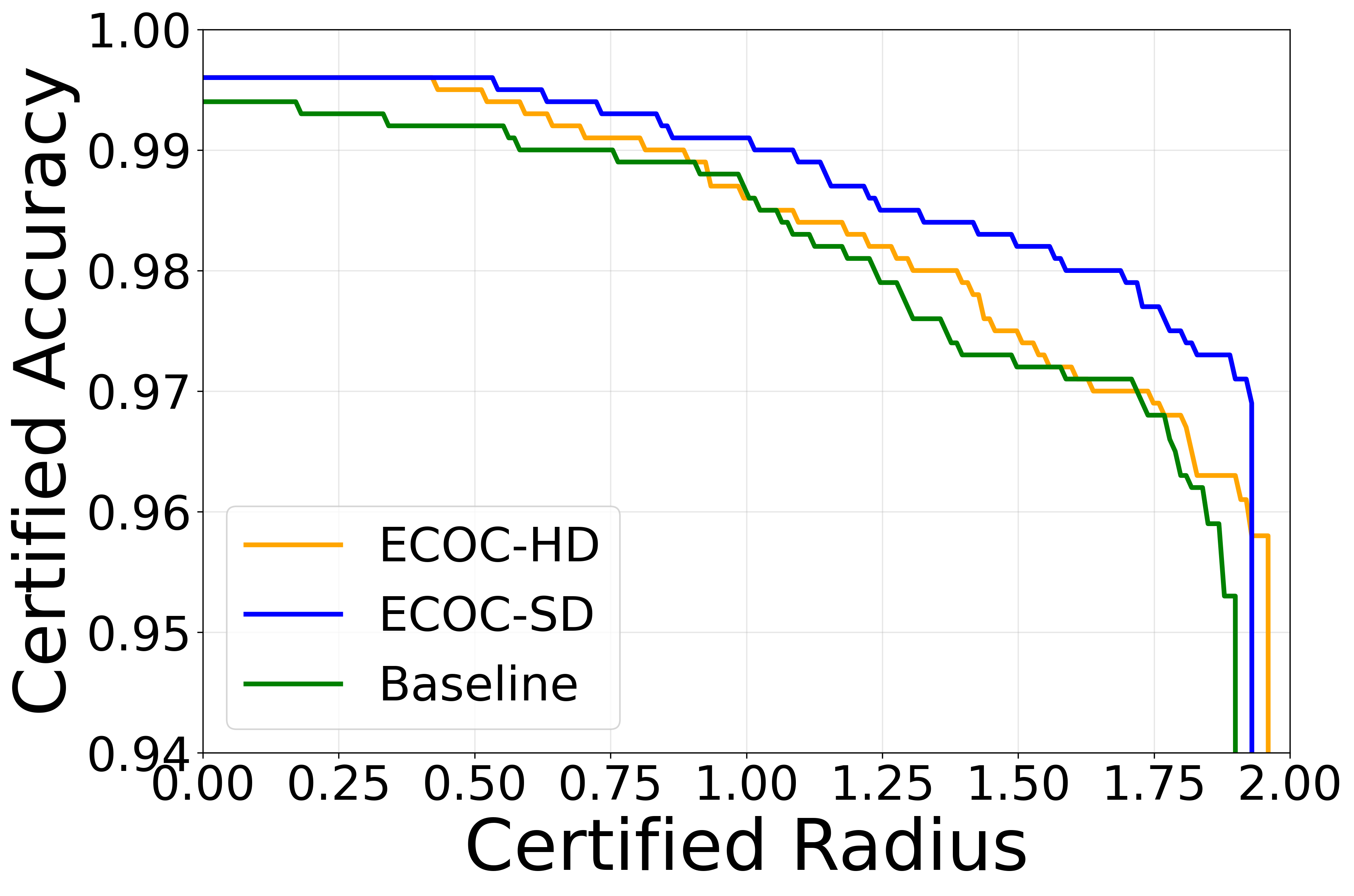}}
  \end{subcaptionbox}
  \begin{subcaptionbox}{FMNIST\label{fig:main_fmnist}}[0.24\textwidth]
    {\includegraphics[width=\linewidth]{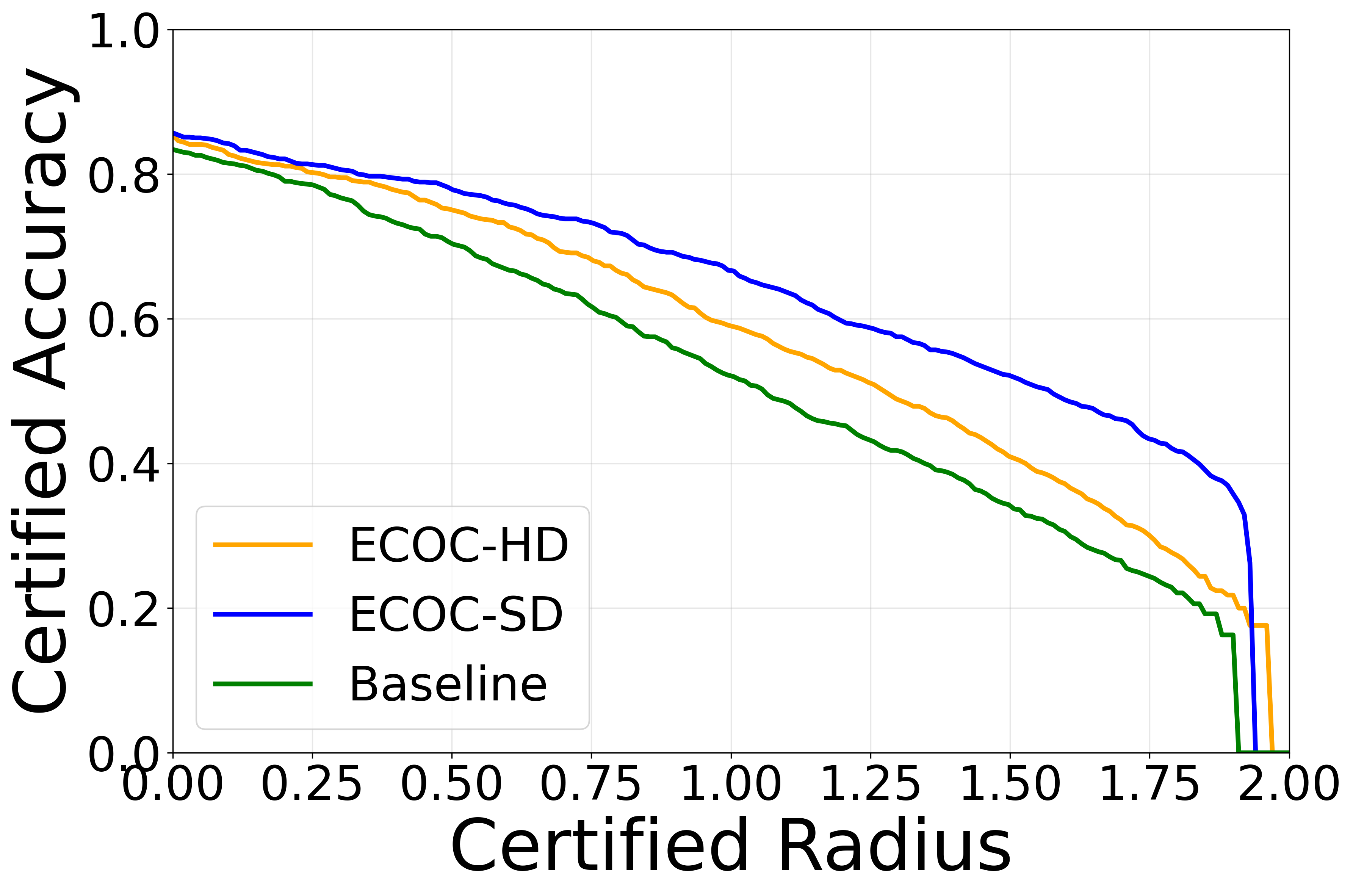}}
  \end{subcaptionbox}
  \begin{subcaptionbox}{CIFAR-10\label{fig:main_cifar10}}[0.24\textwidth]
    {\includegraphics[width=\linewidth]{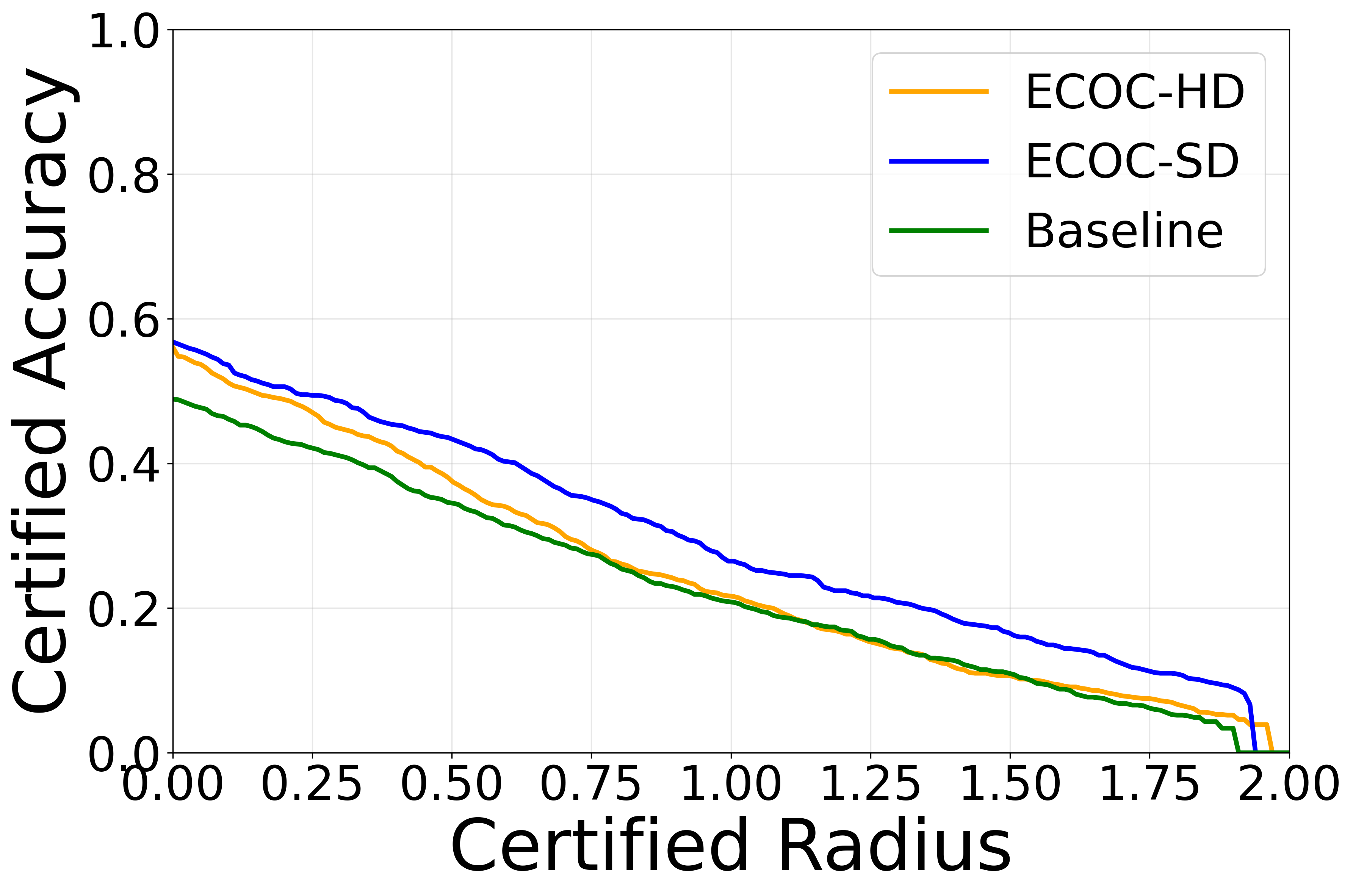}}
  \end{subcaptionbox}
  \begin{subcaptionbox}{CIFAR-100\label{fig:main_cifar100}}[0.24\textwidth]
    {\includegraphics[width=\linewidth]{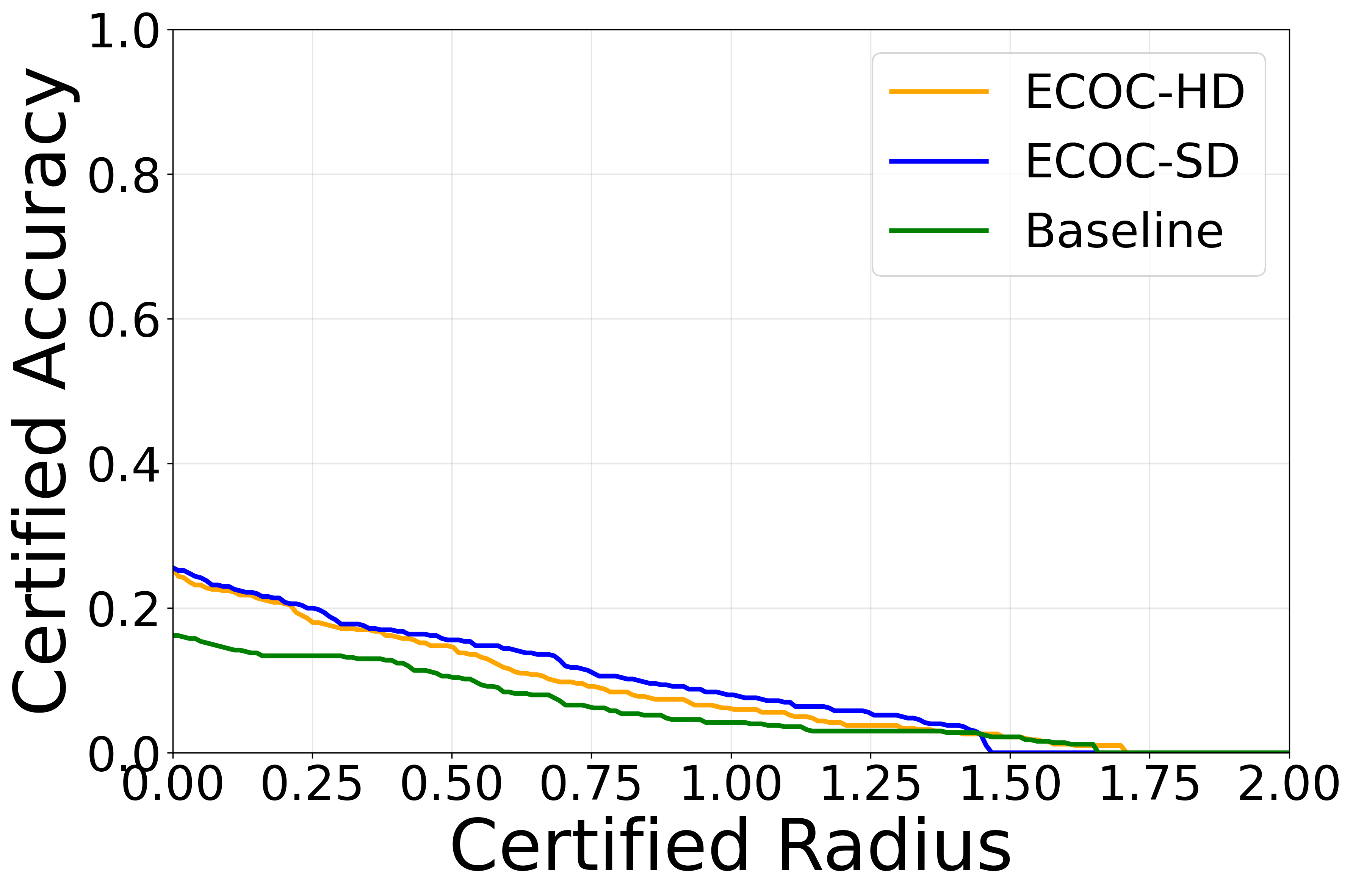}}
  \end{subcaptionbox}
  \caption{Certified accuracy curves (ResNet-18) for \emph{ECOC-HD}, \emph{ECOC-SD}, and the \emph{Baseline}~\cite{cohen2019certified} across four datasets under smoothing noise $\sigma = 0.5$. ECOC-based certification consistently maintains higher certified accuracy across all radii.}
  \label{fig:main_results}
\end{figure*}

\begin{theorem}[Certified Robustness for ECOC-HD]
  \label{the:hd}
  Let $f(x) = \arg\max_{k \in [K]} \mathbf{b}(x)^\top M_{k,*}$ with $\mathbf{b}_j(x) = \mathrm{sign}(z_j(x))$. Assume each bit $j \in [m]$ admits a certified radius $r_j > 0$ such that $\mathrm{sign}(z_j(x')) = \mathbf{b}_j(x)$ for all $\|x' - x\|_2 \le r_j$.
  Then for predicted label $\hat{y} = f(x)$, the classifier is certifiably robust within radius
  \(
    R^* = \min_{k \ne \hat{y}} R_k,
  \)
  where $R_k := \min \{ \max_{j \in \mathcal{J}} r_j \mid \mathcal{J} \subseteq \mathcal{C}_k, \sum_{j \in \mathcal{J}} \delta_j^{(k)} \ge s_k \}$, with initial score margin $s_k := \mathbf{b}(x)^\top ( M_{\hat{y},*} - M_{k,*} )$, per-bit flip margin reduction $\delta_j^{(k)} := 2 \mathbf{b}_j(x) (M_{\hat{y},j} - M_{k,j})$, and critical bit set $\mathcal{C}_k := \{j \in [m] \mid \delta_j^{(k)} > 0 \}$.
\end{theorem}
\begin{proof}[Proof sketch]
  An adversary with perturbation norm $r$ can only flip bits with $r_j \le r$. For each competing class $k \ne \hat{y}$, score margin $s_k$ must be reduced by at least $s_k$ to alter the prediction. Sorting critical bits $j \in \mathcal{C}_k$ in ascending order of $r_j$ yields the minimal radius $R_k$ required to flip to class $k$. Taking the minimum across all $k \ne \hat{y}$ gives $R^*$. Full proof is in \Cref{app:proof_hd}.
\end{proof}

\subsection{Certified Robustness for Soft-Codeword Decoding}
In soft decoding, perturbations alter continuous alignment scores $p_j(x) \in [-1, 1]$. For any perturbation radius $r$, let $[\underline{\tau}_j(r), \overline{\tau}_j(r)]$ denote the certified interval of bit $j$ obtained via median smoothing~\cite{chiang2020detection}, such that $p_j(x') \in [\underline{\tau}_j(r), \overline{\tau}_j(r)]$ for all $\|x'-x\|_2 \le r$.

\begin{theorem}[Certified Robustness for ECOC-SD]
  \label{the:sd}
  Let $f(x) = \arg\max_k P_k(x)$ with $P_k(x) = \sum_{j=1}^m p_j(x) M_{k,j}$. Suppose each bit $j \in [m]$ satisfies certified interval $p_j(x') \in [\underline{\tau}_j(r), \overline{\tau}_j(r)]$ for all $\|x' - x\|_2 \le r$. Then the classifier is certifiably robust within radius
  \(
    R^* = \max \{ r > 0 \mid \underline{P}_{\hat{y}}(x, r) > \max_{k \ne \hat{y}} \overline{P}_k(x, r) \},
  \)
  where worst-case score bounds are $\underline{P}_{\hat{y}}(x, r) = \sum_{j=1}^m M_{\hat{y},j} \cdot [ \underline{\tau}_j(r) \mathbf{1}_{\{M_{\hat{y},j}=+1\}} + \overline{\tau}_j(r) \mathbf{1}_{\{M_{\hat{y},j}=-1\}} ]$ and $\overline{P}_k(x, r) = \sum_{j=1}^m M_{k,j} \cdot [ \overline{\tau}_j(r) \mathbf{1}_{\{M_{k,j}=+1\}} + \underline{\tau}_j(r) \mathbf{1}_{\{M_{k,j}=-1\}} ]$.
\end{theorem}
\begin{proof}[Proof sketch]
  Under perturbation radius $r$, the adversary minimizes true class score $\underline{P}_{\hat{y}}(x, r)$ and maximizes competing class scores $\overline{P}_k(x, r)$ by driving each bit to its worst-case interval endpoint. Prediction invariance is guaranteed as long as $\underline{P}_{\hat{y}}(x, r) > \max_{k \ne \hat{y}} \overline{P}_k(x, r)$. Full proof is in \Cref{app:proof_sd}.
\end{proof}

\paragraph{Algorithm Implementation and Complexity.}
For ECOC-HD, we certify the sign of each bit $z_j(x)$ using standard randomized smoothing~\cite{cohen2019certified} with Clopper-Pearson confidence bounds, and compute $R^*$ by sorting per-bit radii. For ECOC-SD, median smoothing~\cite{chiang2020detection} provides certified intervals, and $R^*$ is determined via binary search over $r$. A Bonferroni correction with failure rate $\alpha/m$ per bit ensures an overall joint confidence of at least $1-\alpha$. The aggregation stage requires only $O(T_{\text{search}} \cdot K \cdot m)$ operations, which is negligible compared to the Monte Carlo network sampling cost $O(N \cdot T_{\text{net}})$. Full pseudocode and complexity proofs are provided in \Cref{app:algorithms} and \Cref{app:complexity}.

\section{Experiments}

\begin{table*}[!t]
  \centering
  \begin{minipage}[t]{0.47\textwidth}
    \centering
    \adjustbox{width=\textwidth}{
      \begin{tabular}{l l c c c}
        \toprule
        \textbf{Dataset} & \textbf{Method} & \textbf{Mean $R$} & \textbf{Max $R$} & \textbf{Cert.\%} \\
        \midrule
        \multirow{3}{*}{MNIST}
                         & ECOC-HD         & 1.932              & 1.963             & 99.6\%            \\
                         & ECOC-SD         & 1.910              & 1.932             & 99.6\%            \\
                         & Baseline        & 1.873              & 1.906             & 99.4\%            \\
        \midrule
        \multirow{3}{*}{FMNIST}
                         & ECOC-HD         & 1.132              & 1.963             & 84.8\%            \\
                         & ECOC-SD         & 1.257              & 1.932             & 85.6\%            \\
                         & Baseline        & 1.017              & 1.906             & 83.4\%            \\
        \midrule
        \multirow{3}{*}{CIFAR-10}
                         & ECOC-HD         & 0.489              & 1.963             & 55.0\%            \\
                         & ECOC-SD         & 0.584              & 1.932             & 56.7\%            \\
                         & Baseline        & 0.453              & 1.906             & 48.9\%            \\
        \midrule
        \multirow{3}{*}{CIFAR-100}
                         & ECOC-HD         & 0.166              & 1.707             & 24.4\%            \\
                         & ECOC-SD         & 0.183              & 1.458             & 25.6\%            \\
                         & Baseline        & 0.118              & 1.657             & 16.2\%            \\
        \bottomrule
      \end{tabular}
    }
    \caption{Certified radius statistics (ResNet-18, $\sigma=0.5$).}
    \label{tab:radius_stats}
  \end{minipage}
  \hfill
  \begin{minipage}[t]{0.50\textwidth}
    \centering
    \adjustbox{width=\textwidth}{
      \begin{tabular}{@{}l|l|c|ccc@{}}
        \toprule
        \multirow{2}{*}{\textbf{Dataset}} & \multirow{2}{*}{\textbf{Method}} & \multirow{2}{*}{\textbf{Clean}} & \multicolumn{3}{c}{\textbf{Robust Acc.} ($\ell_2=1.0$)} \\ \cmidrule(l){4-6}
                                          &                                  &                                 & PGD             & C\&W            & ECOC-T         \\ \midrule
        \multirow{3}{*}{FMNIST}           & ECOC-HD                          & 91.94\%                         & 66.47\%         & 65.98\%         & 67.50\%        \\
                                          & ECOC-SD                          & 92.13\%                         & 78.05\%         & 74.64\%         & 73.92\%        \\
                                          & Baseline                         & 92.48\%                         & 65.87\%         & 63.63\%         & 63.63\%$^*$    \\ \midrule
        \multirow{3}{*}{CIFAR-10}         & ECOC-HD                          & 82.41\%                         & 35.19\%         & 33.47\%         & 29.27\%        \\
                                          & ECOC-SD                          & 83.53\%                         & 38.42\%         & 36.95\%         & 33.52\%        \\
                                          & Baseline                         & 84.30\%                         & 25.23\%         & 27.19\%         & 27.19\%$^*$    \\ \bottomrule
      \end{tabular}
    }
    \caption{Empirical robust accuracy (\%) under $\ell_2=1.0$ attacks ($^*$inapplicable to baseline; C\&W reported).}
    \label{tab:empirical_results}
  \end{minipage}
\end{table*}

\paragraph{Experimental Setup.}
We evaluate our framework on five standard vision benchmarks: MNIST~\cite{726791}, Fashion-MNIST (FMNIST)~\cite{xiao2017fashion}, CIFAR-10, CIFAR-100~\cite{krizhevsky2009learning}, and Tiny-ImageNet~\cite{le2015tiny}, using ResNet-18 and ResNet-50 backbones~\cite{he2016deep}. We employ Hadamard codebooks~\cite{dietterich1994solving} ($m \in \{16, \dots, 512\}$). As a primary baseline, standard randomized smoothing~\cite{cohen2019certified} is applied directly to the ECOC model with soft decoding, isolating the benefit of our decoding-aware certification from the representation itself. We use $N=10^5$ Monte Carlo samples, failure probability $\alpha=0.001$, and noise $\sigma \in \{0.1, 0.3, 0.5\}$. Full setup details are in \Cref{app:setup}.

\paragraph{Certified Robustness Evaluation.}
\Cref{fig:main_results} and \Cref{tab:radius_stats} present certified accuracy curves and radius statistics. Both ECOC-HD and ECOC-SD consistently achieve superior certified robustness over the baseline. On CIFAR-10, ECOC-SD raises the mean certified radius from 0.453 to 0.584 (+28.9\%) and certifiable coverage from 48.9\% to 56.7\%. On FMNIST, ECOC-SD improves mean radius from 1.017 to 1.257 (+23.6\%). On CIFAR-100, ECOC-SD increases certifiable coverage from 16.2\% to 25.6\% (+58.0\% relative gain), demonstrating that decoding-aware certification excels in complex multi-class settings. Overall, ECOC-SD provides the strongest guarantees by preserving fine-grained confidence information via continuous bit alignment bounds.

\paragraph{Empirical Adversarial Robustness.}
To verify that theoretical guarantees translate to empirical defense, we evaluate models against PGD~\cite{madry2017towards}, C\&W~\cite{carlini2017towards}, and codebook-targeted ECOC attacks~\cite{zhang2020challenging} with $\ell_2=1.0$ (\Cref{tab:empirical_results}). ECOC-SD outperforms the baseline by 12.18\% on FMNIST under PGD and by 13.19\% on CIFAR-10. Crucially, targeted ECOC attacks exhibit no enhanced effectiveness against our framework, confirming that decoding-aware certified models inherently neutralize codebook-targeted vulnerability. Additional empirical and ablation results are in \Cref{app:empirical,app:ablation,app:additional exps}.

\section{Conclusion}

We presented the first certified robustness framework for Error-Correcting Output Codes (ECOC), providing provable guarantees for both hard and soft decoding schemes. By combining per-bit certification with decoding-aware radius aggregation, our approach achieves closed-form certificates with minimal computational overhead. Extensive evaluations demonstrate that our framework consistently certifies larger radii and higher certifiable accuracy than standard smoothing baselines, while strengthening empirical defense against adaptive attacks. This establishes structured output encoding as a principled, scalable approach to certified multi-class robustness.

\clearpage
\newpage

\begin{ack}
  Sarah Monazam Erfani is in part supported by the Australian Research Council (ARC) Discovery Early Career Researcher Award (DECRA) DE220100680.
\end{ack}

\bibliographystyle{plain}
\bibliography{ref}


\appendix

\section{Background and Related Work}
\label{app:background}

\textbf{ECOC.}\quad ECOC~\cite{dietterich1994solving} originated in coding theory as a framework for reliable data transmission over noisy channels. It maps $K$ distinct messages to unique binary codewords of length $m$, forming a codebook $M \in \{\pm 1\}^{K \times m}$. Systematic redundancy ($m > K$) maximizes the minimum Hamming distance $d_{\min}$ between codeword pairs, enabling correction of up to $\lfloor (d_{\min}-1)/2 \rfloor$ bit errors. Several studies~\cite{verma2019error,song2021error} have shown that ECOC improves classification robustness through the error-tolerant codeword space and distributed class representation. However, this robustness remains heuristic and can be defeated by targeted perturbations~\cite{zhang2020challenging, philippon2023improved, tramer2020adaptive}.

\textbf{Certified Robustness.}\quad Deep learning models are vulnerable to adversarial attacks~\cite{szegedy2013intriguing,goodfellow2014explaining} such as PGD~\cite{madry2017towards} and C\&W~\cite{carlini2017towards}. While empirical defenses~\cite{madry2017towards,nie2022diffusion,tramer2017ensemble} lack formal guarantees, \emph{certified robustness} provides provable guarantees that predictions remain constant within bounded perturbation sets. \emph{Randomized smoothing}~\cite{cohen2019certified,salman2019provably} has become the dominant approach, certifying robustness within an $\ell_2$ radius $R = \frac{\sigma}{2}(\Phi^{-1}(p_A) - \Phi^{-1}(p_B))$ determined by top-two class probabilities. However, this framework assumes flat output spaces and cannot account for the combinatorial decoding of ECOC. To our knowledge, no prior work provides formal certification for ECOC models.

\section{Proofs of Main Theorems}
\label{app:proofs}

\subsection{Proof of \texorpdfstring{\Cref{the:hd}}{Theorem 2.1}}
\label{app:proof_hd}
\begin{proof}
  The hard decoding classifier chooses the label whose codeword is closest in Hamming distance to $\mathbf{b}(x)$. Equivalently, it selects the label $\hat{y}$ maximizing $\mathbf{b}(x)^\top M_{k,*}$.

  A change in prediction occurs only if some class $k \ne \hat{y}$ has a higher score than $\hat{y}$:
  \[
    \mathbf{b}(x')^\top M_{k,*} > \mathbf{b}(x')^\top M_{\hat{y},*}.
  \]
  Rewriting this:
  \[
    \mathbf{b}(x')^\top (M_{k,*} - M_{\hat{y},*}) > 0 \ \Leftrightarrow \ \mathbf{b}(x')^\top (M_{\hat{y},*} - M_{k,*}) < 0.
  \]
  We define the initial score margin between $\hat{y}$ and $k$ as:
  \[
    s_k := \mathbf{b}(x)^\top (M_{\hat{y},*} - M_{k,*}) > 0.
  \]
  Each bit flip from $b_j(x)$ to $-b_j(x)$ changes the margin by:
  \[
    \delta_j^{(k)} := 2 b_j(x) \cdot (M_{\hat{y},j} - M_{k,j}).
  \]
  Thus, flipping a set of bits $\mathcal{J}$ reduces the score margin by $\sum_{j \in \mathcal{J}} \delta_j^{(k)}$. To guarantee that prediction does not change under a perturbation of radius $r$, we must ensure that not enough bits can be flipped to reduce the score margin below zero. Each bit $j$ is protected up to radius $r_j$, and a perturbation of norm $r$ can only flip bits $j$ with $r_j \le r$.

  To certify robustness, we identify the minimal subset $\mathcal{J}_k \subseteq \mathcal{C}_k$ of vulnerable bits such that their cumulative margin reduction exceeds $s_k$. The maximal $r_j$ in this subset defines the minimal radius $R_k$ required to potentially cause misclassification to class $k$. Taking the worst case across all $k \ne \hat{y}$ gives the certified radius:
  \[
    R^* = \min_{k \ne \hat{y}} R_k.
  \]
\end{proof}

\subsection{Proof of \texorpdfstring{\Cref{the:sd}}{Theorem 2.2}}
\label{app:proof_sd}
\begin{proof}
  Given the certified interval for each bit \( p_j(x') \in [\underline{\tau}_j(r), \overline{\tau}_j(r)] \), we consider the worst-case scenario for the classifier under any perturbation \( x' \in B(x, r) \). To preserve the prediction \( \hat{y} \), the worst-case lower bound of its score must remain higher than the worst-case upper bound of every competing class.

  For the true label \( \hat{y} \), the worst-case score occurs when each term \( p_j(x') \) moves in the direction opposite to \( M_{\hat{y},j} \), i.e.,
  \[
    \underline{P}_{\hat{y}}(x, r) = \sum_{j=1}^m M_{\hat{y},j} \cdot
    \begin{cases}
      \underline{\tau}_j(r), & \text{if } M_{\hat{y},j} = +1, \\
      \overline{\tau}_j(r),  & \text{if } M_{\hat{y},j} = -1.
    \end{cases}
  \]

  Similarly, for any class \( k \ne \hat{y} \), the adversary maximizes \( P_k(x') \) by aligning each \( p_j(x') \) with \( M_{k,j} \), yielding
  \[
    \overline{P}_k(x, r) = \sum_{j=1}^m M_{k,j} \cdot
    \begin{cases}
      \overline{\tau}_j(r),  & \text{if } M_{k,j} = +1, \\
      \underline{\tau}_j(r), & \text{if } M_{k,j} = -1.
    \end{cases}
  \]

  Robustness is guaranteed as long as \( \underline{P}_{\hat{y}}(x, r) > \overline{P}_k(x, r) \) for all \( k \ne \hat{y} \). The largest such radius \( r \) gives the certified robustness:
  \[
    R^* = \max \left\{ r \; \middle| \; \underline{P}_{\hat{y}}(x, r) > \max_{k \ne \hat{y}} \overline{P}_k(x, r) \right\}.
  \]
\end{proof}

\section{Algorithm Implementation Details}
\label{app:algorithms}

In this section, we provide the full implementation details and pseudocode for the proposed certified ECOC framework under both hard and soft decoding schemes.

\subsection{Certification for ECOC with Hard Decoding (ECOC-HD)}
For hard decoding (\Cref{alg:hd}), we first obtain the certified radius $r_j$ for each of the $m$ binary classifiers independently using randomized smoothing~\cite{cohen2019certified}. Specifically, given an input $x$, we draw $N$ Gaussian noise vectors $\delta \sim \mathcal{N}(0, \sigma^2 I)$ and evaluate the sign of each latent feature $z_j(x + \delta)$. Using the Clopper-Pearson binomial confidence interval with a confidence level of $1 - \alpha/m$, we estimate the lower bound probability $p_A^{(j)}$ that $\mathrm{sign}(z_j(x+\delta)) = \mathbf{b}_j(x)$, yielding a bit-level certified radius $r_j = \sigma \Phi^{-1}(p_A^{(j)})$.

To aggregate these per-bit guarantees into the global certificate $R^*$ defined in \Cref{the:hd}, we perform a binary search over the candidate radius $r \in [0, \max_j r_j]$ with a prescribed tolerance $\epsilon > 0$. In each search step, any perturbation with radius at most $r$ can flip only those bits $j$ where $r_j \le r$. For each competing class $k \ne \hat{y}$, we compute the cumulative margin deduction $\Delta_k$ from vulnerable bits whose flip decreases the margin ($\delta_j^{(k)} > 0$). If $\Delta_k < s_k$ for all competing classes $k$, the predicted class $\hat{y}$ remains strictly preferred under all perturbations of norm $r$. The pseudocode is summarized in \Cref{alg:hd}.

\subsection{Certification for ECOC with Soft Decoding (ECOC-SD)}
For soft decoding (\Cref{alg:sd}), each output is continuous: $p_j(x) = \tanh(z_j(x)) \in [-1, 1]$. We apply median smoothing~\cite{chiang2020detection} with a confidence level of $1 - \alpha/m$ to compute certified confidence intervals $[\underline{\tau}_j(r), \overline{\tau}_j(r)]$ for each bit $j$ under perturbation norm $r$.

As established in \Cref{the:sd}, certifying that $\hat{y}$ remains the top prediction requires that the worst-case lower bound of its score $\underline{P}_{\hat{y}}(r)$ exceeds the worst-case upper bound of every competing class score $\overline{P}_k(r)$. We employ a binary search over $r \in [0, r_{\max}]$ to find the maximum radius where this condition holds simultaneously across all $k \ne \hat{y}$. The complete procedure is detailed in \Cref{alg:sd}.

\begin{algorithm}[!ht]
  \caption{Certification for ECOC with Hard Decoding}
  \label{alg:hd}
  \begin{algorithmic}[1]
    \Require Input $x$, predicted label $\hat{y}$, codebook $M \in \{\pm1\}^{K \times m}$, per-bit certified radii $\{r_j\}_{j=1}^m$
    \Ensure Certified radius $R^*$

    \State Define $r_{\text{min}} \gets 0$, $r_{\text{max}} \gets \max_j r_j$
    \State Set tolerance $\epsilon > 0$

    \While{$r_{\text{max}} - r_{\text{min}} > \epsilon$}
    \State $r \gets (r_{\text{min}} + r_{\text{max}}) / 2$
    \State $\text{is\_certified} \gets \text{True}$

    \For{each class $k \ne \hat{y}$}
    \State $s_k \gets \sum_{j=1}^m \mathbf{b}_j(x) \cdot (M_{\hat{y},j} - M_{k,j})$
    \State $\Delta_k \gets 0$
    \For{$j = 1$ to $m$}
    \If{$r_j \le r$}
    \State $\delta_j^{(k)} \gets 2 \cdot \mathbf{b}_j(x) \cdot (M_{\hat{y},j} - M_{k,j})$
    \If{$\delta_j^{(k)} > 0$}
    \State $\Delta_k \gets \Delta_k + \delta_j^{(k)}$
    \EndIf
    \EndIf
    \EndFor
    \If{$\Delta_k \ge s_k$}
    \State $\text{is\_certified} \gets \text{False}$, \textbf{break}
    \EndIf
    \EndFor

    \If{$\text{is\_certified}$}
    \State $r_{\text{min}} \gets r$
    \Else
    \State $r_{\text{max}} \gets r$
    \EndIf
    \EndWhile

    \State \textbf{return} $R^* \gets r_{\text{min}}$
  \end{algorithmic}
\end{algorithm}

\begin{algorithm}[!ht]
  \caption{Certified Radius for ECOC with Soft Decoding}
  \label{alg:sd}
  \begin{algorithmic}[1]
    \Require Input $x$, predicted label $\hat{y}$, codebook $M$, certified intervals $[\underline{\tau}_j(r), \overline{\tau}_j(r)]$
    \Ensure Certified radius $R^*$

    \State Initialize binary search bounds: $r_{\text{min}} \gets 0$, $r_{\text{max}} \gets r_{\text{max\_val}}$

    \While{$r_{\text{max}} - r_{\text{min}} > \epsilon$}
    \State $r \gets (r_{\text{min}} + r_{\text{max}})/2$
    \State Compute $\underline{P}_{\hat{y}}(r) \gets \sum_{j=1}^m M_{\hat{y},j} \cdot \left(
      \text{if } M_{\hat{y},j} = +1 \text{ then } \underline{\tau}_j(r)
      \text{ else } \overline{\tau}_j(r)
      \right)$
    \For{each $k \ne \hat{y}$}
    \State Compute $\overline{P}_k(r) \gets \sum_{j=1}^m M_{k,j} \cdot \left(
      \text{if } M_{k,j} = +1 \text{ then } \overline{\tau}_j(r)
      \text{ else } \underline{\tau}_j(r)
      \right)$
    \EndFor
    \If{$\underline{P}_{\hat{y}}(r) > \max_{k \ne \hat{y}} \overline{P}_k(r)$}
    \State $r_{\text{min}} \gets r$
    \Else
    \State $r_{\text{max}} \gets r$
    \EndIf
    \EndWhile
    \State \textbf{return} $R^* \gets r_{\text{min}}$
  \end{algorithmic}
\end{algorithm}

\clearpage
\newpage

\section{Complexity Analysis}
\label{app:complexity}

In this section, we provide a formal analysis of the time complexity for our proposed certification framework. We distinguish between the \textit{sampling phase}, which involves heavy neural network evaluations, and the \textit{certification phase}, which involves statistical estimation and the decoding-aware aggregation algorithms (\Cref{alg:hd} and \Cref{alg:sd}).

Let $N$ denote the number of Monte Carlo samples used for smoothing. Let $T_{\text{net}}$ represent the computational cost (FLOPs) of a single forward pass of the neural network $f$. Let $K$ be the number of classes, $m$ be the codeword length, and $T_{\text{search}}$ be the number of iterations in the binary search for the radius $R^*$ (determined by the precision $\epsilon$, such that $T_{\text{search}} \approx \log_2(R_{\max}/\epsilon)$).

\subsection{Sampling Complexity}
The dominant computational cost in randomized smoothing is the Monte Carlo estimation of output statistics.
\begin{itemize}
  \item \textbf{ECOC Sampling:} We perform $N$ forward passes to obtain $N$ samples of the $m$-dimensional output vector $z(x)$. The total sampling complexity is:
        \begin{equation}
          T_{\text{sampling}} = O(N \cdot T_{\text{net}})
        \end{equation}
  \item \textbf{Baseline Sampling:} Standard randomized smoothing similarly requires $N$ forward passes to estimate class probabilities.
\end{itemize}
Since the architectural difference between an ECOC network (outputting $m$ scalars) and a standard network (outputting $K$ scalars) is confined to the final linear layer---which is negligible compared to the computational cost of the backbone feature extractor (e.g., ResNet)---the sampling costs are effectively identical.

\subsection{Estimation and Aggregation Complexity}
Once the samples are obtained, we verify the robustness condition via \Cref{alg:hd} (Hard Decoding) or \Cref{alg:sd} (Soft Decoding).

\paragraph{Statistical Estimation:}
\begin{itemize}
  \item \textbf{Hard Decoding (HD):} We estimate the probability of bit flips by counting the signs of the $N$ samples. This requires iterating through $N$ samples for $m$ bits.
        \begin{equation}
          T_{\text{est-HD}} = O(m \cdot N)
        \end{equation}
  \item \textbf{Soft Decoding (SD):} We estimate the median and confidence intervals for each bit. This requires sorting $N$ samples for each of the $m$ bits.
        \begin{equation}
          T_{\text{est-SD}} = O(m \cdot N \log N)
        \end{equation}
\end{itemize}

\paragraph{Decoding-Aware Aggregation:}
To determine the optimal certified radius $R^*$, we perform a binary search over the radius $r$. In each of the $T_{\text{search}}$ iterations, we check the certification condition (\Cref{the:hd} or \Cref{the:sd}):
\begin{enumerate}
  \item We iterate over all $K-1$ competing classes.
  \item For each class, we sum the contributions of $m$ bits (either discrete margins for HD or continuous scores for SD) to check if the worst-case score of the true class $\hat{y}$ exceeds that of class $k$.
\end{enumerate}
This results in a per-iteration complexity of $O(K \cdot m)$. The total aggregation complexity is:
\begin{equation}
  T_{\text{agg}} = O(T_{\text{search}} \cdot K \cdot m)
\end{equation}

\subsection{Overall Complexity}
The total time complexity of our framework is the sum of sampling, estimation, and aggregation costs:
\begin{equation}
  T_{\text{total}} = \underbrace{O(N \cdot T_{\text{net}})}_{\text{Sampling}} + \underbrace{O(m \cdot N \log N)}_{\text{Estimation (SD)}} + \underbrace{O(T_{\text{search}} \cdot K \cdot m)}_{\text{Aggregation}}
\end{equation}

\textbf{Conclusion:} In practical settings, $N$ is typically large (e.g., $10^5$), and $T_{\text{net}}$ involves billions of operations (e.g., $\approx 3.6 \times 10^9$ FLOPs for ResNet-18). In contrast, $m$ (e.g., 32 or 64), $K$ (e.g., 10 or 100), and $T_{\text{search}}$ (e.g., 20) are small constants. Therefore, the term $O(N \cdot T_{\text{net}})$ dominates the total runtime by orders of magnitude. The overhead introduced by our structured certification algorithms is negligible, ensuring that our method remains as scalable and efficient as standard randomized smoothing.

\section{Experimental Setup Details}
\label{app:setup}

\textbf{Datasets and Model Architecture.}
We conduct experiments on standard benchmarks: MNIST~\cite{726791}, FMNIST~\cite{xiao2017fashion}, CIFAR-10, CIFAR-100~\cite{krizhevsky2009learning}, and Tiny-ImageNet~\cite{le2015tiny}, which cover a broad range of visual complexity and classification granularity. Unless otherwise specified, all models use a ResNet-18 backbone~\cite{he2016deep}, following standard training procedures commonly adopted in robustness literature~\cite{madry2017towards,rice2020overfitting}.

\textbf{ECOC Models and Decoding Schemes.}
We evaluate both decoding strategies: (1)~\textbf{ECOC-HD} (hard decoding), which certifies bit-wise robustness via randomized smoothing~\cite{cohen2019certified} and aggregates per-bit radii according to Theorem~\ref{the:hd}; and (2)~\textbf{ECOC-SD} (soft decoding), which certifies interval stability of continuous bit outputs using median smoothing~\cite{chiang2020detection} and computes decoding-aware score bounds via Theorem~\ref{the:sd}. Hadamard codebooks~\cite{dietterich1994solving} are used unless otherwise noted.

\textbf{Baseline.}
As the primary baseline, we apply \emph{standard randomized smoothing}~\cite{cohen2019certified} directly to the ECOC model. Following prior work~\cite{verma2019error, song2021error, yu2023cola}, we employ soft decoding rather than hard decoding, as it yields superior robustness and is standard practice for robust ECOC classifiers. Treating the entire ECOC model as a single one-hot classifier allows this baseline to isolate the benefits of our proposed decoding-aware ECOC certification from the inherent robustness of the ECOC representation itself.

\textbf{Smoothing Hyperparameters.}
Both ECOC-HD and ECOC-SD rely on Gaussian noise injection during smoothing; the noise level $\sigma$ controls the tradeoff between accuracy and certified radius. We explore several values of $\sigma$ in the ablation study (\Cref{app:ablation}).

\textbf{Evaluation Metrics.}
We use two robustness metrics. The \emph{Certified Accuracy} at radius $r$ is the fraction of test examples that are both correctly classified and provably robust:
\[
  \frac{1}{|\mathcal{X}_{\text{test}}|}
  \sum_{(x,y) \in \mathcal{X}_{\text{test}}}
  \mathbf{1}\{f(x) = y \,\wedge\, R^*(x) \ge r\}.
\]
The empirical \emph{Robust Accuracy} under an attack $\mathcal{A}$ (PGD, C\&W, or targeted ECOC), which produces adversarial examples $\mathcal{A}(x)$ with $\|\mathcal{A}(x)-x\|_2 \le 1.0$, is defined as
\[
  \frac{1}{|\mathcal{X}_{\text{test}}|}
  \sum_{(x,y) \in \mathcal{X}_{\text{test}}}
  \mathbf{1}\{f(\mathcal{A}(x)) = y\}.
\]

\section{Empirical Robustness Results}
\label{app:empirical}

\begin{table*}[!ht]
  \centering
  \begin{adjustbox}{width=0.7\textwidth,center}
    \begin{tabular}{@{}c|c|c|ccc@{}}
      \toprule
      \multirow{2}{*}{Dataset}  & \multirow{2}{*}{Defence Method} & \multirow{2}{*}{Clean Accuracy} & \multicolumn{3}{c}{Robust Accuracy ($\ell_2$-norm $=1.0$)}                                             \\ \cmidrule(l){4-6}
                                &                                 &                                 & \multicolumn{1}{c|}{PGD}                               & \multicolumn{1}{c|}{C\&W} & Targeted ECOC \\ \midrule
      \multirow{3}{*}{FMNIST}   & ECOC-HD                         & 91.94\%                         & 66.47\%                                                & 65.98\%                   & 67.50\%       \\
                                & ECOC-SD                         & 92.13\%                         & 78.05\%                                                & 74.64\%                   & 73.92\%       \\
                                & Baseline                        & 92.48\%                         & 65.87\%                                                & 63.63\%                   & 63.63\%$^*$   \\ \midrule
      \multirow{3}{*}{CIFAR-10} & ECOC-HD                         & 82.41\%                         & 35.19\%                                                & 33.47\%                   & 29.27\%       \\
                                & ECOC-SD                         & 83.53\%                         & 38.42\%                                                & 36.95\%                   & 33.52\%       \\
                                & Baseline                        & 84.30\%                         & 25.23\%                                                & 27.19\%                   & 27.19\%$^*$   \\ \bottomrule
    \end{tabular}
  \end{adjustbox}
  \vspace{1em}
  \caption{
    Empirical robustness against PGD, C\&W, and targeted ECOC attacks under an $\ell_2$ threat of radius $1.0$. Both ECOC-HD and ECOC-SD outperform the baseline across all attack types. Notably, targeted ECOC attacks offer no advantage against our certified ECOC framework, confirming that decoding-aware robustness carries over to empirical adversarial settings.
  }
  \label{tab: empirical results}
\end{table*}

We evaluate empirical robustness under PGD~\cite{madry2017towards}, C\&W~\cite{carlini2017towards}, and the targeted ECOC attack~\cite{zhang2020challenging}, with $\ell_2=1.0$. Results are summarized in \Cref{tab: empirical results}. Several observations stand out:

\textbf{Strong empirical defense.}
Both ECOC-HD and ECOC-SD outperform the baseline under all attack settings. The gains are especially notable on FMNIST, where ECOC-SD consistently achieves roughly 10\% higher robust accuracy than the baseline under all of the attacks.

\textbf{Defense against targeted ECOC attacks.}
Targeted ECOC attacks exploit codeword structure to maximize semantic vulnerability in ECOC models. Our certified ECOC framework explicitly accounts for the decoding geometry, and as shown in \Cref{tab: empirical results}, this eliminates the attack's advantage: targeted ECOC attacks are \emph{no more effective} than standard C\&W or PGD attacks. In several cases (e.g., FMNIST), ECOC-HD even achieves slightly higher accuracy under targeted ECOC attacks (67.50\%) than under C\&W (65.98\%).

The empirical results reflect the certified trends: ECOC-SD is strongest overall, and the gains persist across datasets. The alignment between empirical and certified robustness supports the validity of our theoretical framework.

\section{Ablation Studies}
\label{app:ablation}

\begin{figure*}[htbp]
  \centering
  \begin{subcaptionbox}{Code len, ECOC-HD\label{fig:abl_codelen_hd}}[0.235\textwidth]
    {\includegraphics[width=\linewidth]{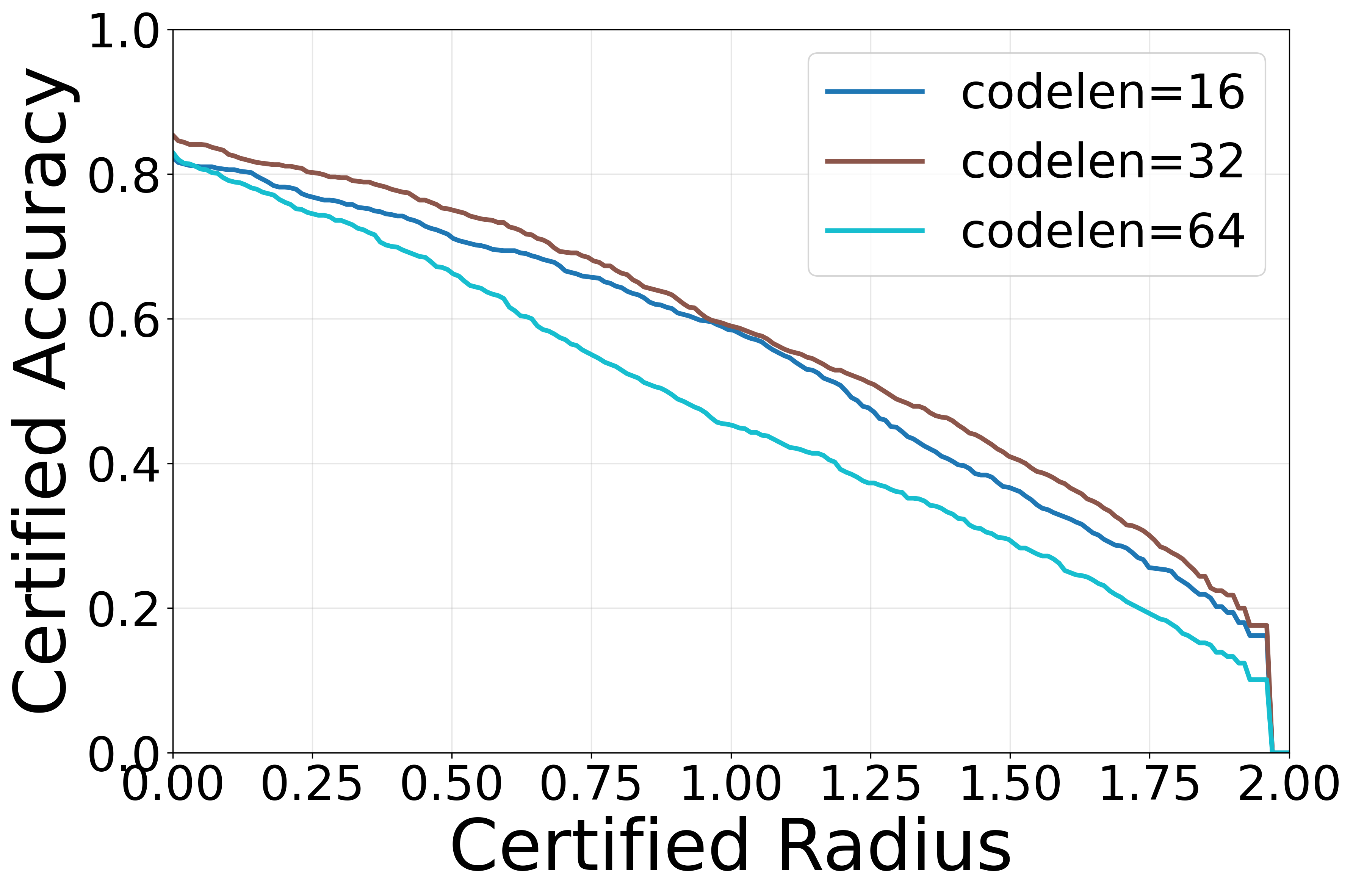}}
  \end{subcaptionbox}
  \hfill
  \begin{subcaptionbox}{Code len, ECOC-SD\label{fig:abl_codelen_sd}}[0.235\textwidth]
    {\includegraphics[width=\linewidth]{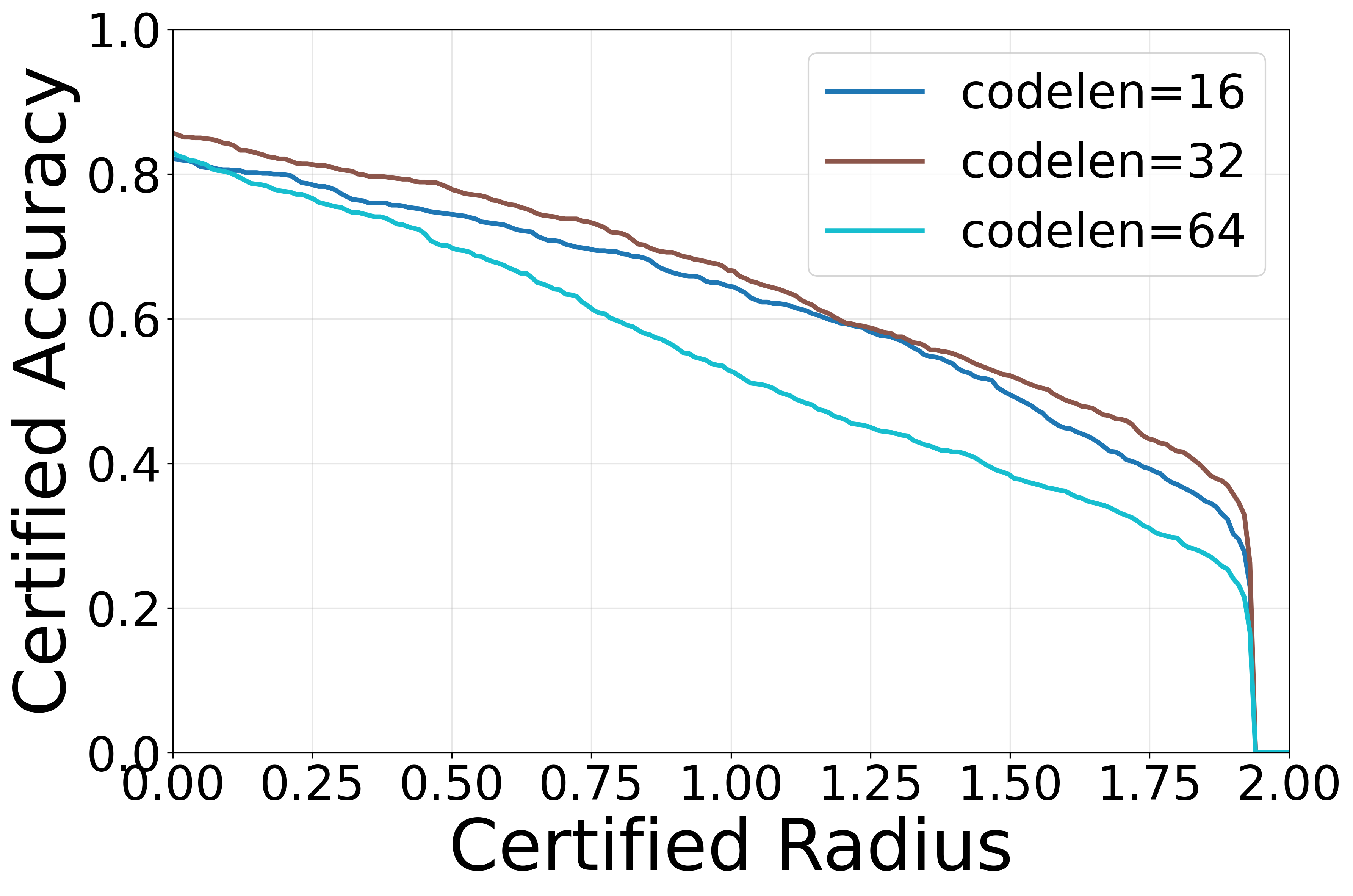}}
  \end{subcaptionbox}
  \hfill
  \begin{subcaptionbox}{Noise $\sigma$, ECOC-HD\label{fig:abl_sigma_hd}}[0.235\textwidth]
    {\includegraphics[width=\linewidth]{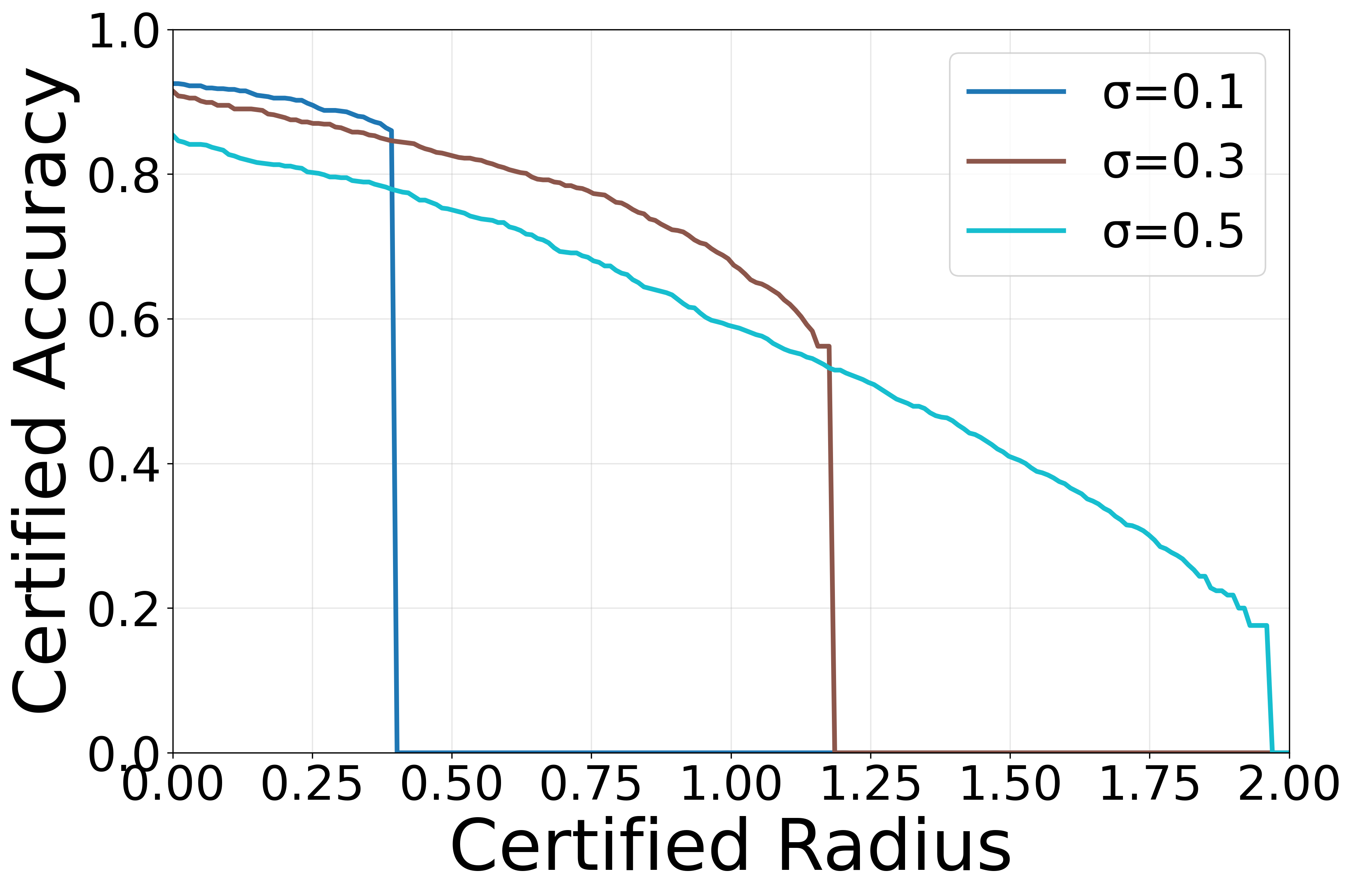}}
  \end{subcaptionbox}
  \hfill
  \begin{subcaptionbox}{Noise $\sigma$, ECOC-SD\label{fig:abl_sigma_sd}}[0.235\textwidth]
    {\includegraphics[width=\linewidth]{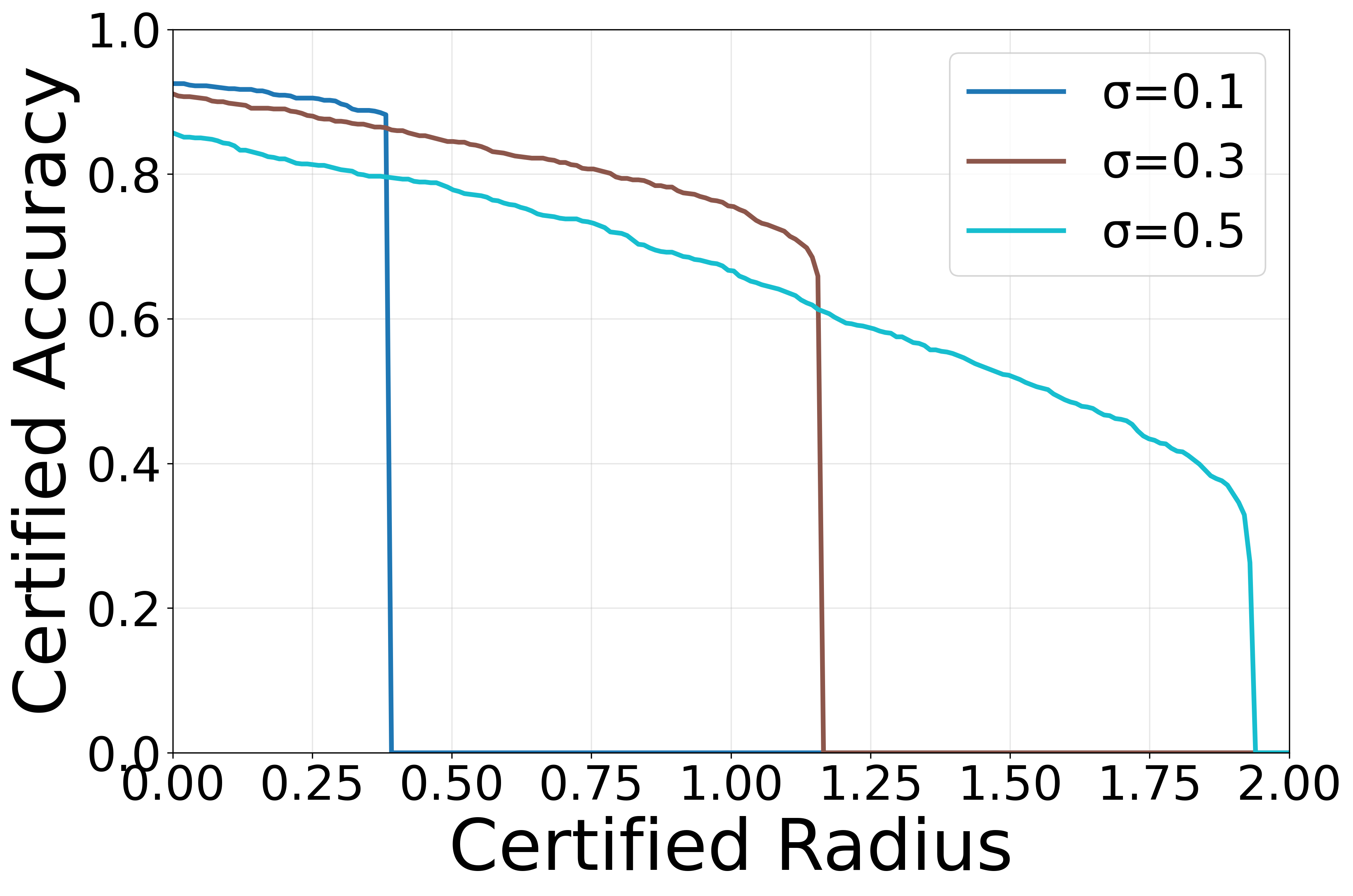}}
  \end{subcaptionbox}

  \caption{Ablation studies on FMNIST with ResNet-18. \textbf{(a)--(b)} Impact of codeword length (16, 32, 64) with $\sigma = 0.5$: moderate code lengths yield the best robustness; overly short or long codebooks degrade certified performance. \textbf{(c)--(d)} Impact of noise level $\sigma$ (code length 32): moderate noise achieves the most favorable tradeoff between accuracy and certified robustness. ECOC-SD exhibits more stable performance across $\sigma$ values than ECOC-HD.}
  \label{fig:ablation}
\end{figure*}

In this section, we investigate the effect of two key hyperparameters: \emph{codeword length} and \emph{Gaussian noise level}. The results on FMNIST with ResNet-18 are presented in \Cref{fig:ablation}.

\paragraph{Codeword Length.}
Increasing code length improves the redundancy of the ECOC representation and raises the model's capacity to tolerate adversarial perturbations. However, as observed in \Cref{fig:abl_codelen_hd,fig:abl_codelen_sd}, the relationship is \emph{non-monotonic}: overly long codewords introduce unnecessary fragmentation in representation space, making many bits redundant and amplifying the negative effect of unstable bit predictions. This highlights the importance of selecting a balanced code length, which depends jointly on dataset complexity and model capacity.

\paragraph{Noise Level $\sigma$.}
As in standard randomized smoothing, larger noise enables larger radii but may reduce clean accuracy due to the weakening of input signal fidelity. \Cref{fig:abl_sigma_hd,fig:abl_sigma_sd} confirm this tradeoff: moderate $\sigma$ values provide the best balance, while overly low or high noise harms robustness. Notably, ECOC-SD remains more stable across $\sigma$ values than ECOC-HD, reflecting the smoother behavior of continuous bit predictions.

\section{Additional Experiments Results}
\label{app:additional exps}

\subsection{ResNet-18 Main Results (All Configurations)}

\begin{figure*}[!t]
  \centering
  \begin{subcaptionbox}{MNIST, ResNet-18\label{fig:img1_r18}}[0.24\textwidth]
    {\includegraphics[width=\linewidth]{figures/main_plot/mnist_resnet18_sigma0.5_noise0.1_codelen64_methods.png}}
  \end{subcaptionbox}
  \begin{subcaptionbox}{FMNIST, ResNet-18\label{fig:img2_r18}}[0.24\textwidth]
    {\includegraphics[width=\linewidth]{figures/main_plot/fashion_mnist_resnet18_sigma0.5_noise0.1_codelen32_methods.png}}
  \end{subcaptionbox}
  \begin{subcaptionbox}{CIFAR-10, ResNet-18\label{fig:img4_r18}}[0.24\textwidth]
    {\includegraphics[width=\linewidth]{figures/main_plot/cifar10_resnet18_sigma0.5_noise0.1_codelen16_methods.png}}
  \end{subcaptionbox}
  \begin{subcaptionbox}{CIFAR-100, ResNet-18\label{fig:img5_r18}}[0.24\textwidth]
    {\includegraphics[width=\linewidth]{figures/main_plot/cifar100_resnet18_sigma0.5_noise0.1_codelen512_methods.png}}
  \end{subcaptionbox}

  \begin{subcaptionbox}{MNIST, ResNet-50\label{fig:img1_r50}}[0.24\textwidth]
    {\includegraphics[width=\linewidth]{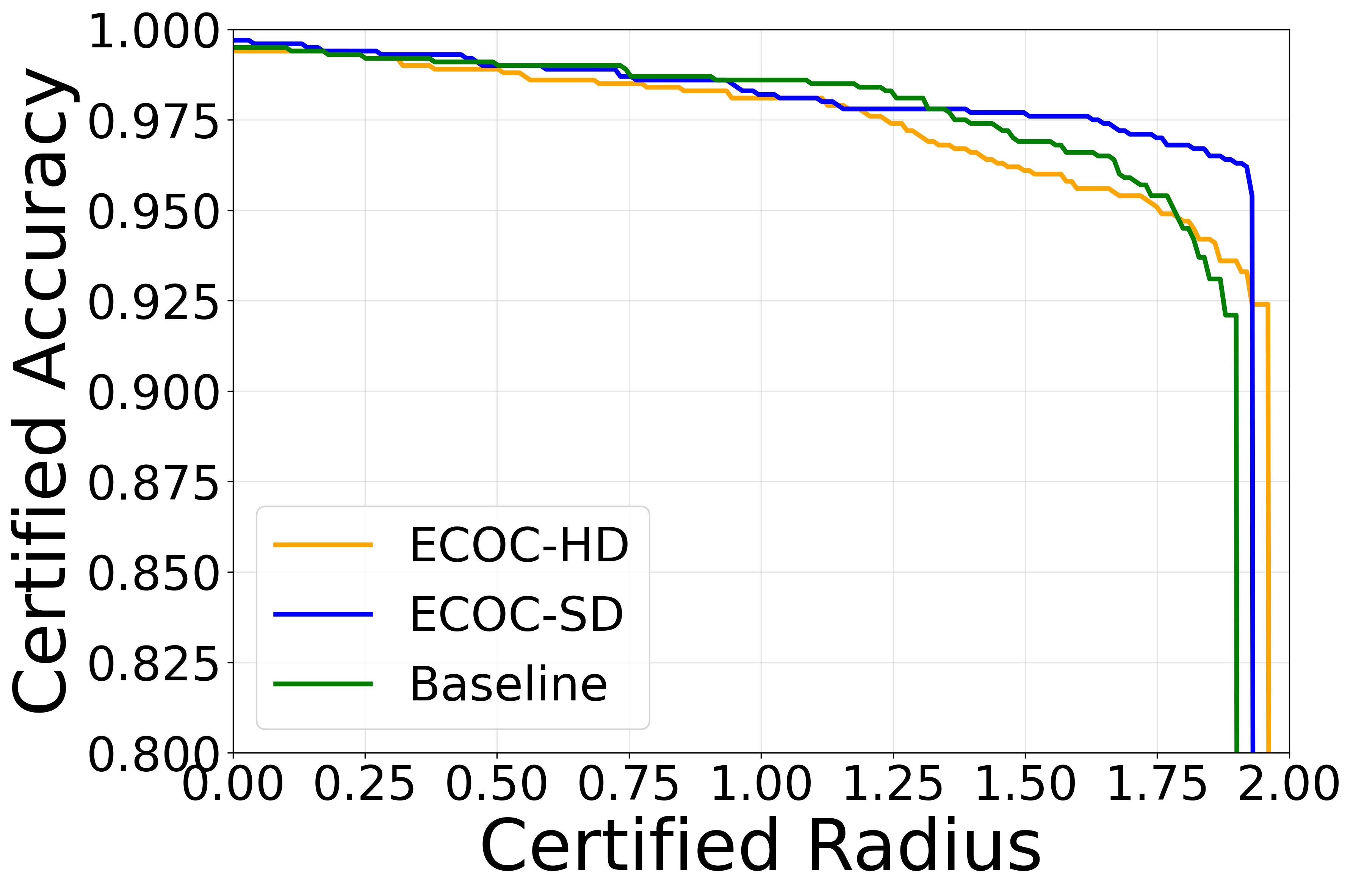}}
  \end{subcaptionbox}
  \begin{subcaptionbox}{FMNIST, ResNet-50\label{fig:img2_r50}}[0.24\textwidth]
    {\includegraphics[width=\linewidth]{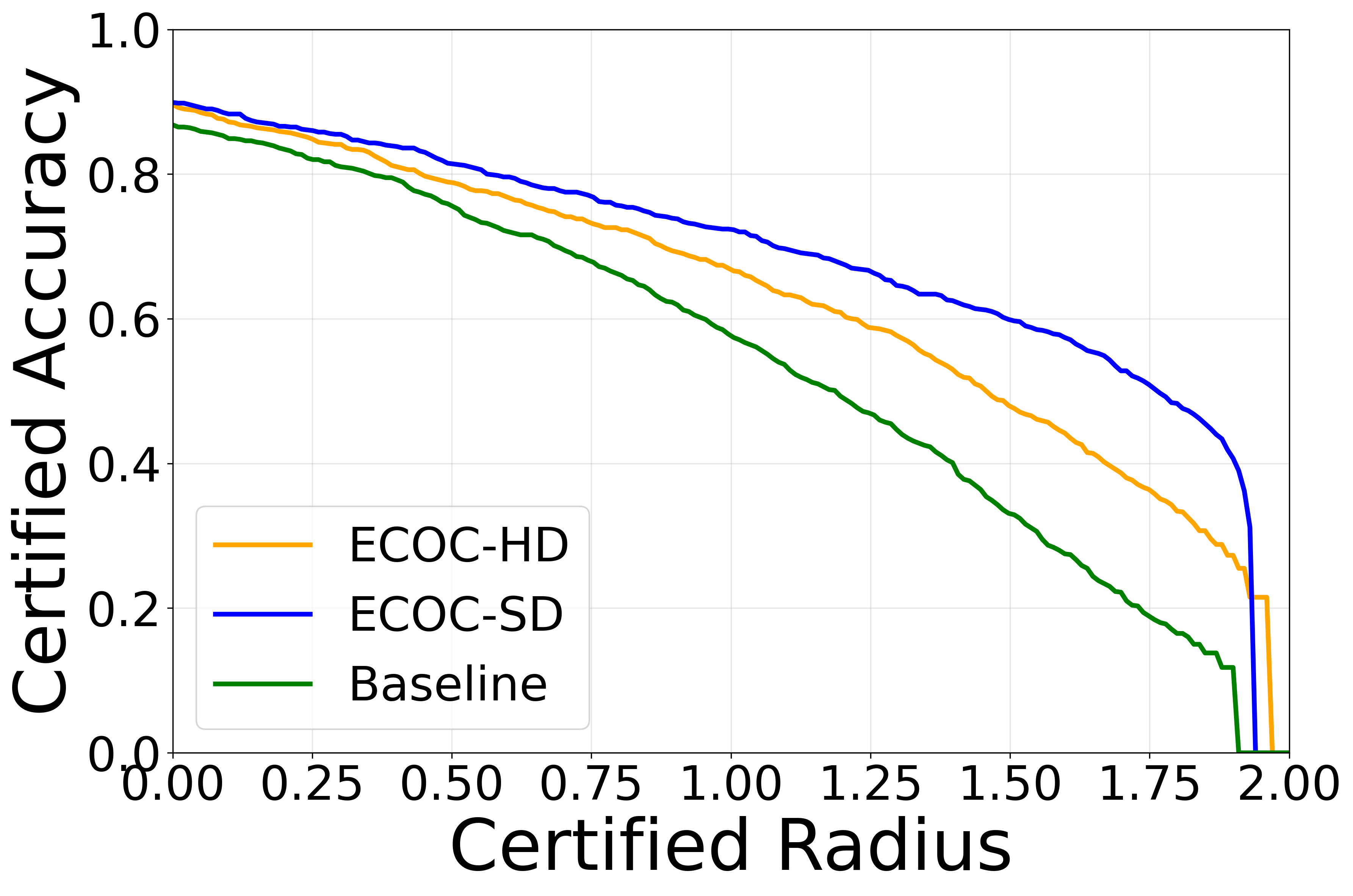}}
  \end{subcaptionbox}
  \begin{subcaptionbox}{CIFAR-10, ResNet-50\label{fig:img4_r50}}[0.24\textwidth]
    {\includegraphics[width=\linewidth]{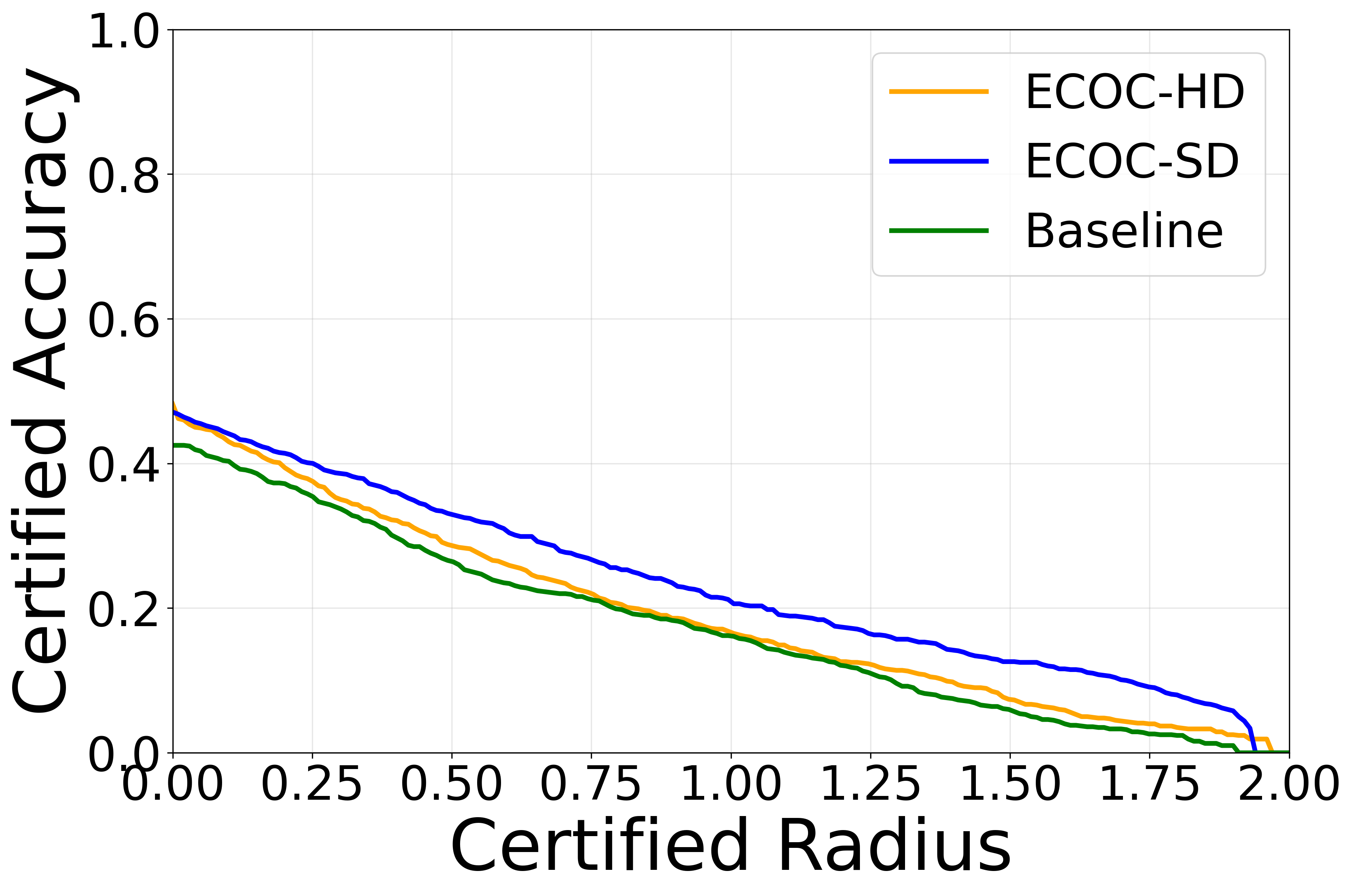}}
  \end{subcaptionbox}
  \begin{subcaptionbox}{CIFAR-100, ResNet-50\label{fig:img5_r50}}[0.24\textwidth]
    {\includegraphics[width=\linewidth]{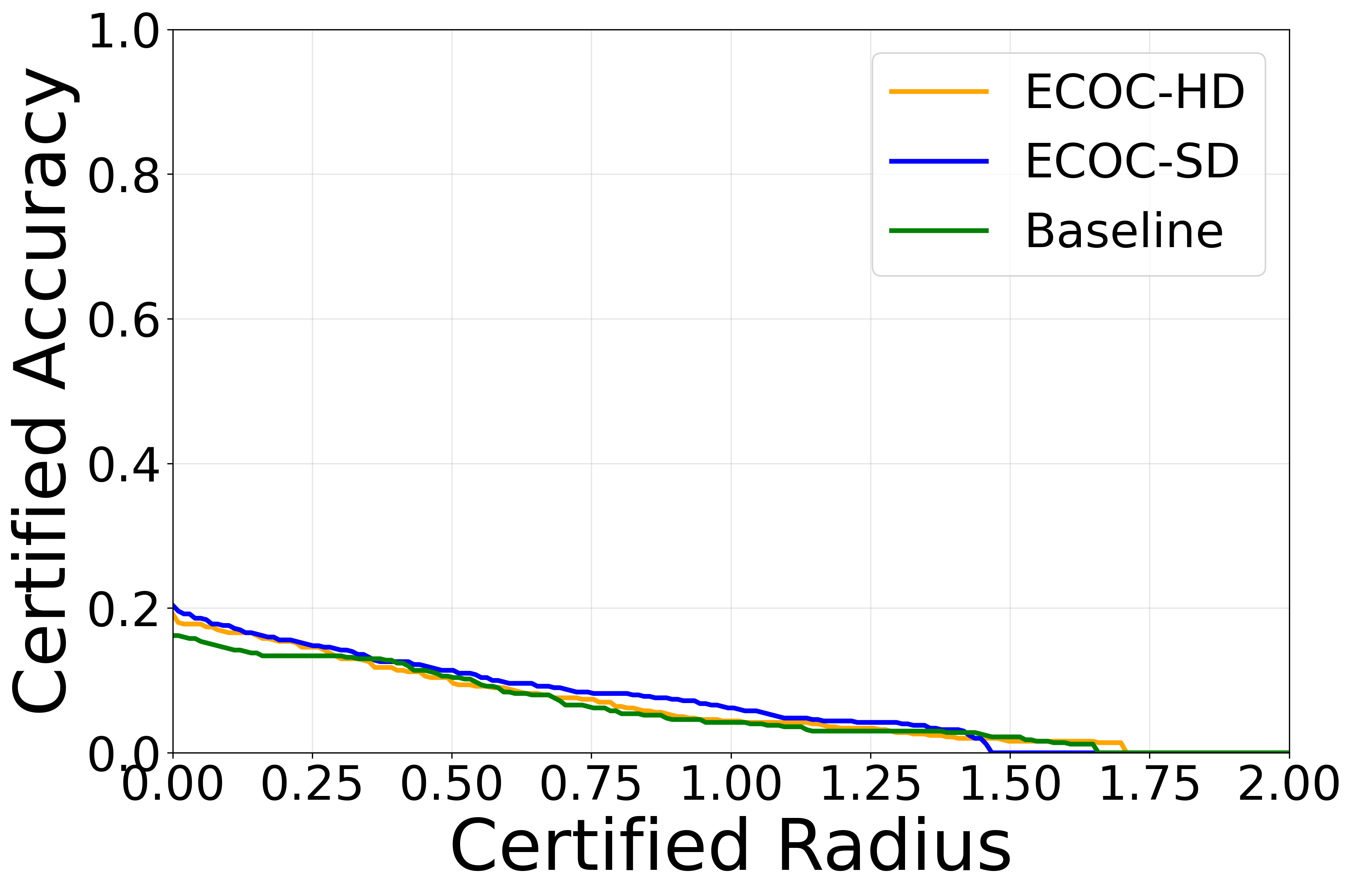}}
  \end{subcaptionbox}
  \caption{Certified accuracy across datasets with ResNet-18 and ResNet-50. Comparison of \emph{ECOC-HD}, \emph{ECOC-SD}, and the \emph{Baseline} randomized smoothing~\cite{cohen2019certified} on MNIST, FMNIST, CIFAR-10, and CIFAR-100. ECOC-based certification consistently improves certified accuracy across a wide range of radii and datasets.}
  \label{fig:full_main_results}
\end{figure*}

\subsection{Detailed Per-Configuration Results}

\begin{figure}[htbp]
  \centering
  \begin{subcaptionbox}{$code=16$, $\sigma=0.1$\label{fig:mnist_r18_img1}}[0.32\textwidth]
    {\includegraphics[width=\linewidth]{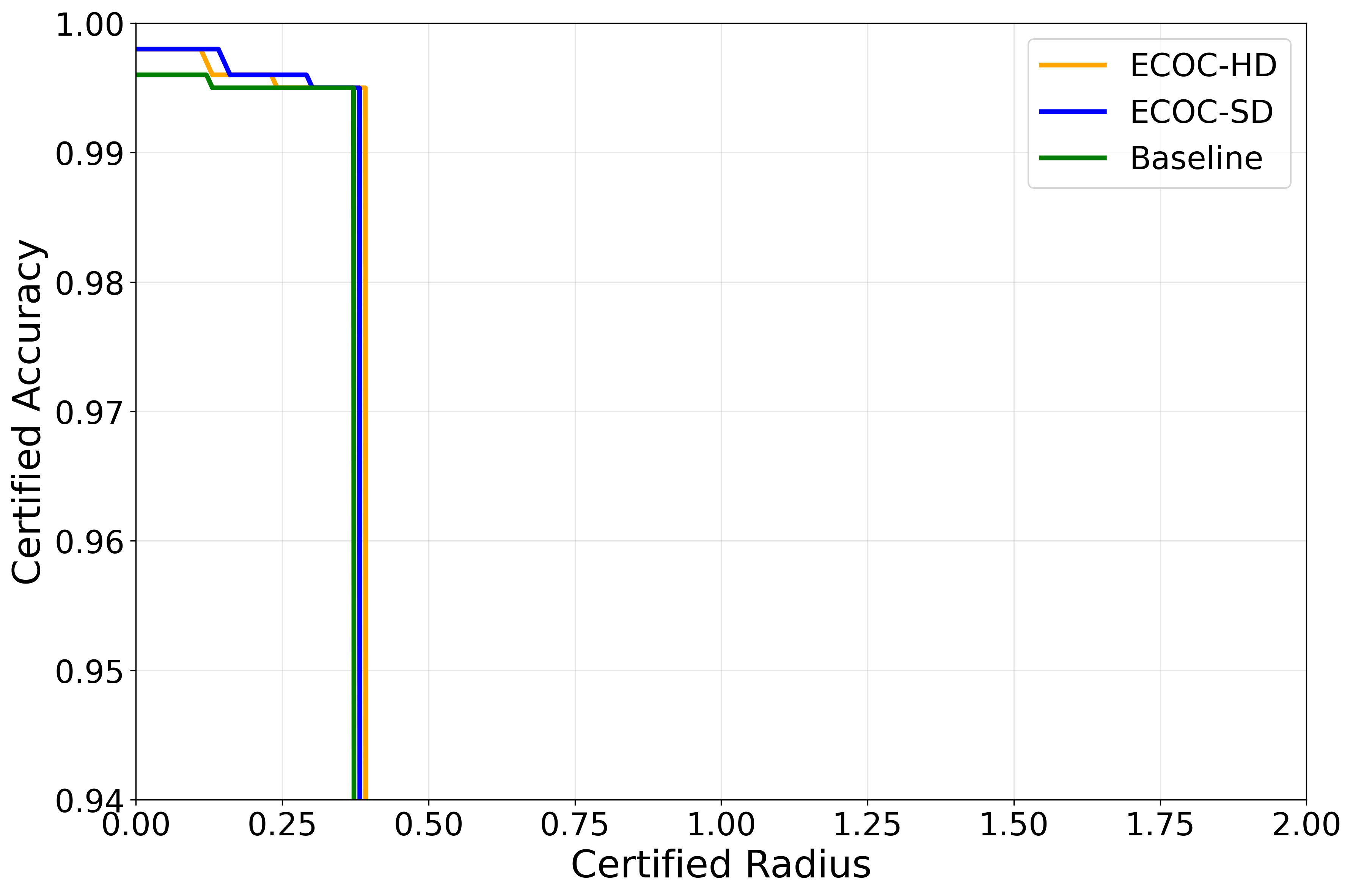}}
  \end{subcaptionbox}
  \hfill
  \begin{subcaptionbox}{$code=16$, $\sigma=0.3$\label{fig:mnist_r18_img2}}[0.32\textwidth]
    {\includegraphics[width=\linewidth]{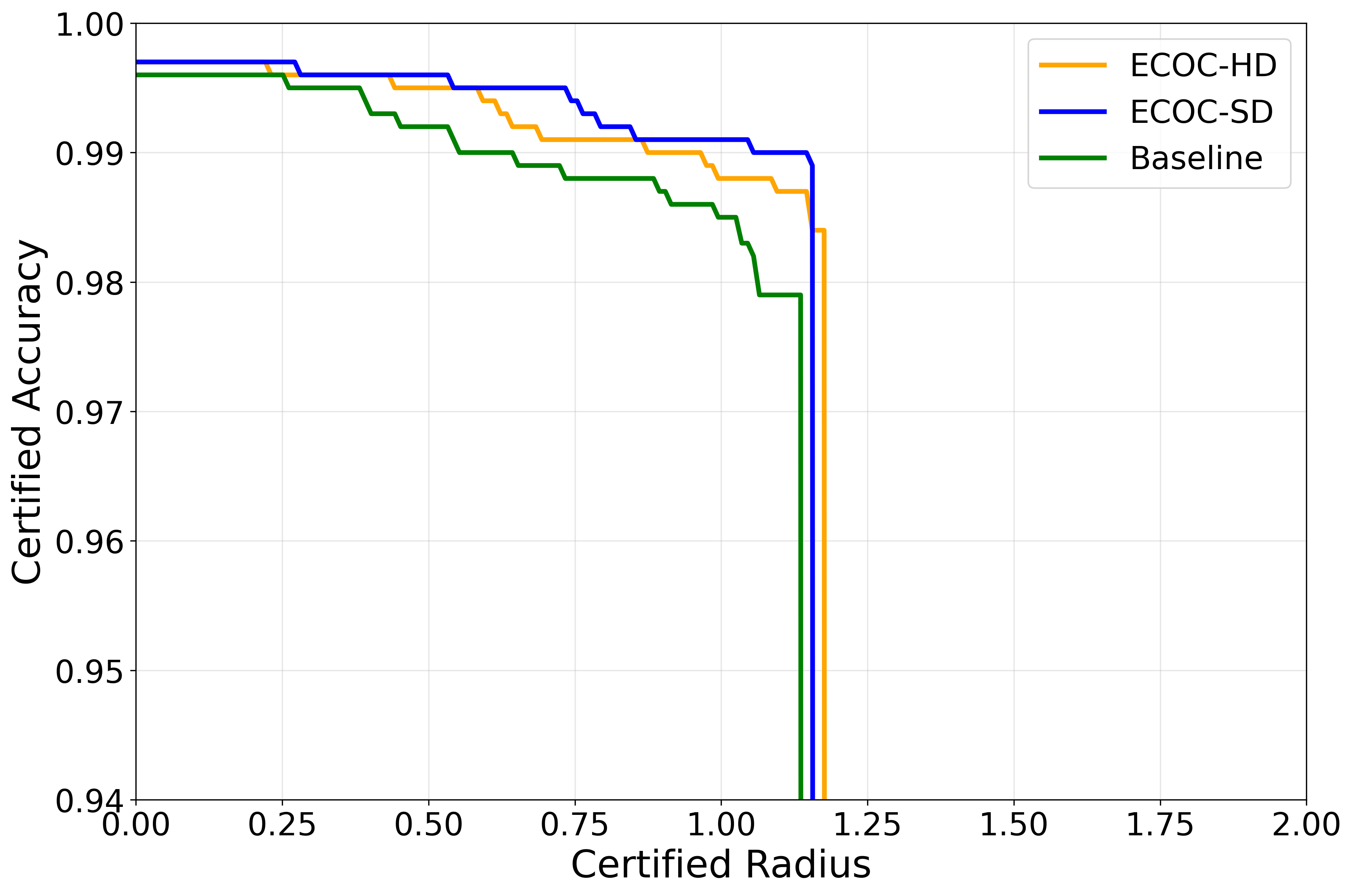}}
  \end{subcaptionbox}
  \hfill
  \begin{subcaptionbox}{$code=16$, $\sigma=0.5$\label{fig:mnist_r18_img3}}[0.32\textwidth]
    {\includegraphics[width=\linewidth]{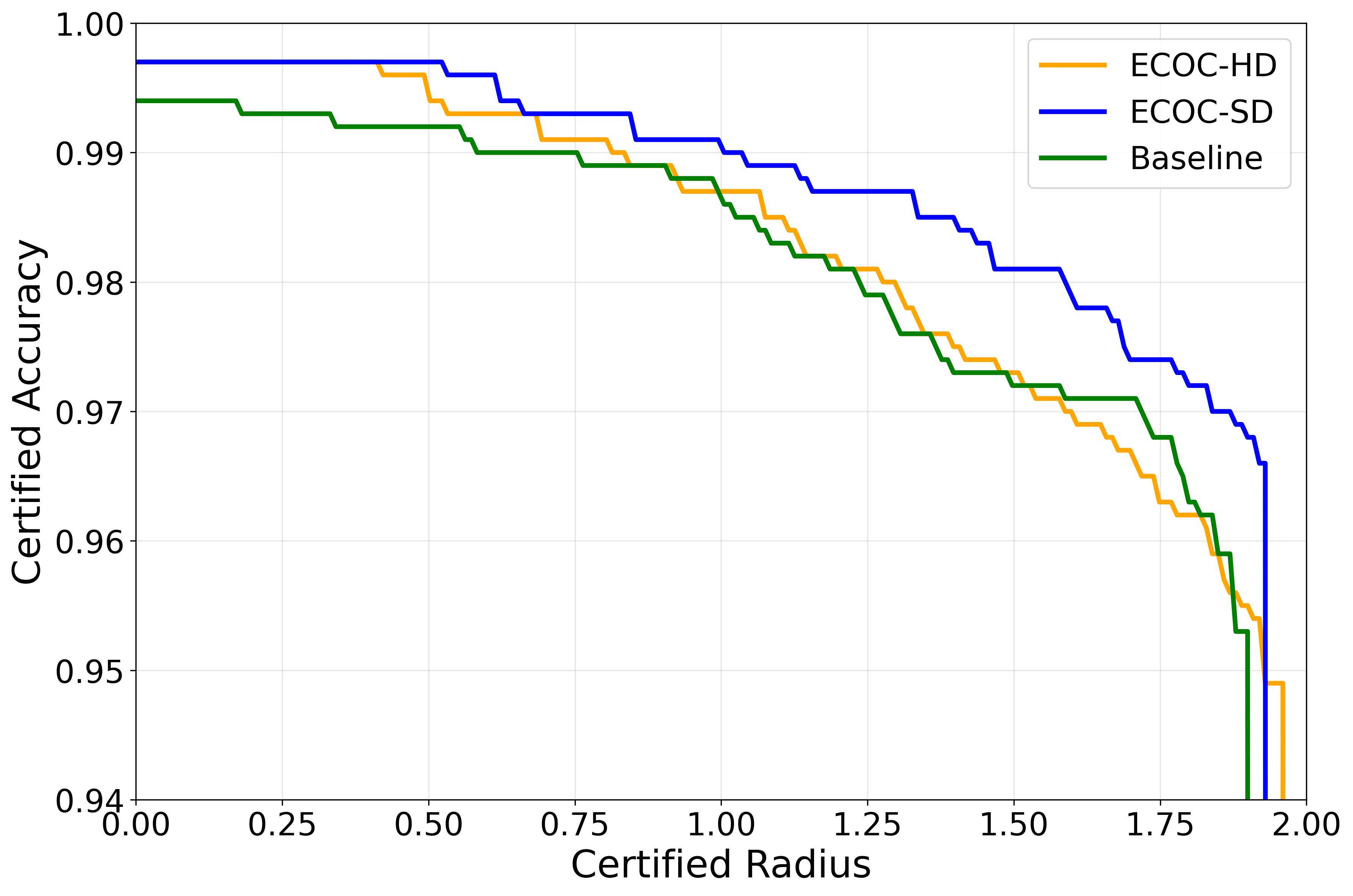}}
  \end{subcaptionbox}

  \vspace{1em} 

  \begin{subcaptionbox}{$code=32$, $\sigma=0.1$\label{fig:mnist_r18_img4}}[0.32\textwidth]
    {\includegraphics[width=\linewidth]{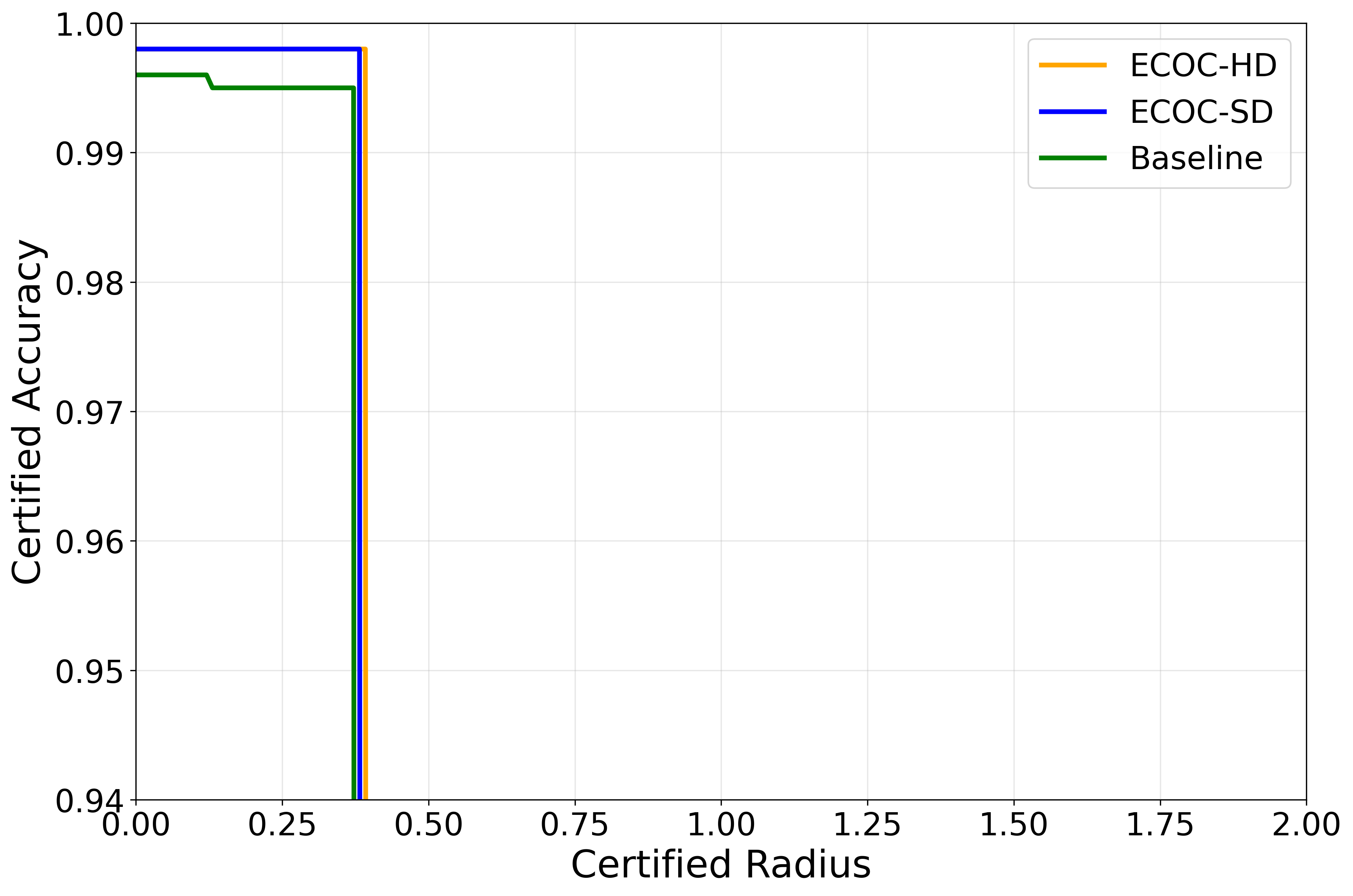}}
  \end{subcaptionbox}
  \hfill
  \begin{subcaptionbox}{$code=32$, $\sigma=0.3$\label{fig:mnist_r18_img5}}[0.32\textwidth]
    {\includegraphics[width=\linewidth]{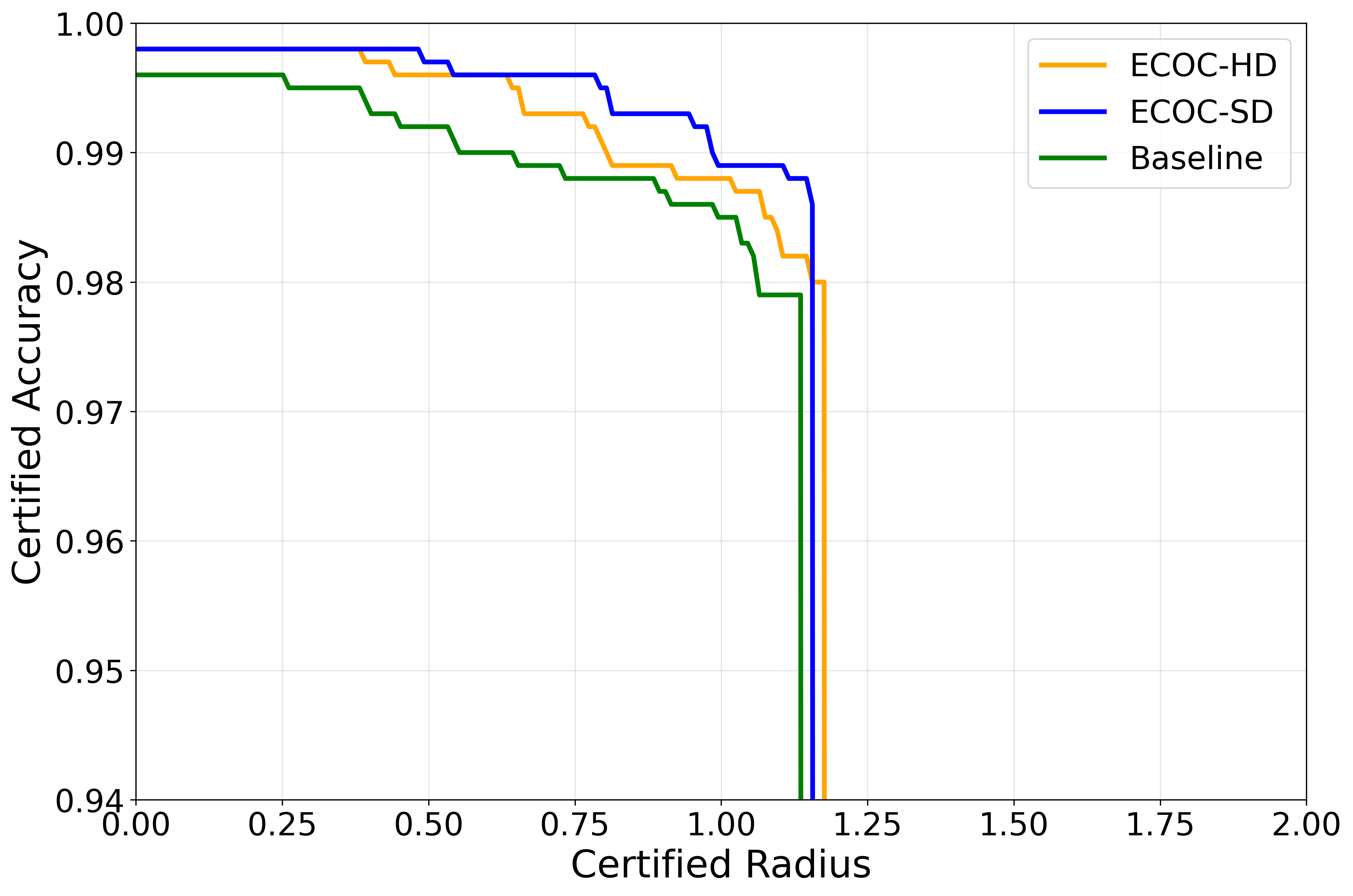}}
  \end{subcaptionbox}
  \hfill
  \begin{subcaptionbox}{$code=32$, $\sigma=0.5$\label{fig:mnist_r18_img6}}[0.32\textwidth]
    {\includegraphics[width=\linewidth]{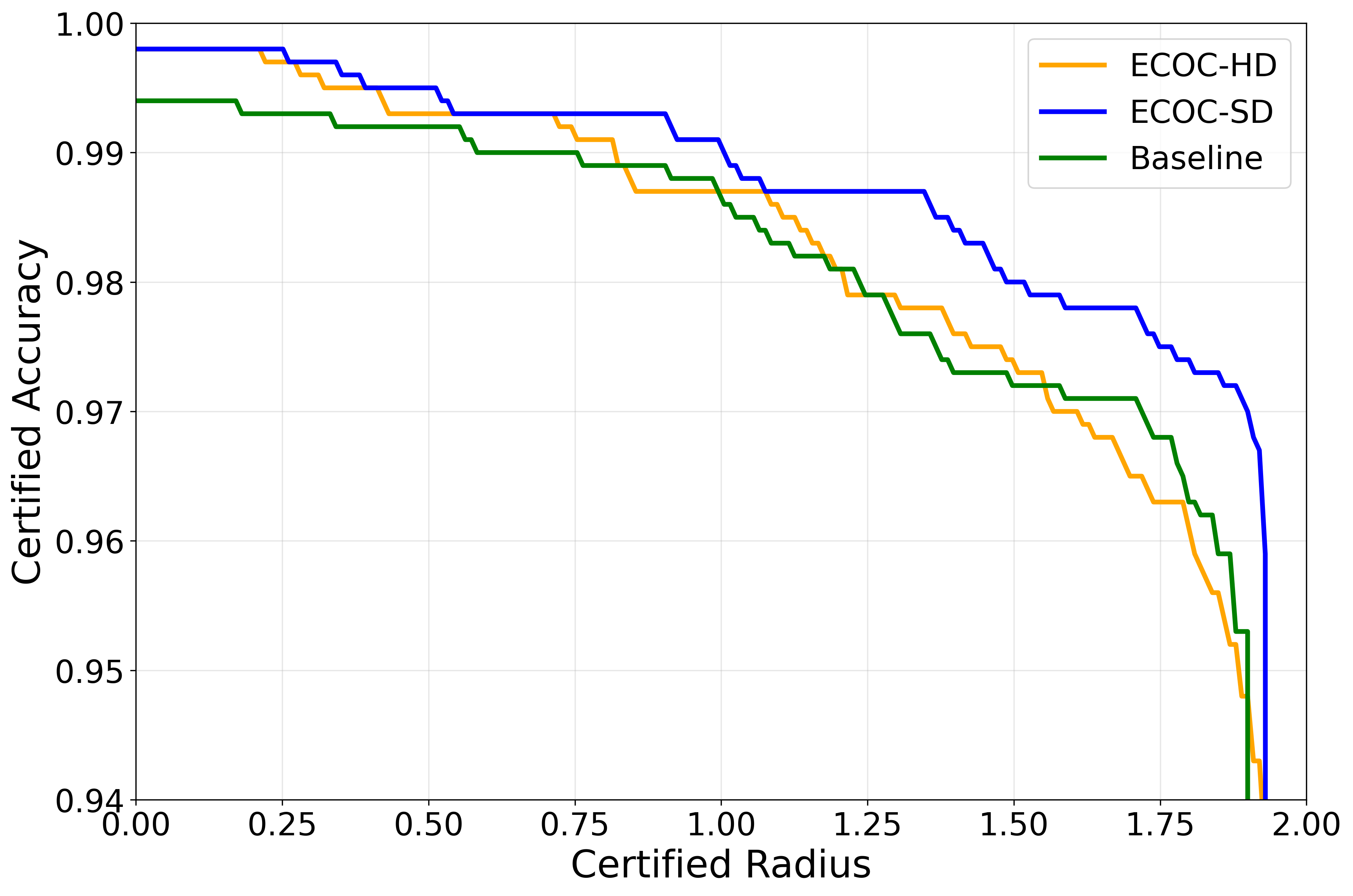}}
  \end{subcaptionbox}

  \vspace{1em}

  \begin{subcaptionbox}{$code=64$, $\sigma=0.1$\label{fig:mnist_r18_img7}}[0.32\textwidth]
    {\includegraphics[width=\linewidth]{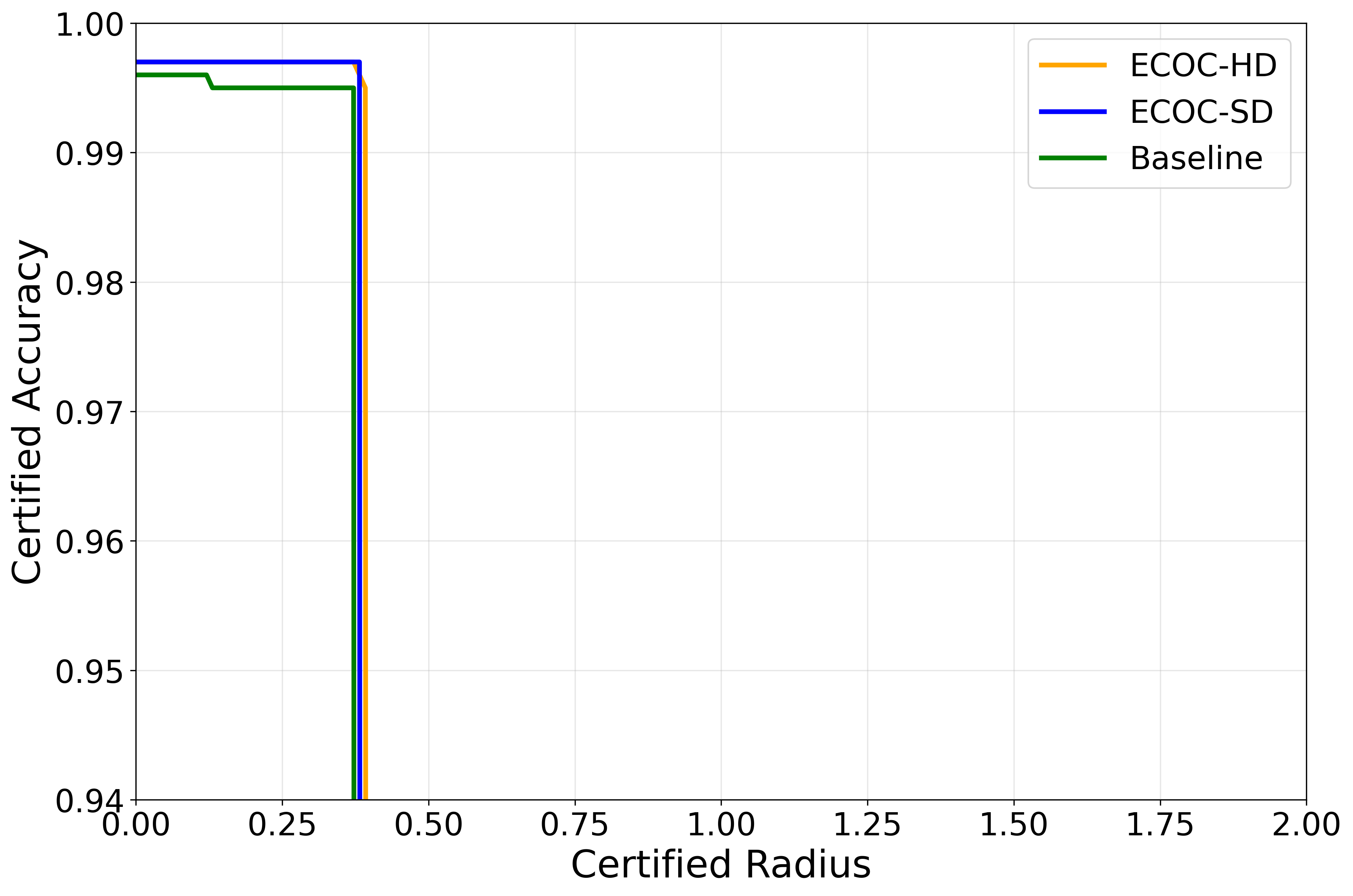}}
  \end{subcaptionbox}
  \hfill
  \begin{subcaptionbox}{$code=64$, $\sigma=0.3$\label{fig:mnist_r18_img8}}[0.32\textwidth]
    {\includegraphics[width=\linewidth]{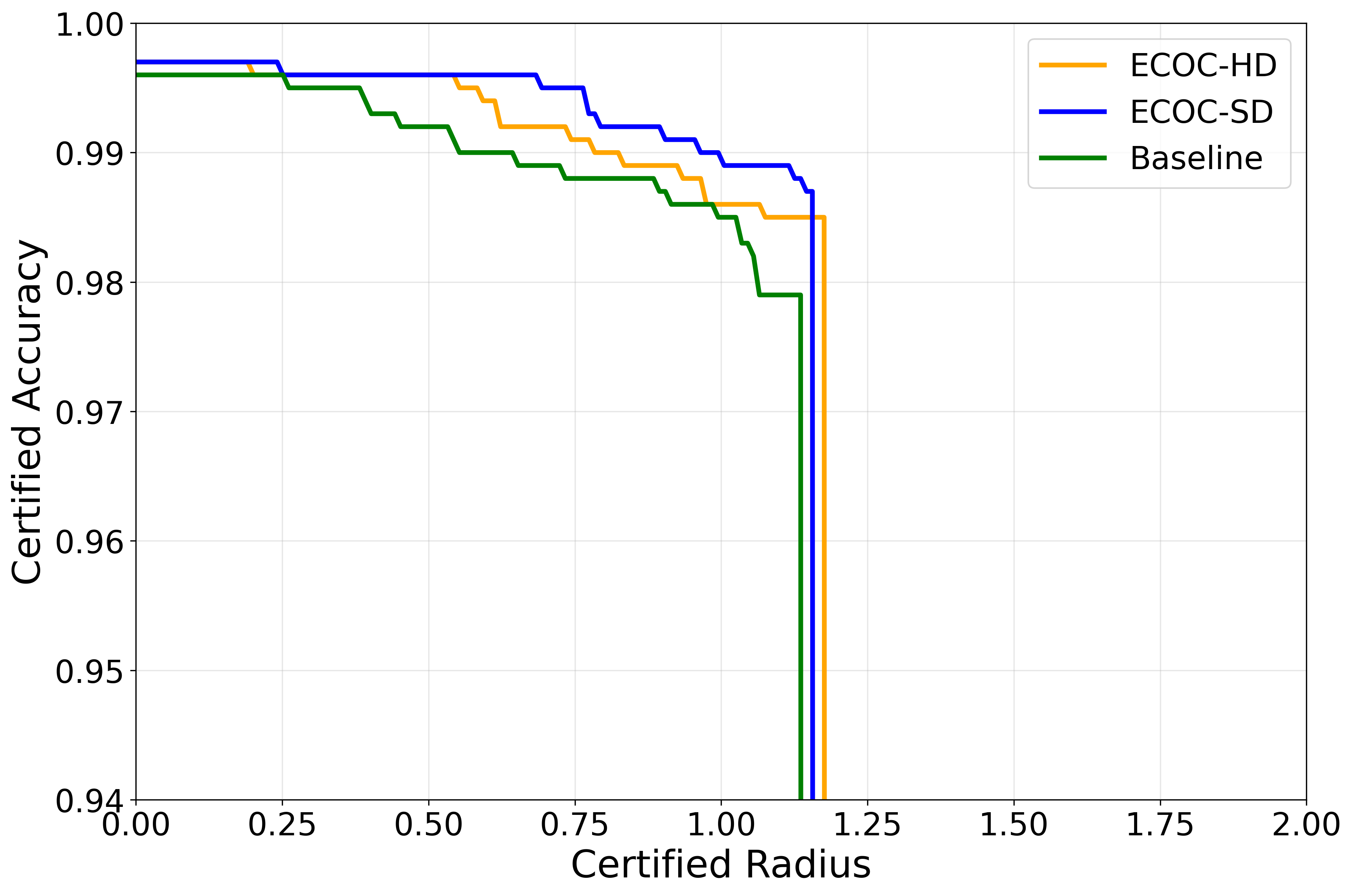}}
  \end{subcaptionbox}
  \hfill
  \begin{subcaptionbox}{$code=64$, $\sigma=0.5$\label{fig:mnist_r18_img9}}[0.32\textwidth]
    {\includegraphics[width=\linewidth]{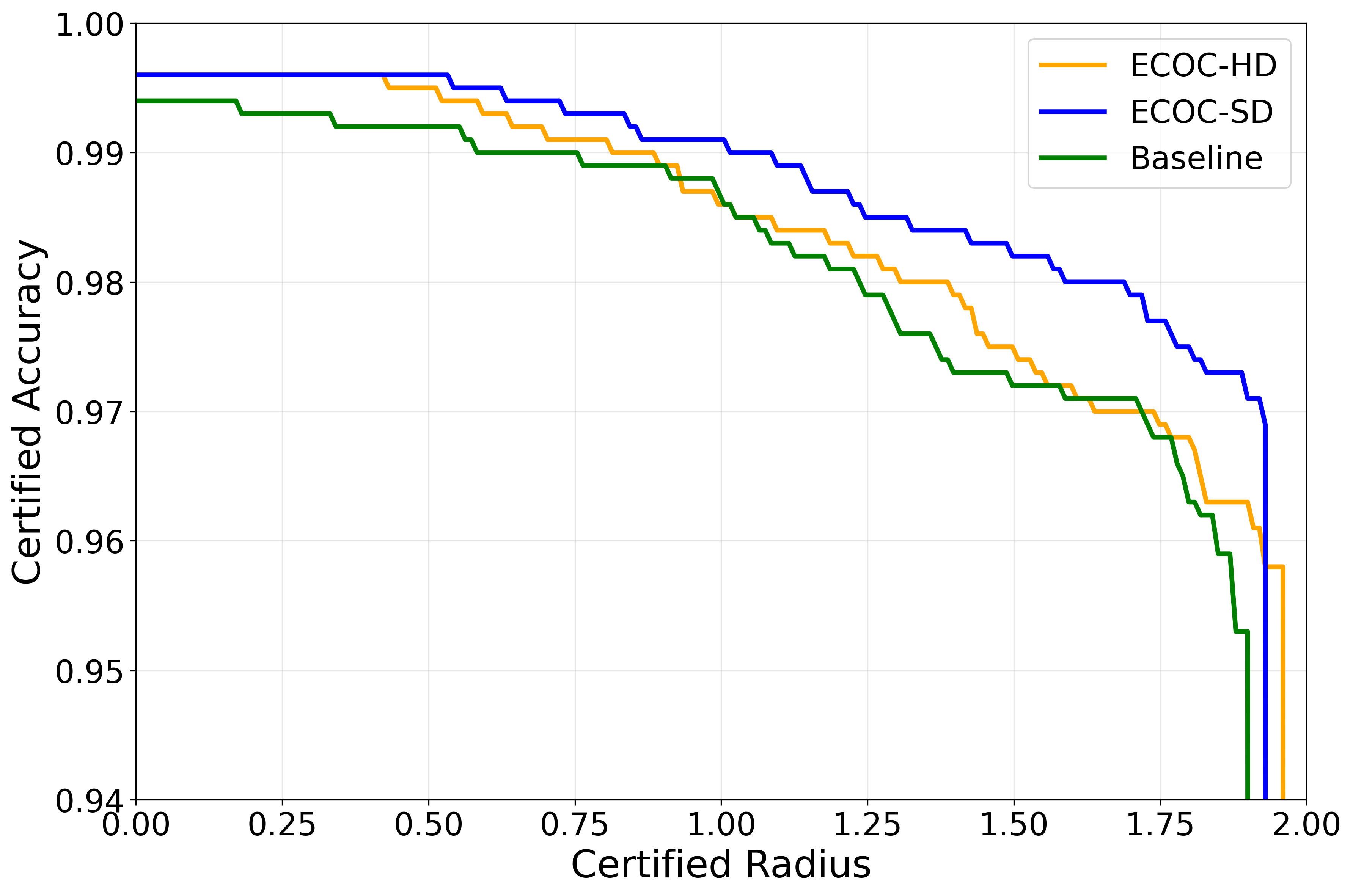}}
  \end{subcaptionbox}

  \caption{MNIST ResNet-18 Results.}
  \label{fig:mnist_resnet18_results}
\end{figure}

\begin{figure}[htbp]
  \centering
  \begin{subcaptionbox}{$code=16$, $\sigma=0.1$\label{fig:fmnist_r18_img1}}[0.32\textwidth]
    {\includegraphics[width=\linewidth]{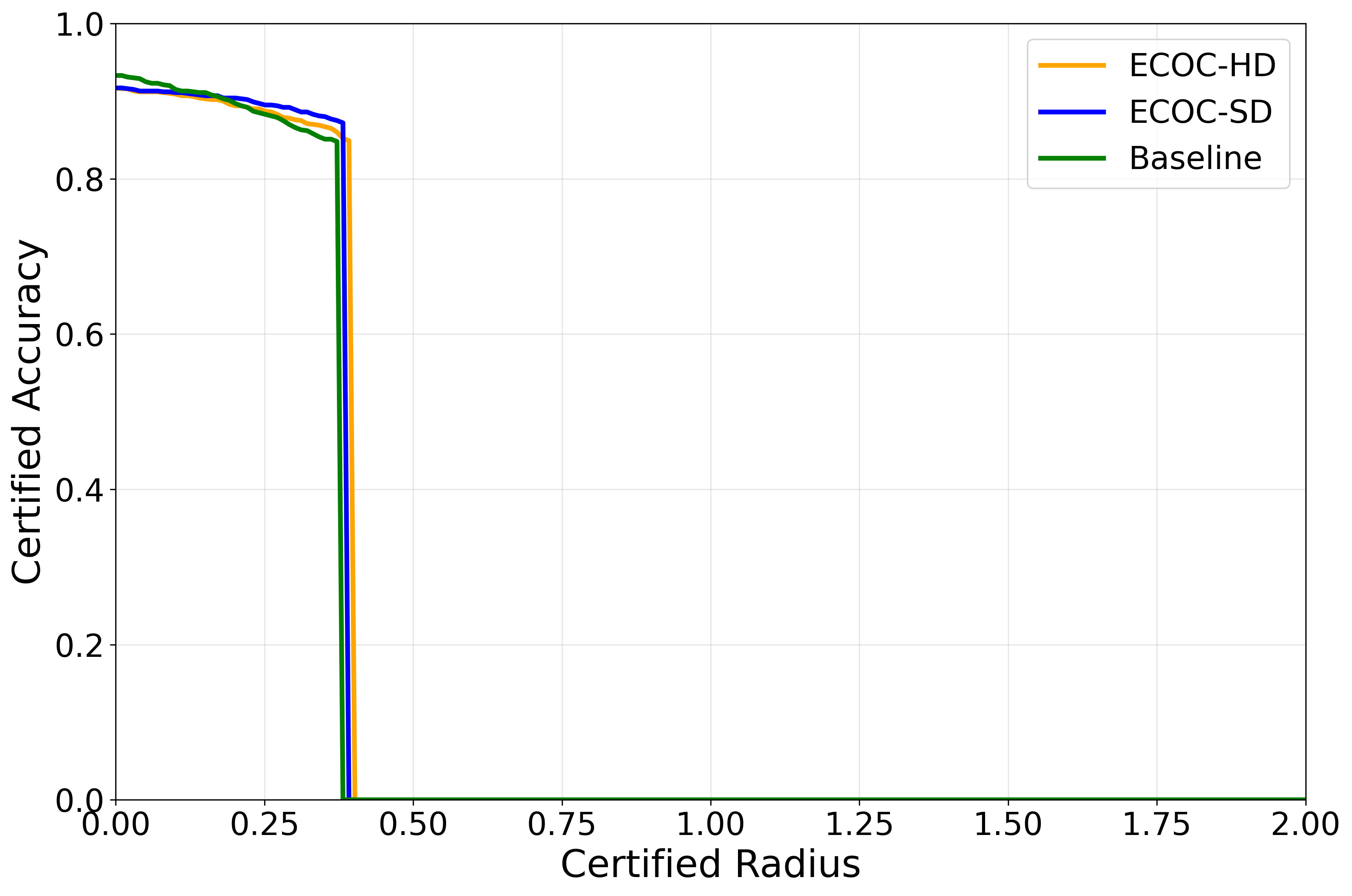}}
  \end{subcaptionbox}
  \hfill
  \begin{subcaptionbox}{$code=16$, $\sigma=0.3$\label{fig:fmnist_r18_img2}}[0.32\textwidth]
    {\includegraphics[width=\linewidth]{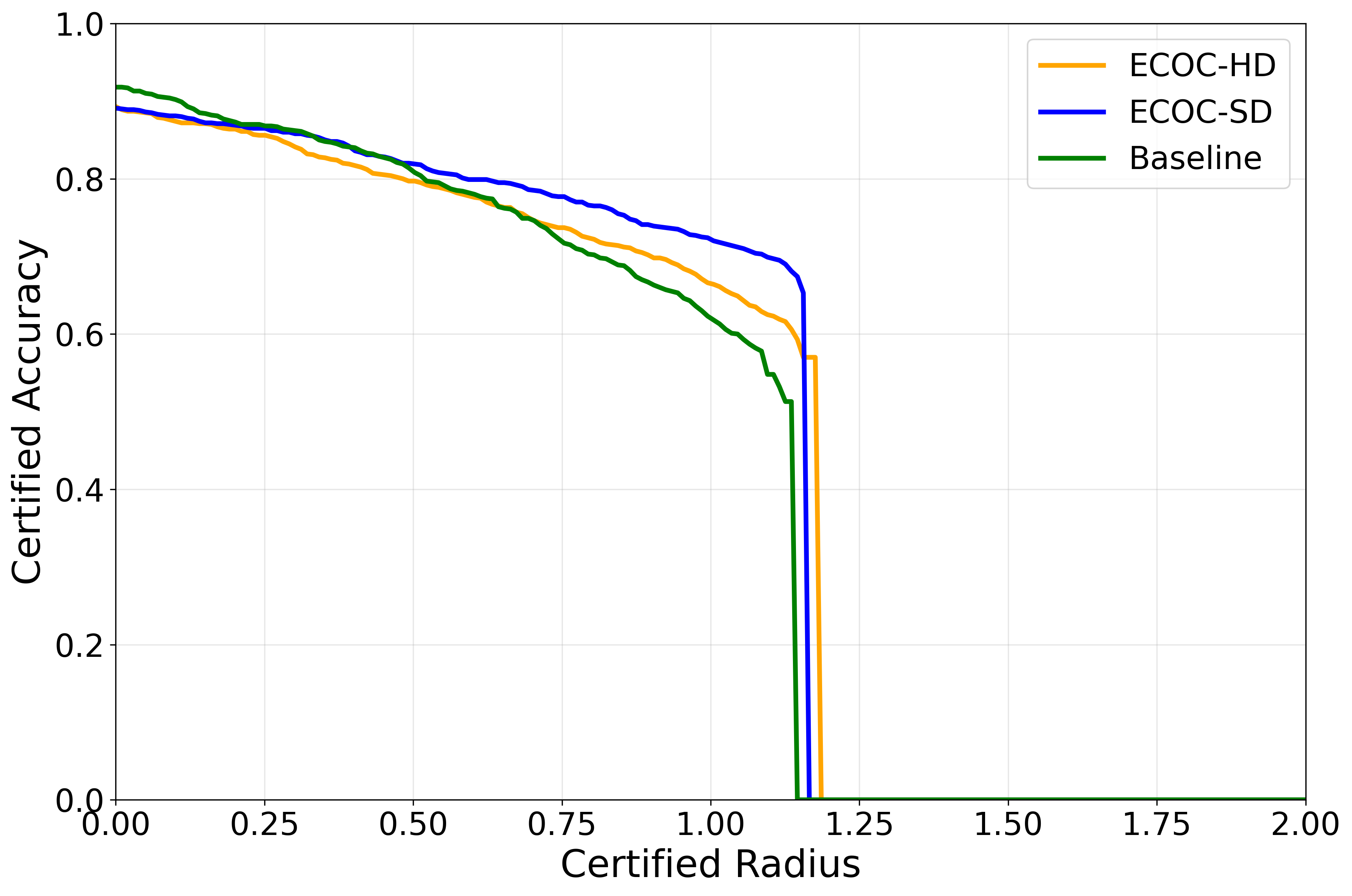}}
  \end{subcaptionbox}
  \hfill
  \begin{subcaptionbox}{$code=16$, $\sigma=0.5$\label{fig:fmnist_r18_img3}}[0.32\textwidth]
    {\includegraphics[width=\linewidth]{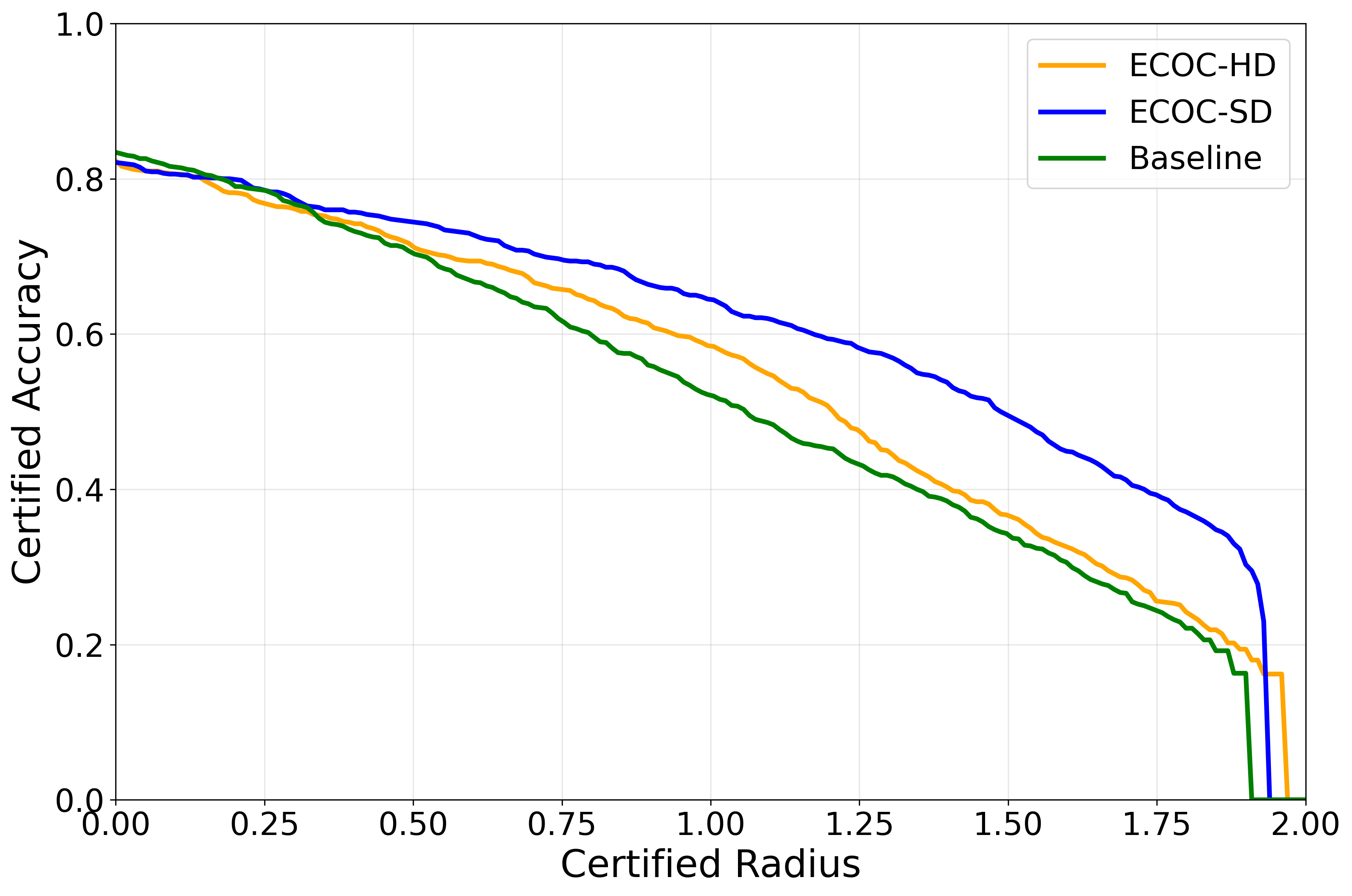}}
  \end{subcaptionbox}

  \vspace{1em} 

  \begin{subcaptionbox}{$code=32$, $\sigma=0.1$\label{fig:fmnist_r18_img4}}[0.32\textwidth]
    {\includegraphics[width=\linewidth]{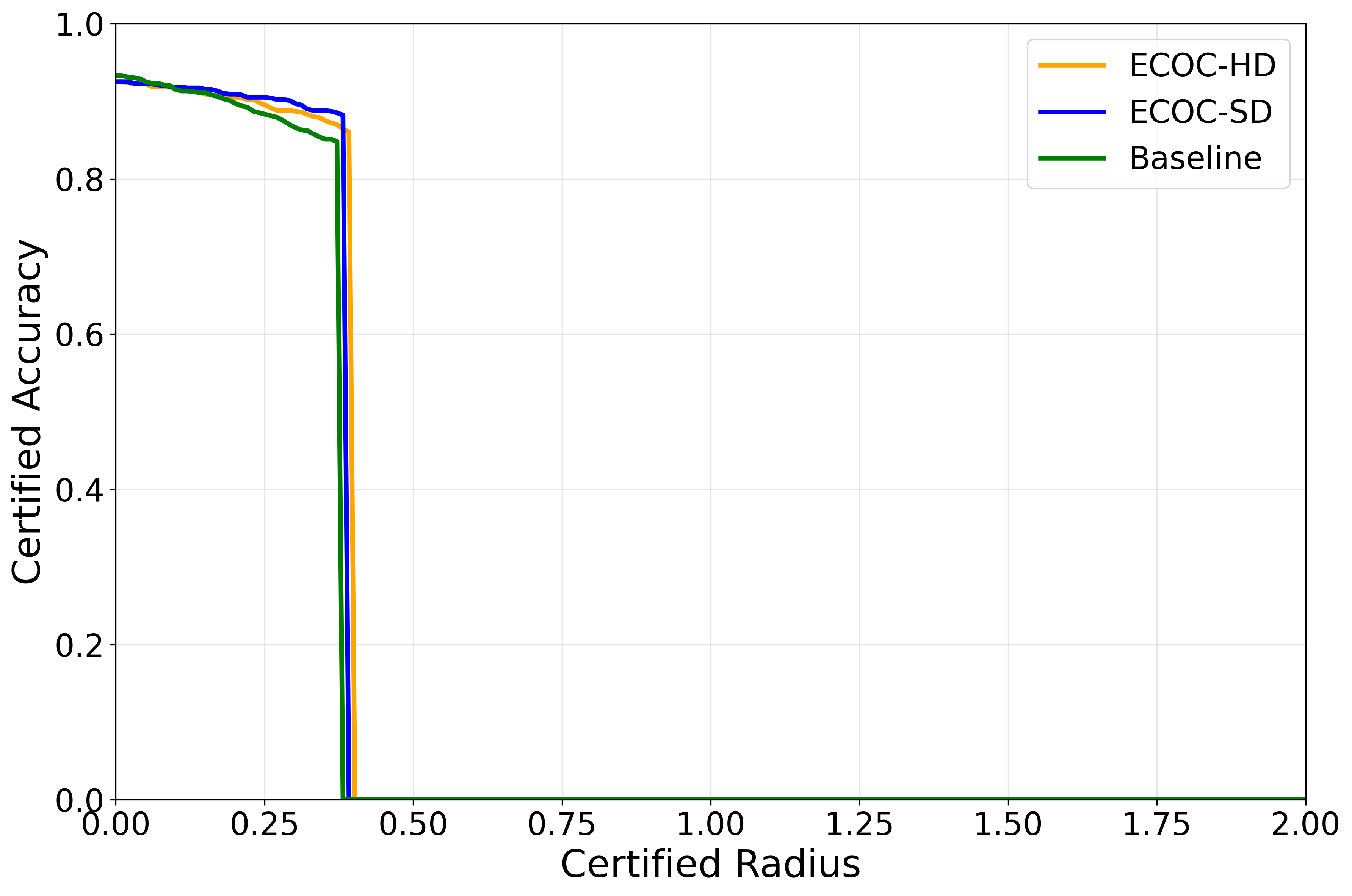}}
  \end{subcaptionbox}
  \hfill
  \begin{subcaptionbox}{$code=32$, $\sigma=0.3$\label{fig:fmnist_r18_img5}}[0.32\textwidth]
    {\includegraphics[width=\linewidth]{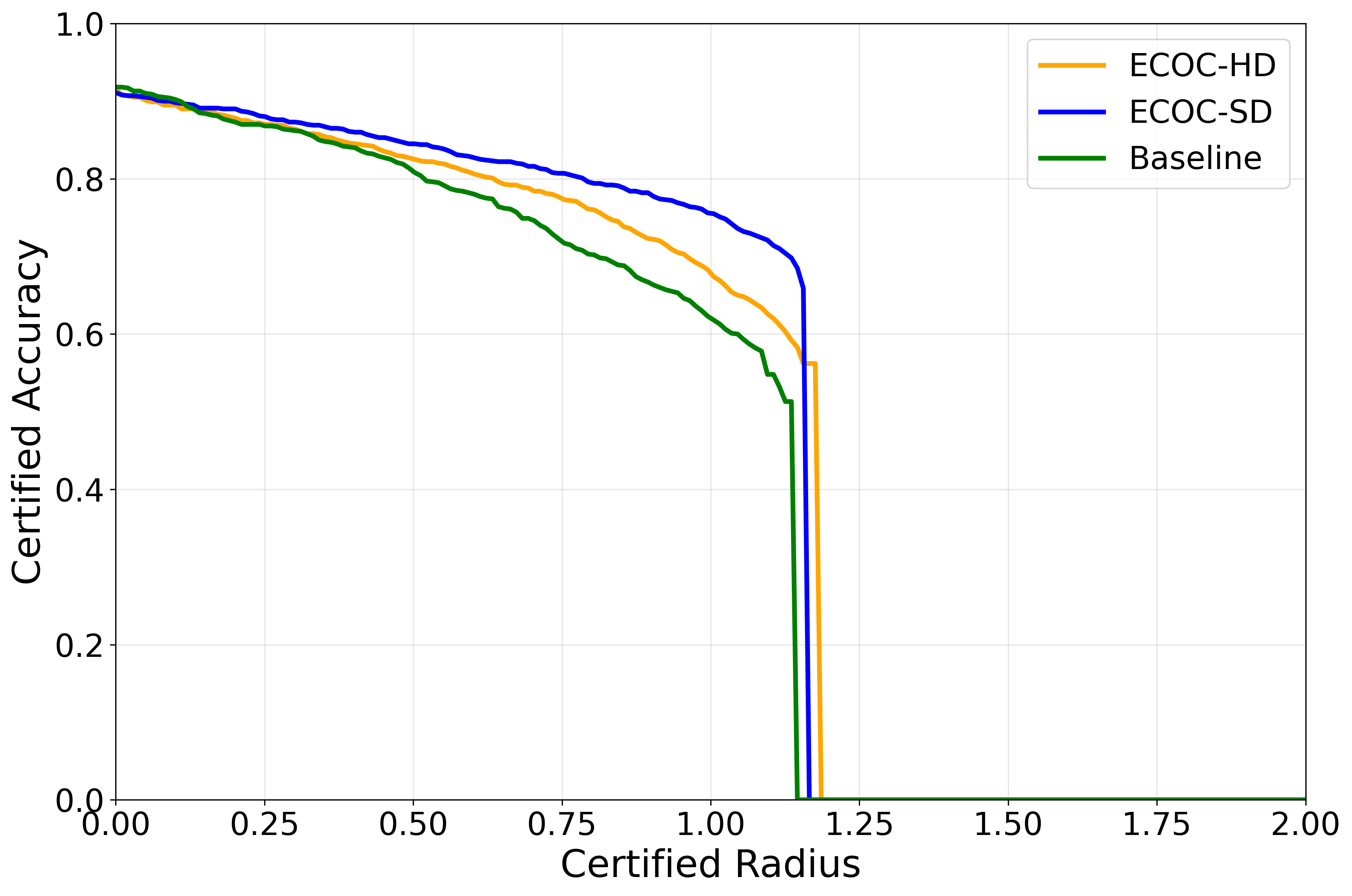}}
  \end{subcaptionbox}
  \hfill
  \begin{subcaptionbox}{$code=32$, $\sigma=0.5$\label{fig:fmnist_r18_img6}}[0.32\textwidth]
    {\includegraphics[width=\linewidth]{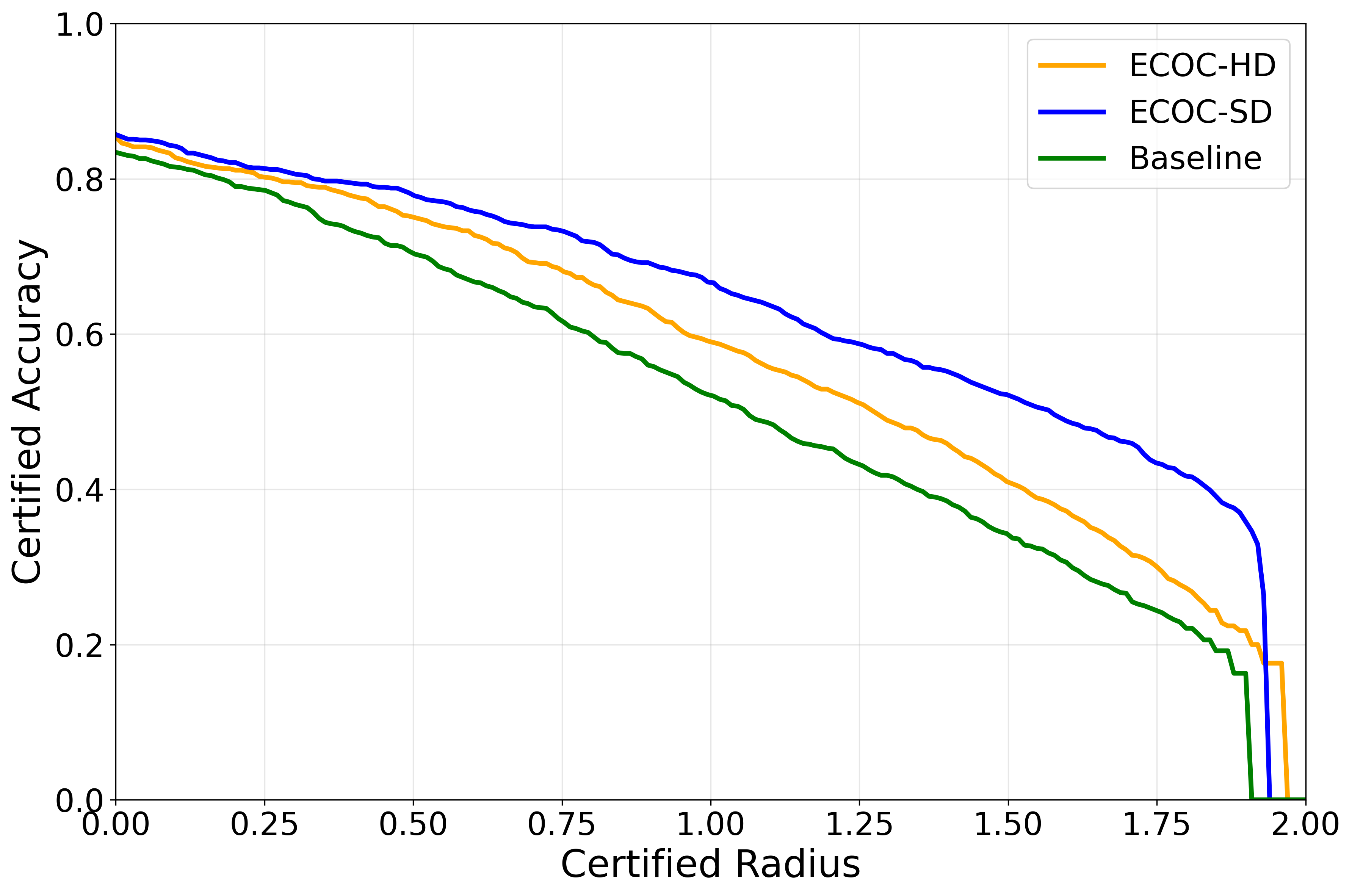}}
  \end{subcaptionbox}

  \vspace{1em}

  \begin{subcaptionbox}{$code=64$, $\sigma=0.1$\label{fig:fmnist_r18_img7}}[0.32\textwidth]
    {\includegraphics[width=\linewidth]{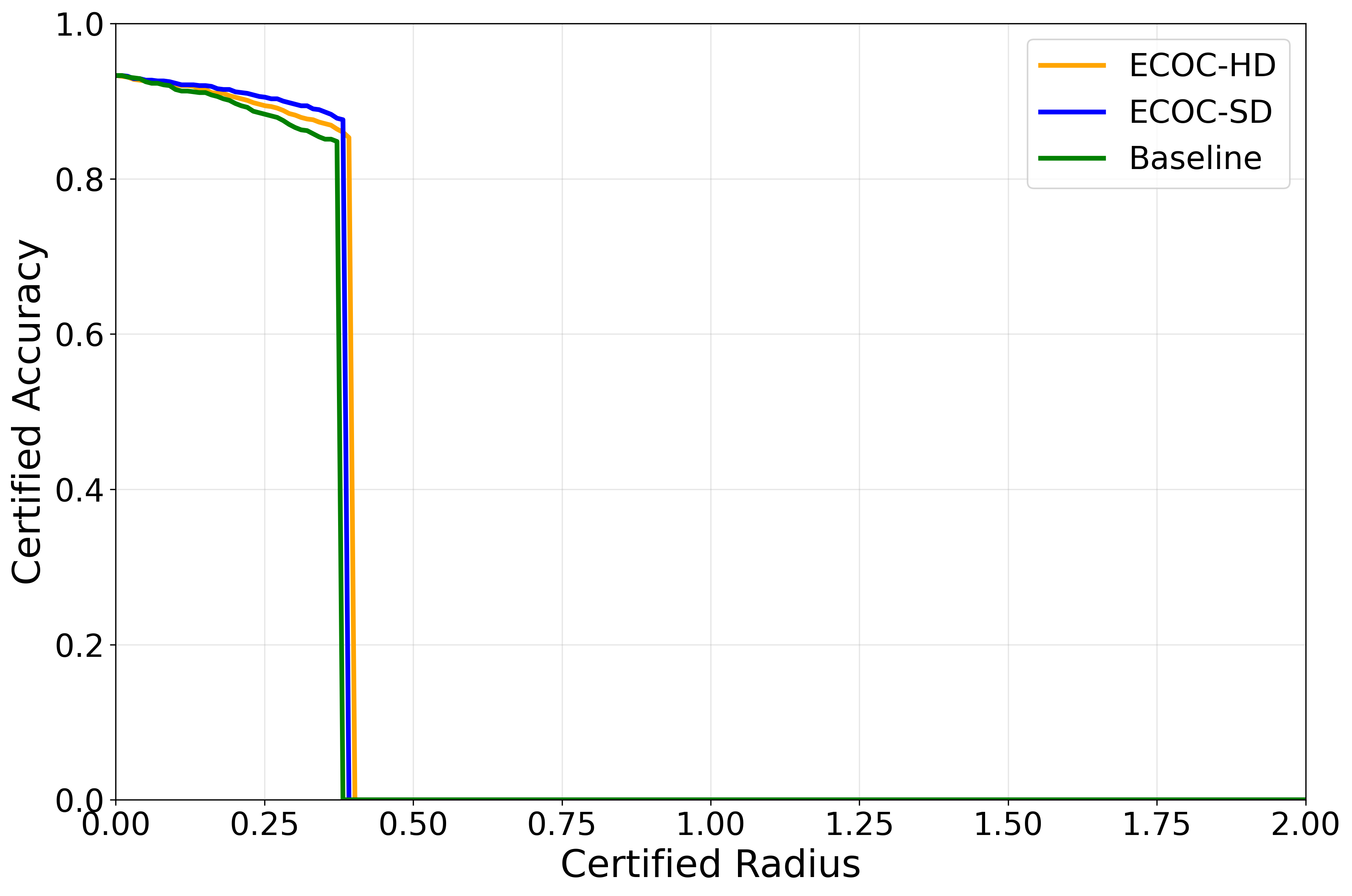}}
  \end{subcaptionbox}
  \hfill
  \begin{subcaptionbox}{$code=64$, $\sigma=0.3$\label{fig:fmnist_r18_img8}}[0.32\textwidth]
    {\includegraphics[width=\linewidth]{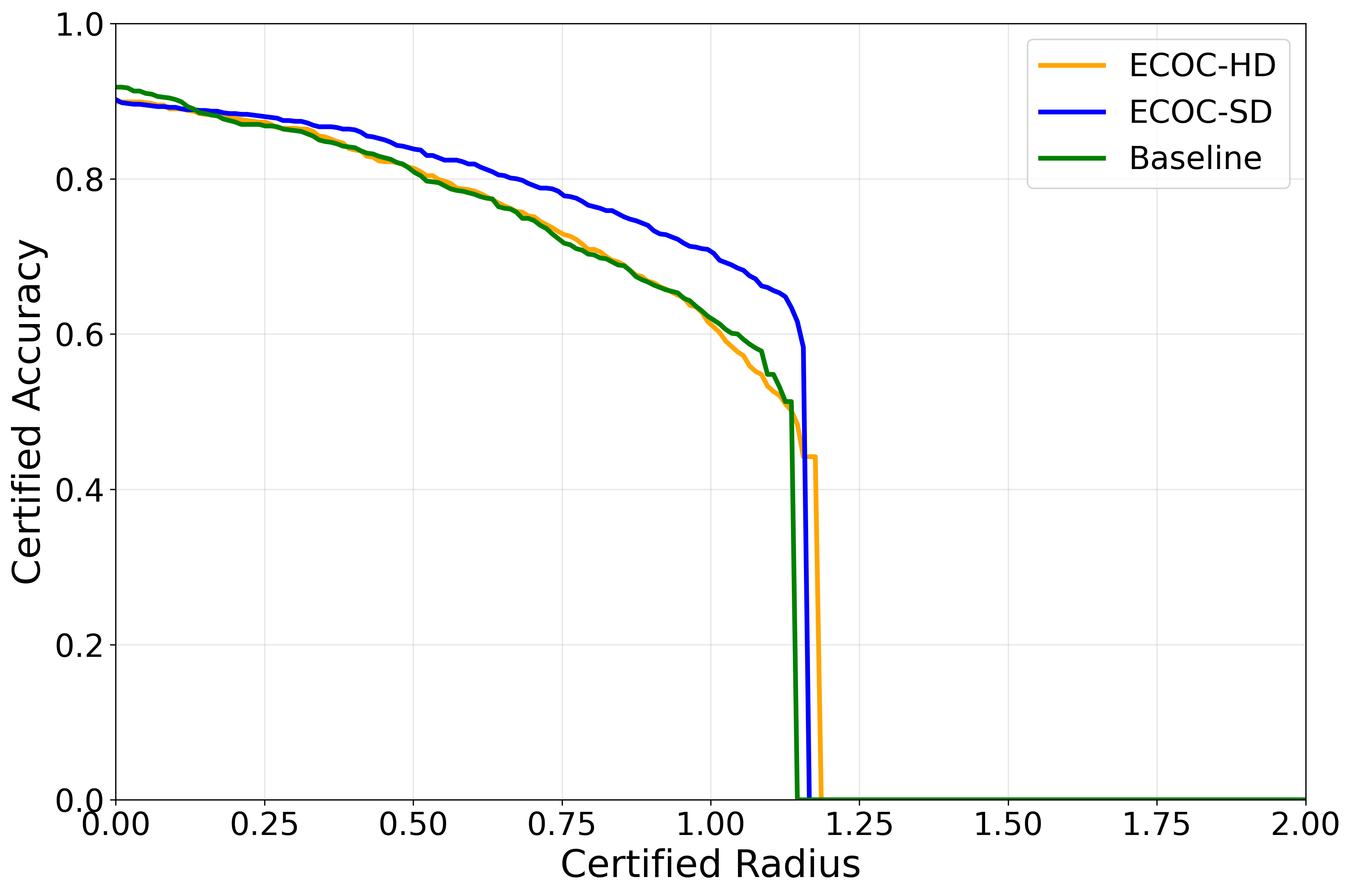}}
  \end{subcaptionbox}
  \hfill
  \begin{subcaptionbox}{$code=64$, $\sigma=0.5$\label{fig:fmnist_r18_img9}}[0.32\textwidth]
    {\includegraphics[width=\linewidth]{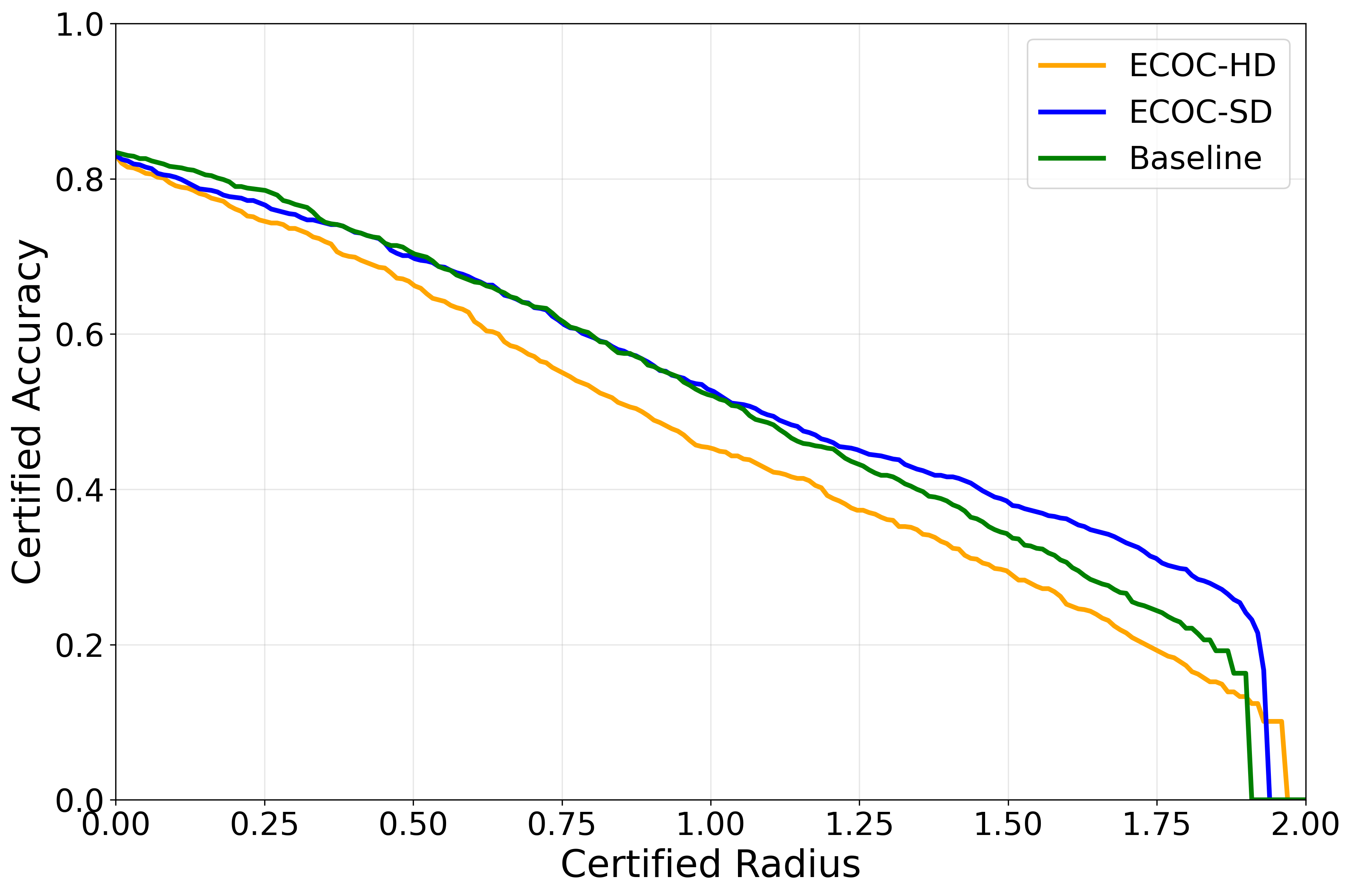}}
  \end{subcaptionbox}

  \caption{FMNIST ResNet-18 Results.}
  \label{fig:fashion_mnist_resnet18_results}
\end{figure}

\begin{figure}[htbp]
  \centering
  \begin{subcaptionbox}{$code=16$, $\sigma=0.1$\label{fig:cifar10_r18_img1}}[0.32\textwidth]
    {\includegraphics[width=\linewidth]{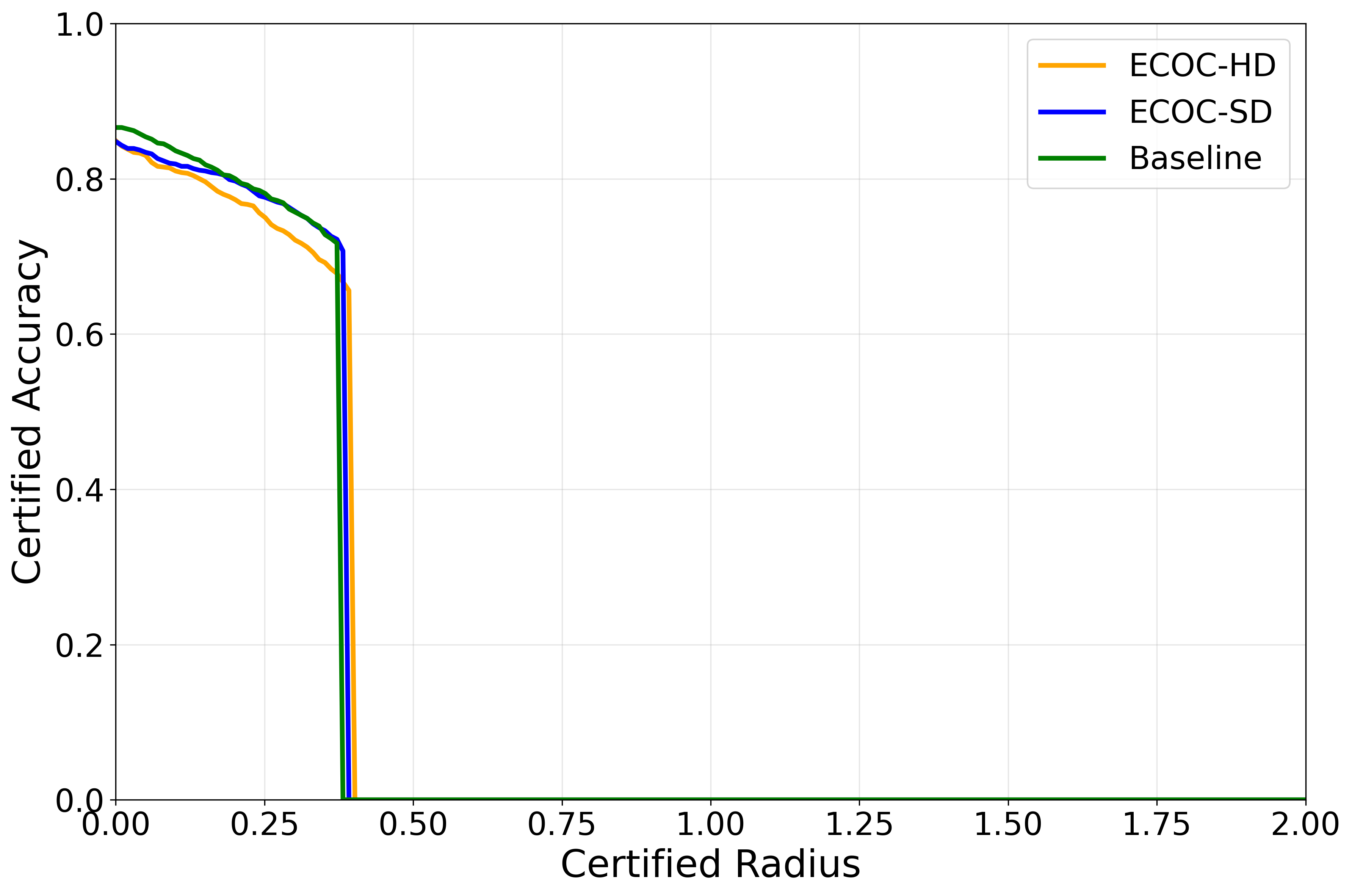}}
  \end{subcaptionbox}
  \hfill
  \begin{subcaptionbox}{$code=16$, $\sigma=0.3$\label{fig:cifar10_r18_img2}}[0.32\textwidth]
    {\includegraphics[width=\linewidth]{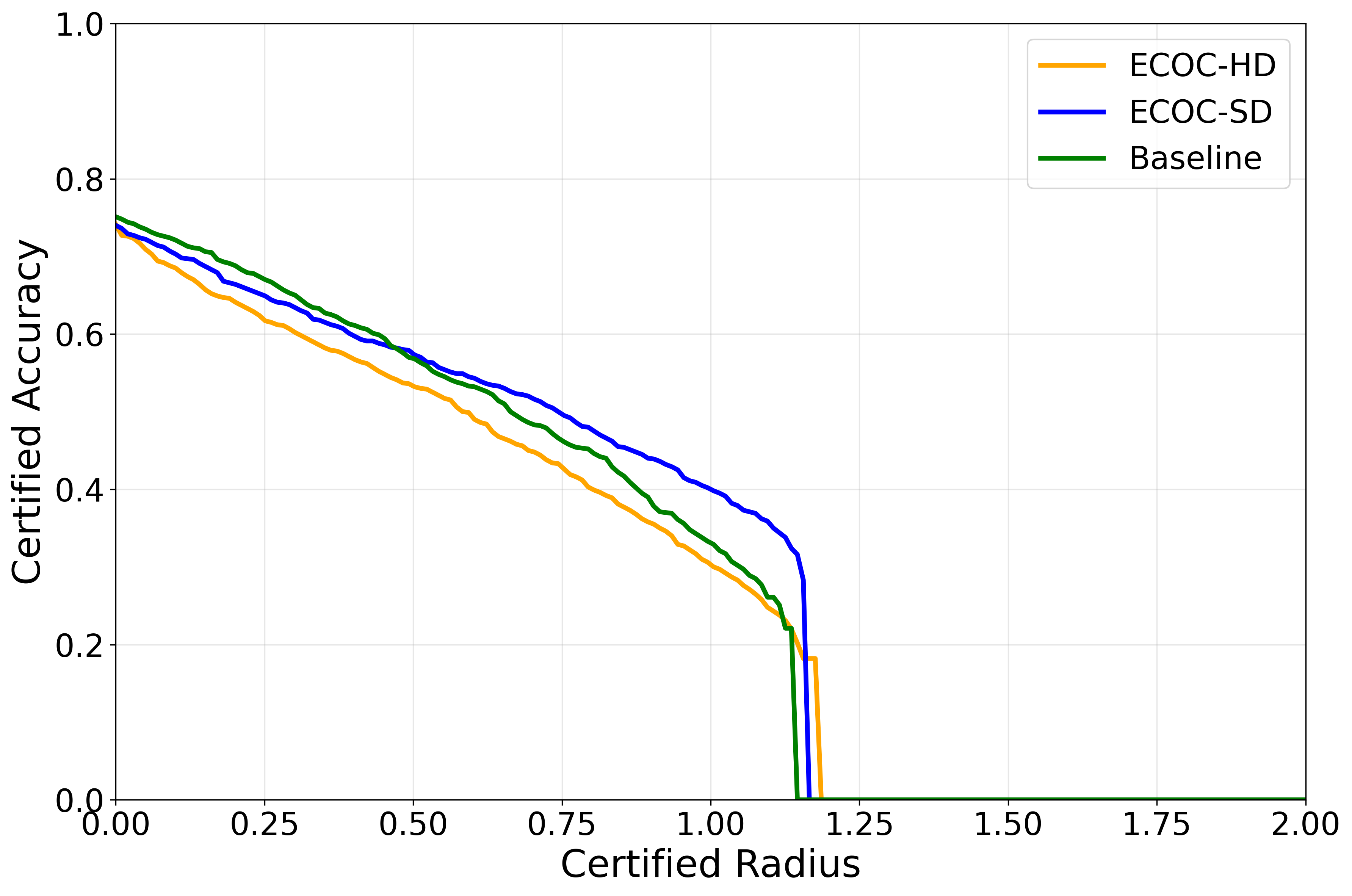}}
  \end{subcaptionbox}
  \hfill
  \begin{subcaptionbox}{$code=16$, $\sigma=0.5$\label{fig:cifar10_r18_img3}}[0.32\textwidth]
    {\includegraphics[width=\linewidth]{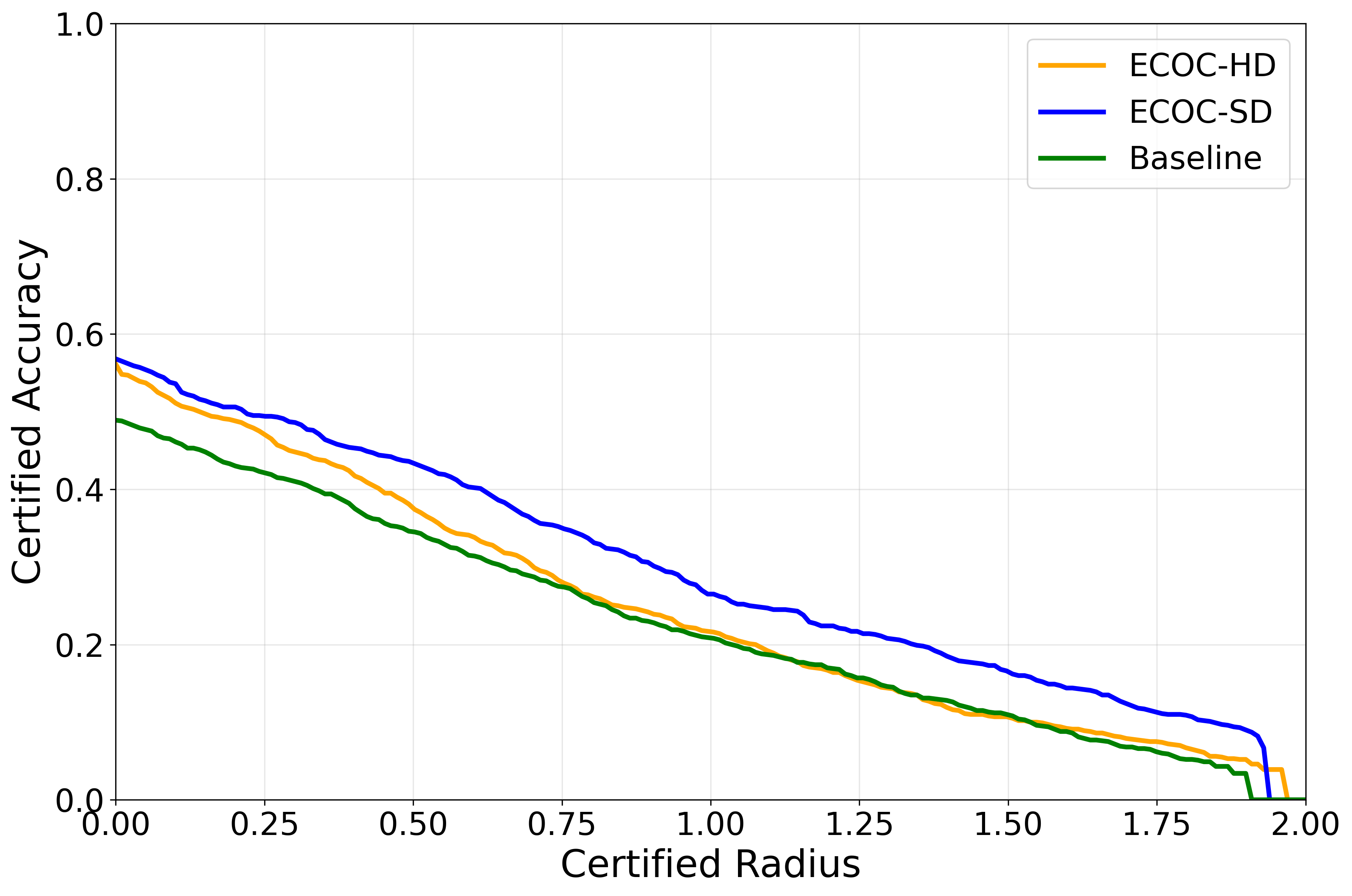}}
  \end{subcaptionbox}

  \vspace{1em} 

  \begin{subcaptionbox}{$code=32$, $\sigma=0.1$\label{fig:cifar10_r18_img4}}[0.32\textwidth]
    {\includegraphics[width=\linewidth]{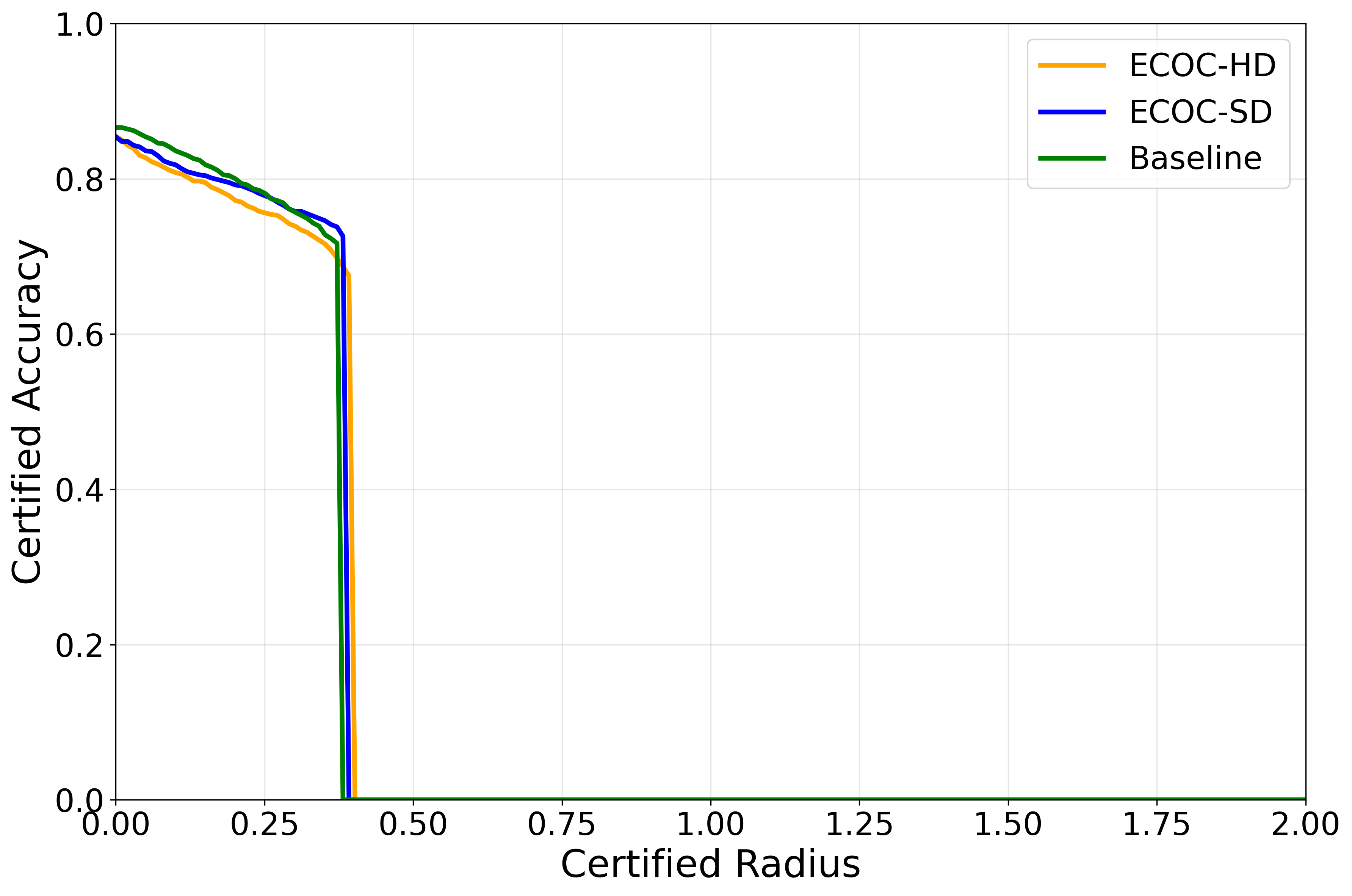}}
  \end{subcaptionbox}
  \hfill
  \begin{subcaptionbox}{$code=32$, $\sigma=0.3$\label{fig:cifar10_r18_img5}}[0.32\textwidth]
    {\includegraphics[width=\linewidth]{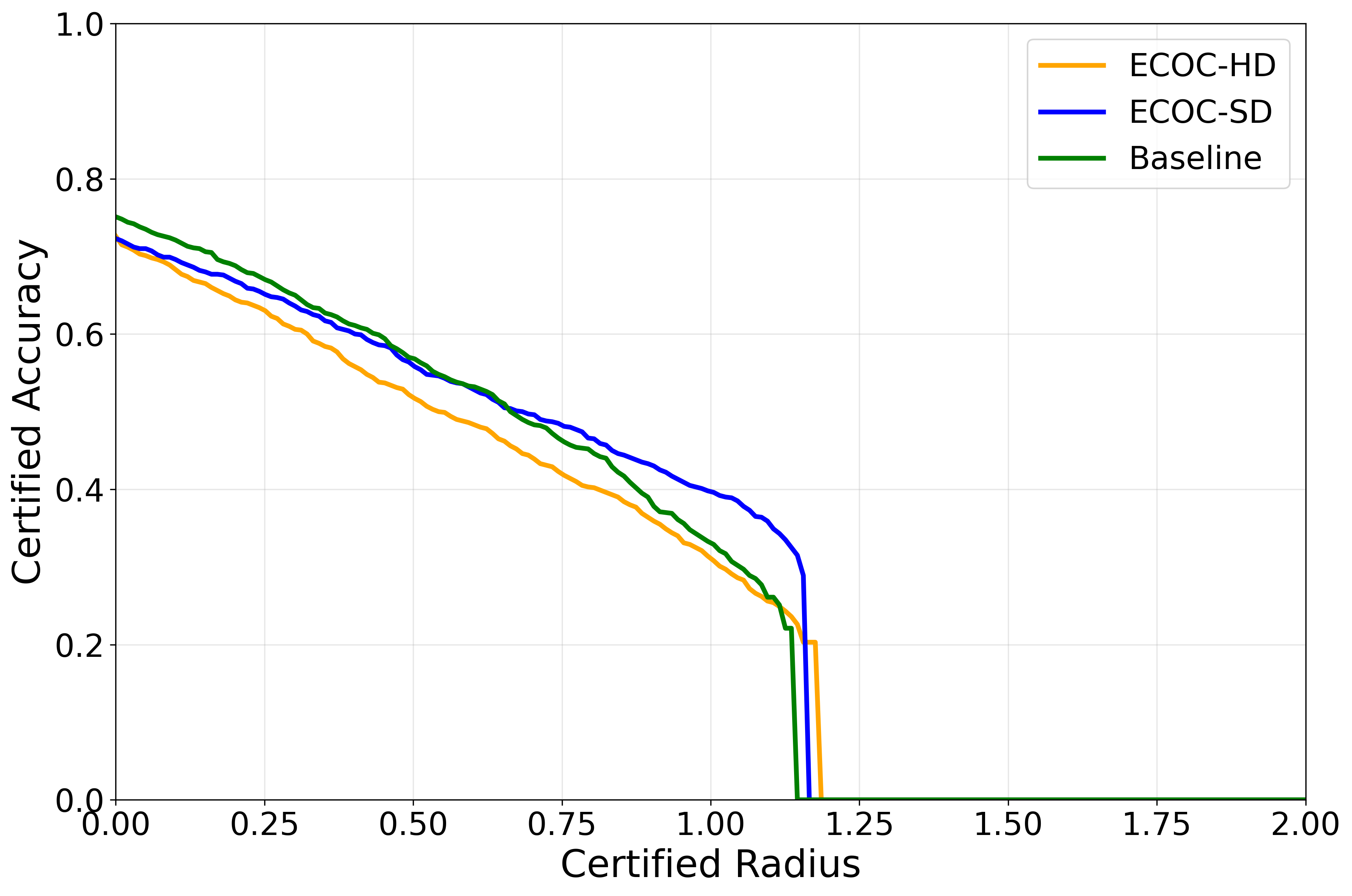}}
  \end{subcaptionbox}
  \hfill
  \begin{subcaptionbox}{$code=32$, $\sigma=0.5$\label{fig:cifar10_r18_img6}}[0.32\textwidth]
    {\includegraphics[width=\linewidth]{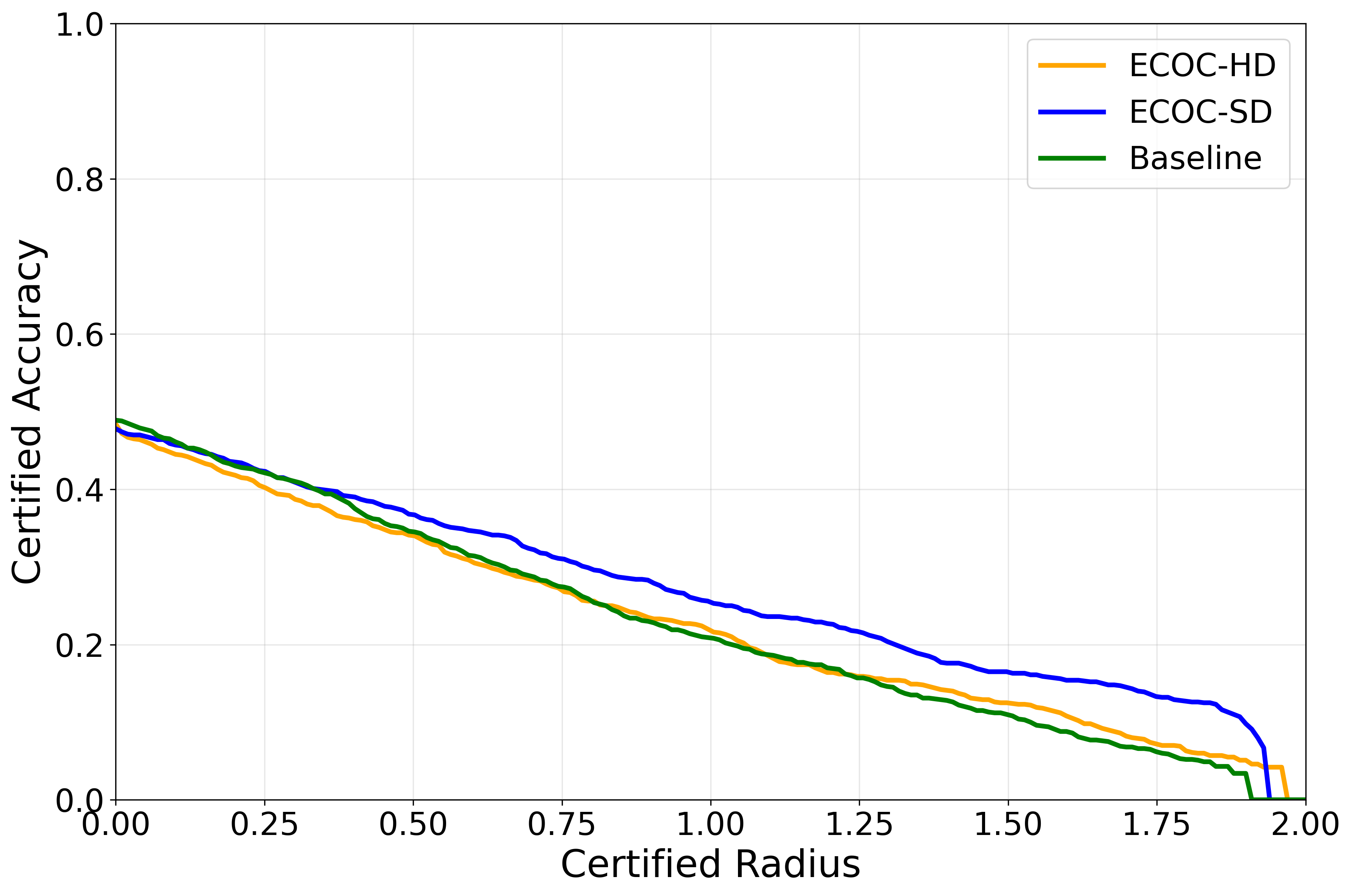}}
  \end{subcaptionbox}

  \vspace{1em}

  \begin{subcaptionbox}{$code=64$, $\sigma=0.1$\label{fig:cifar10_r18_img7}}[0.32\textwidth]
    {\includegraphics[width=\linewidth]{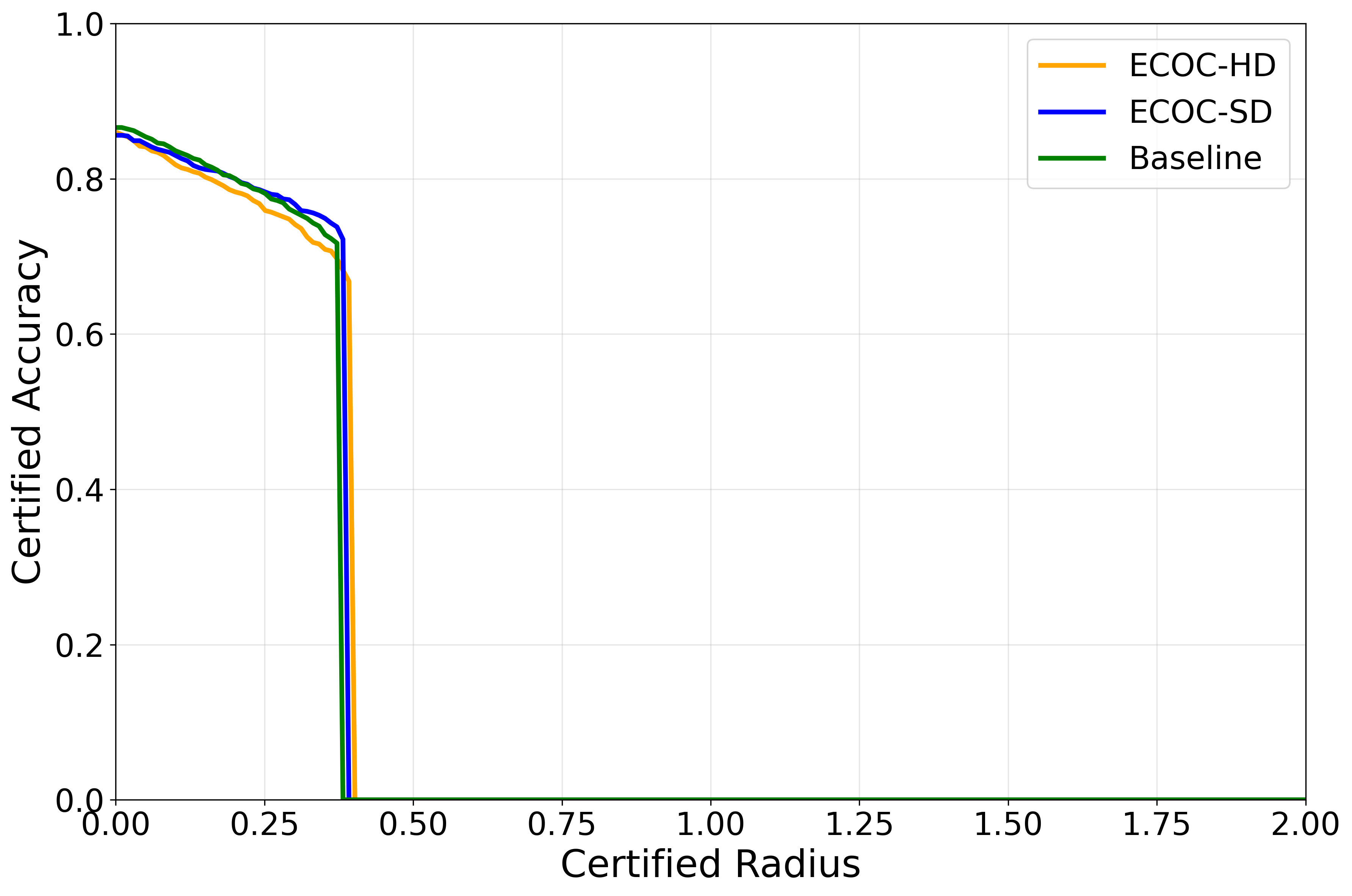}}
  \end{subcaptionbox}
  \hfill
  \begin{subcaptionbox}{$code=64$, $\sigma=0.3$\label{fig:cifar10_r18_img8}}[0.32\textwidth]
    {\includegraphics[width=\linewidth]{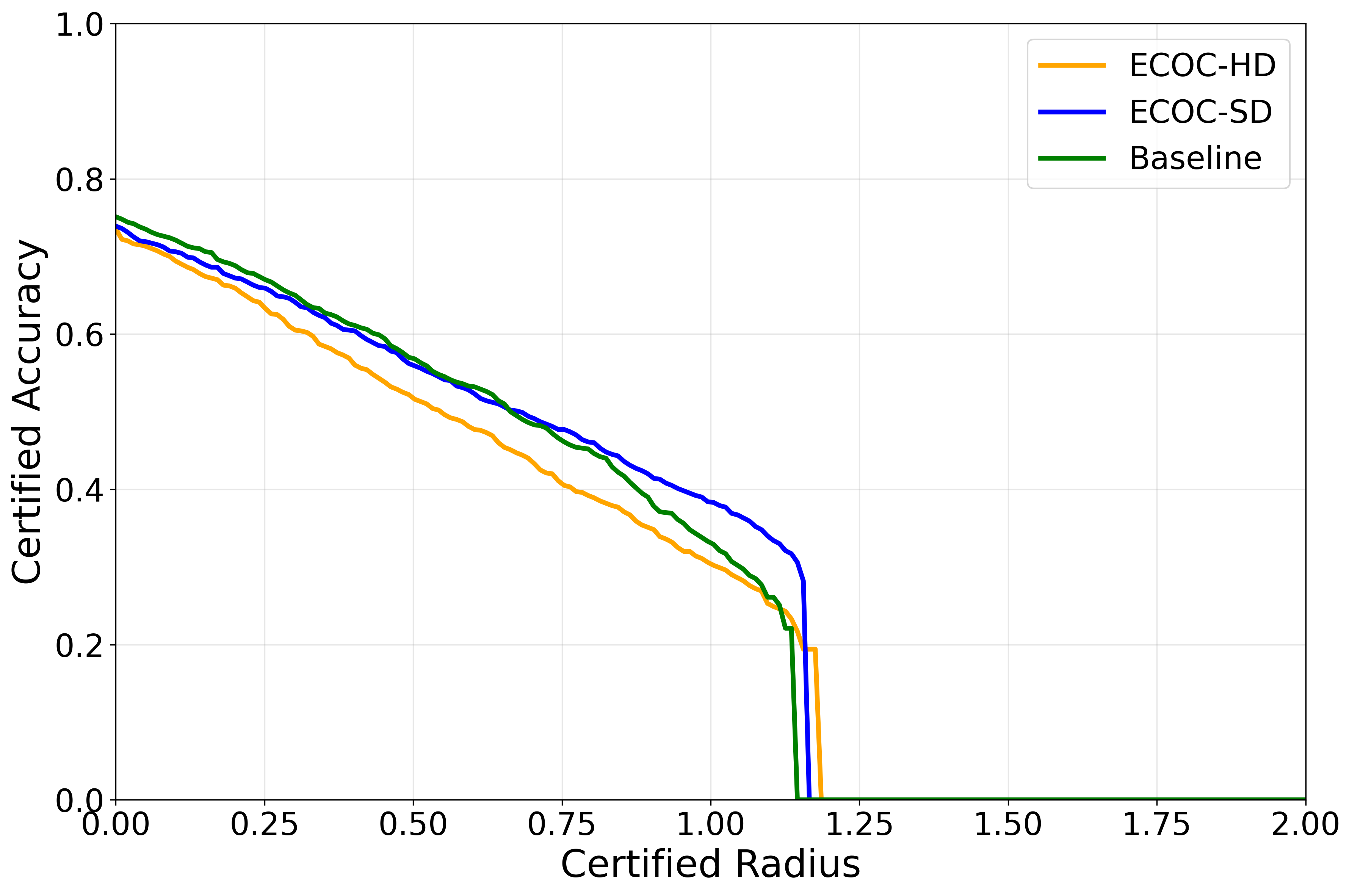}}
  \end{subcaptionbox}
  \hfill
  \begin{subcaptionbox}{$code=64$, $\sigma=0.5$\label{fig:cifar10_r18_img9}}[0.32\textwidth]
    {\includegraphics[width=\linewidth]{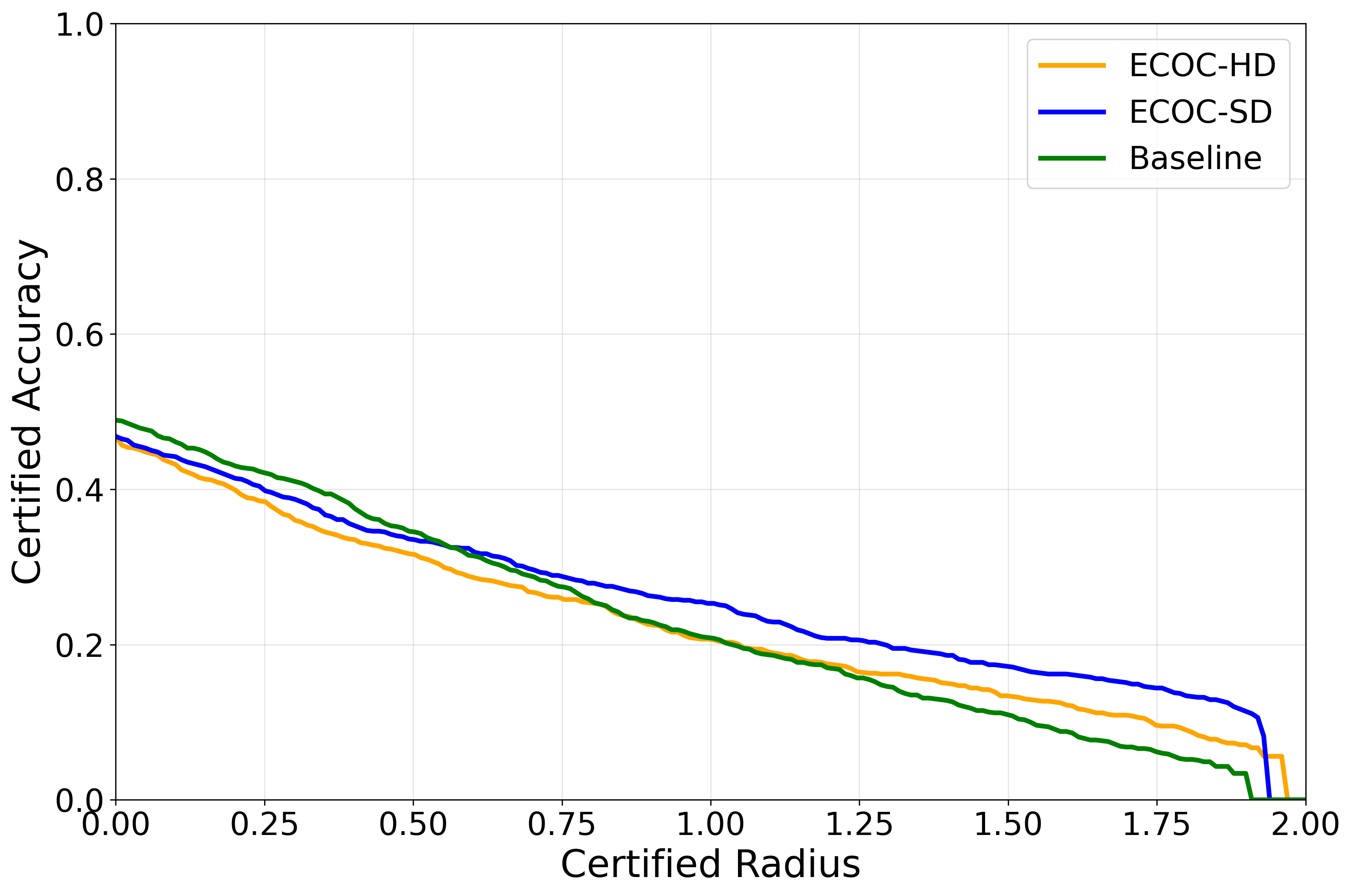}}
  \end{subcaptionbox}

  \caption{CIFAR-10 ResNet-18 Results.}
  \label{fig:cifar10_resnet18_results}
\end{figure}

\begin{figure}[htbp]
  \centering
  \begin{subcaptionbox}{$code=128$, $\sigma=0.1$\label{fig:cifar100_r18_img1}}[0.32\textwidth]
    {\includegraphics[width=\linewidth]{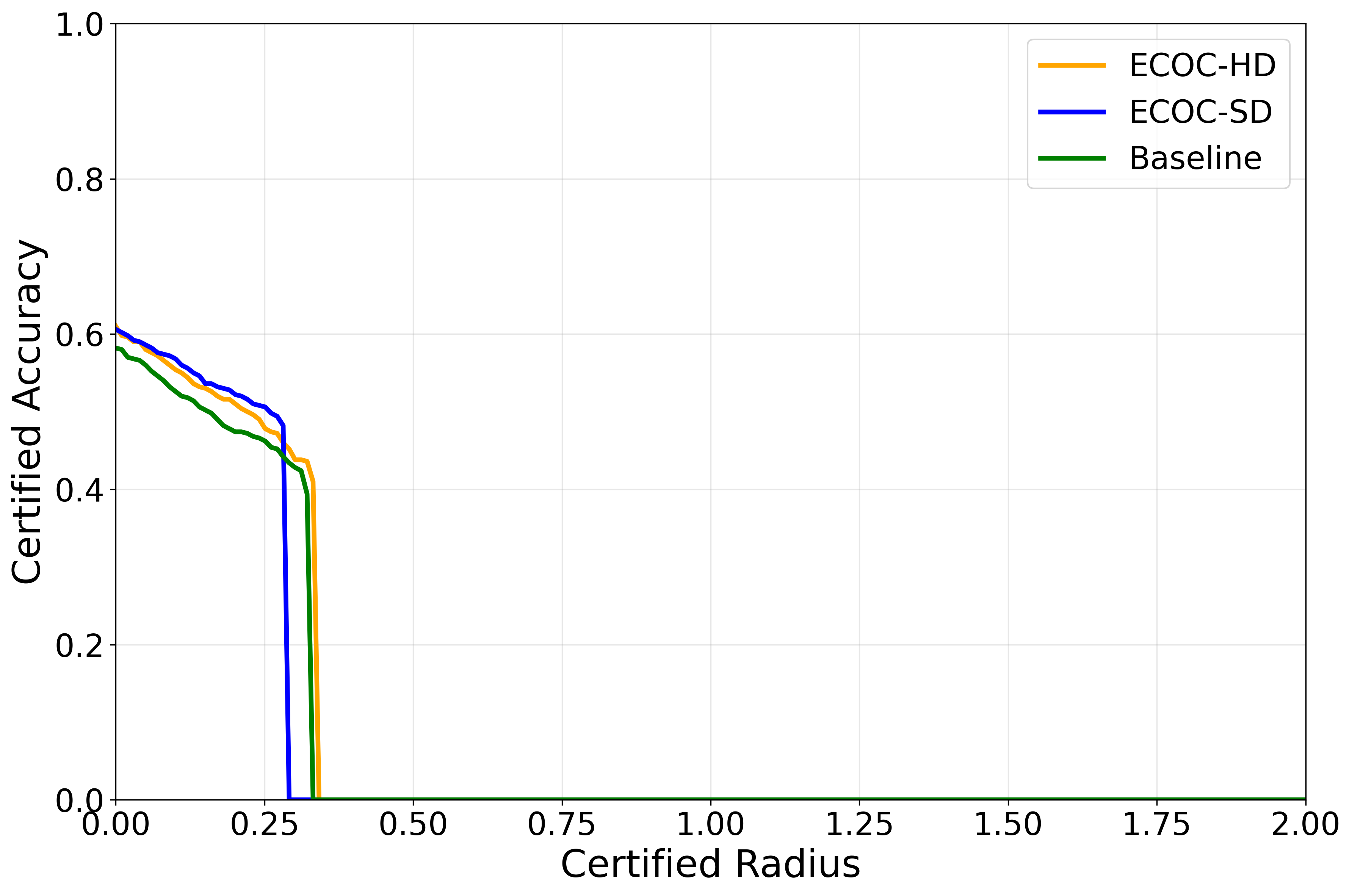}}
  \end{subcaptionbox}
  \hfill
  \begin{subcaptionbox}{$code=128$, $\sigma=0.3$\label{fig:cifar100_r18_img2}}[0.32\textwidth]
    {\includegraphics[width=\linewidth]{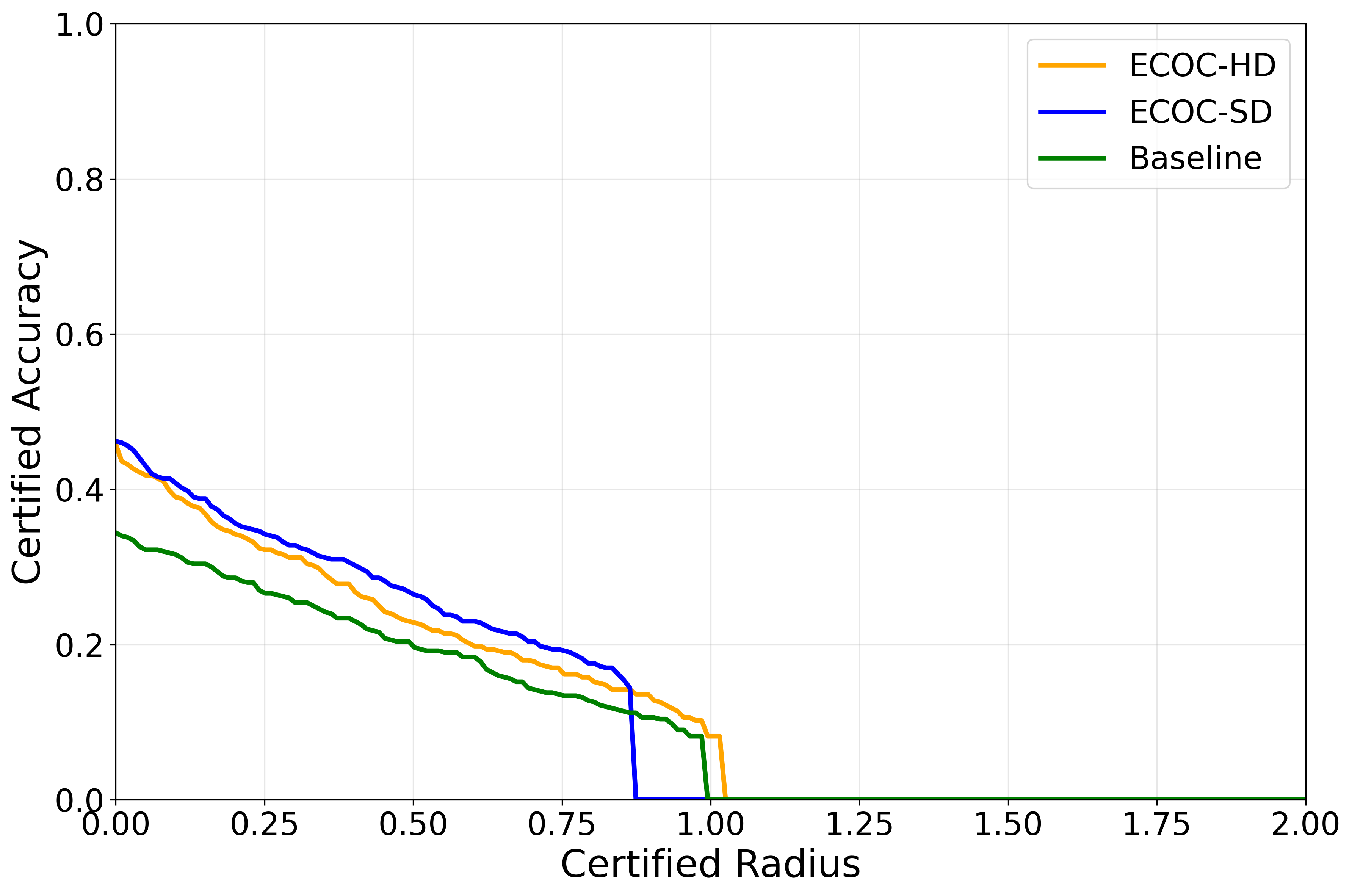}}
  \end{subcaptionbox}
  \hfill
  \begin{subcaptionbox}{$code=128$, $\sigma=0.5$\label{fig:cifar100_r18_img3}}[0.32\textwidth]
    {\includegraphics[width=\linewidth]{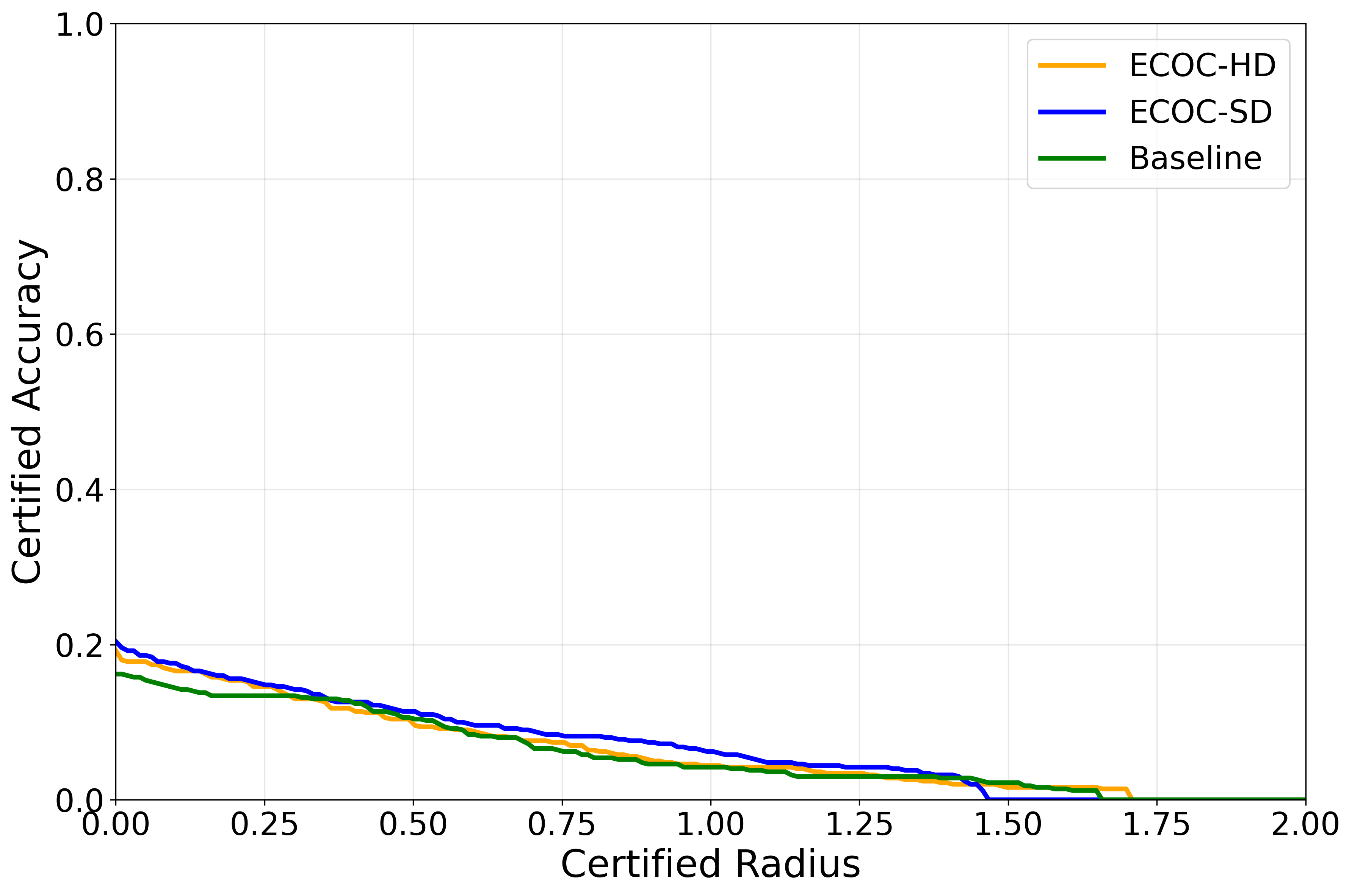}}
  \end{subcaptionbox}

  \vspace{1em} 

  \begin{subcaptionbox}{$code=256$, $\sigma=0.1$\label{fig:cifar100_r18_img4}}[0.32\textwidth]
    {\includegraphics[width=\linewidth]{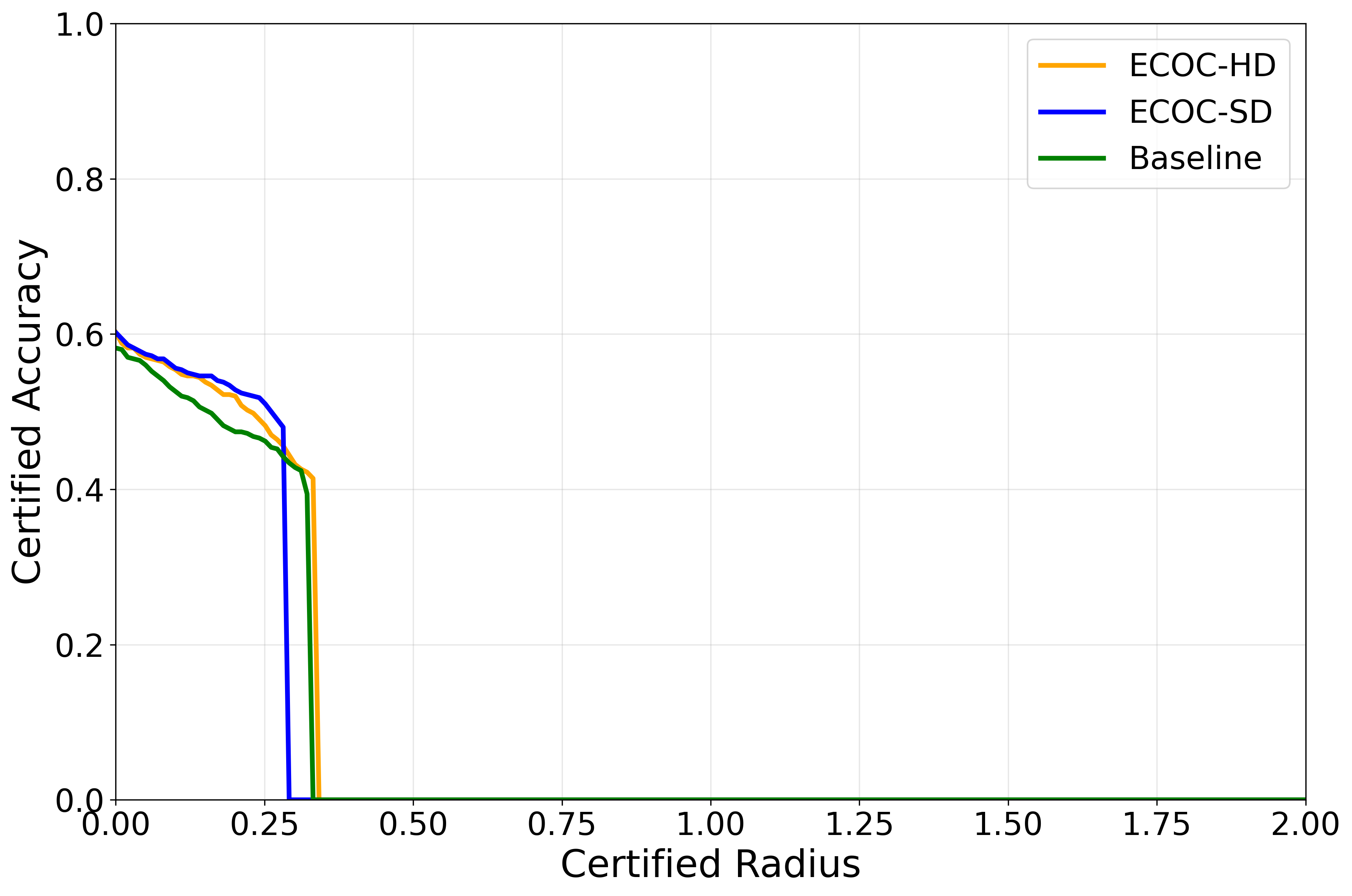}}
  \end{subcaptionbox}
  \hfill
  \begin{subcaptionbox}{$code=256$, $\sigma=0.3$\label{fig:cifar100_r18_img5}}[0.32\textwidth]
    {\includegraphics[width=\linewidth]{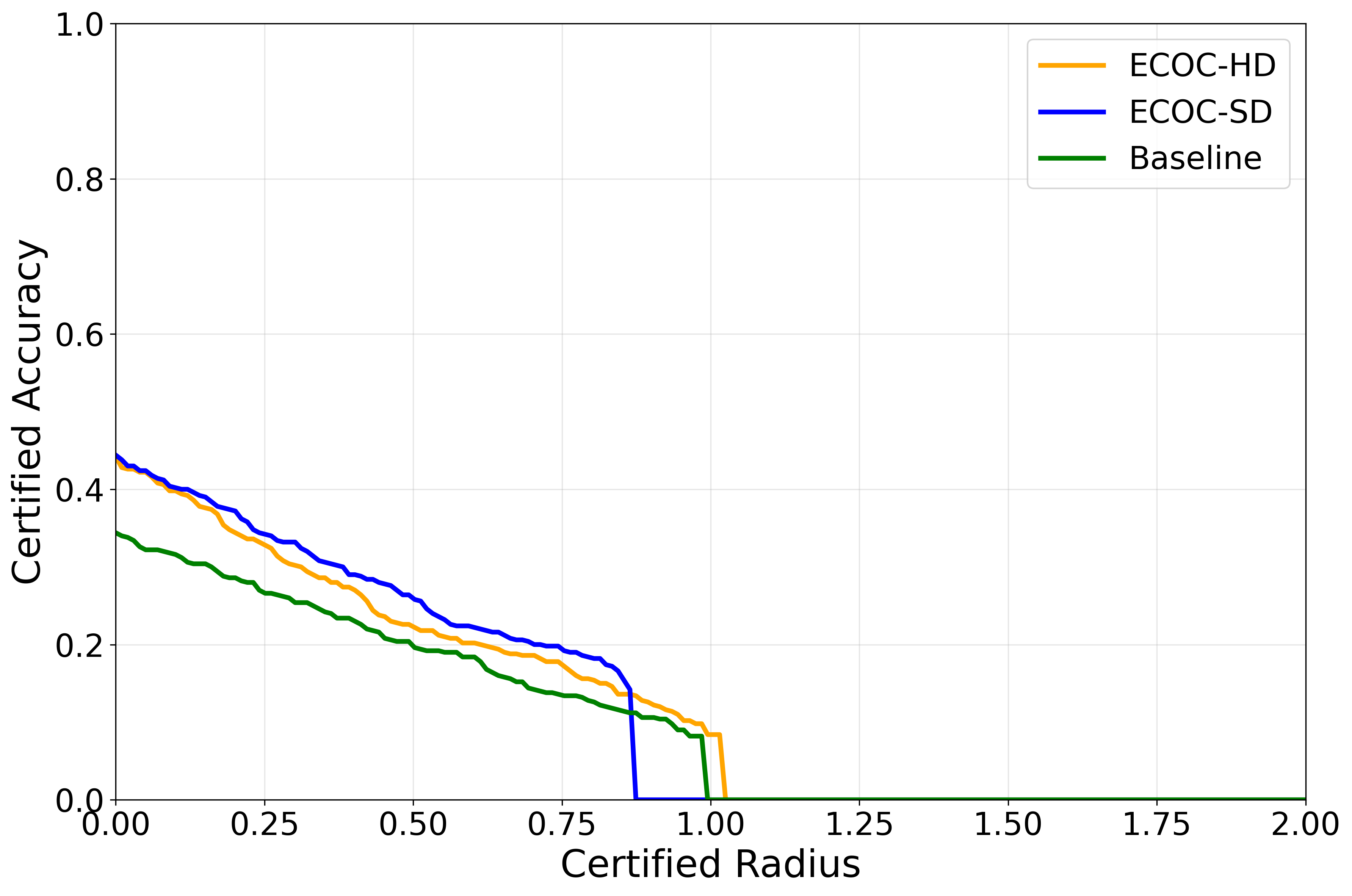}}
  \end{subcaptionbox}
  \hfill
  \begin{subcaptionbox}{$code=256$, $\sigma=0.5$\label{fig:cifar100_r18_img6}}[0.32\textwidth]
    {\includegraphics[width=\linewidth]{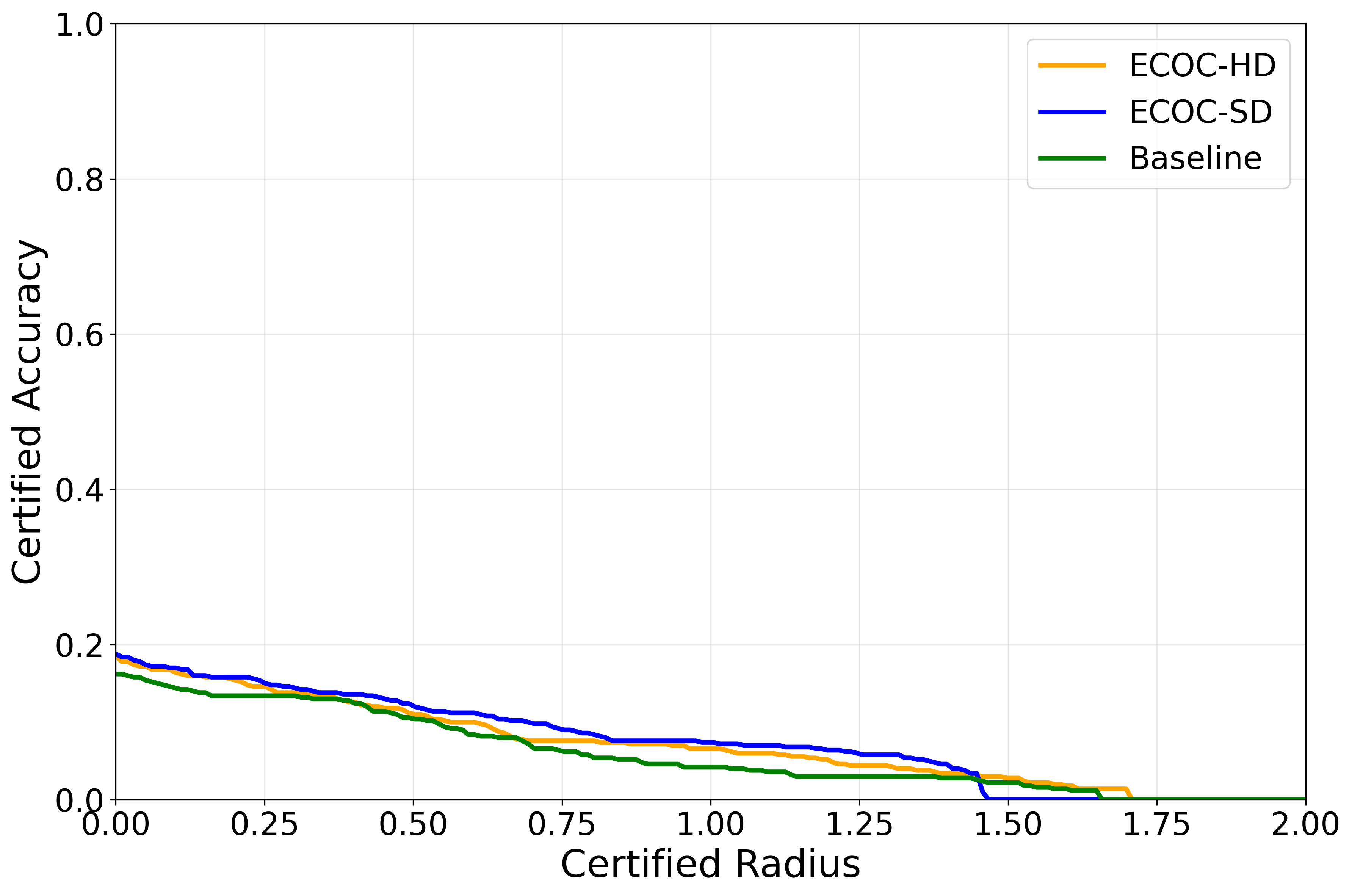}}
  \end{subcaptionbox}

  \vspace{1em}

  \begin{subcaptionbox}{$code=512$, $\sigma=0.1$\label{fig:cifar100_r18_img7}}[0.32\textwidth]
    {\includegraphics[width=\linewidth]{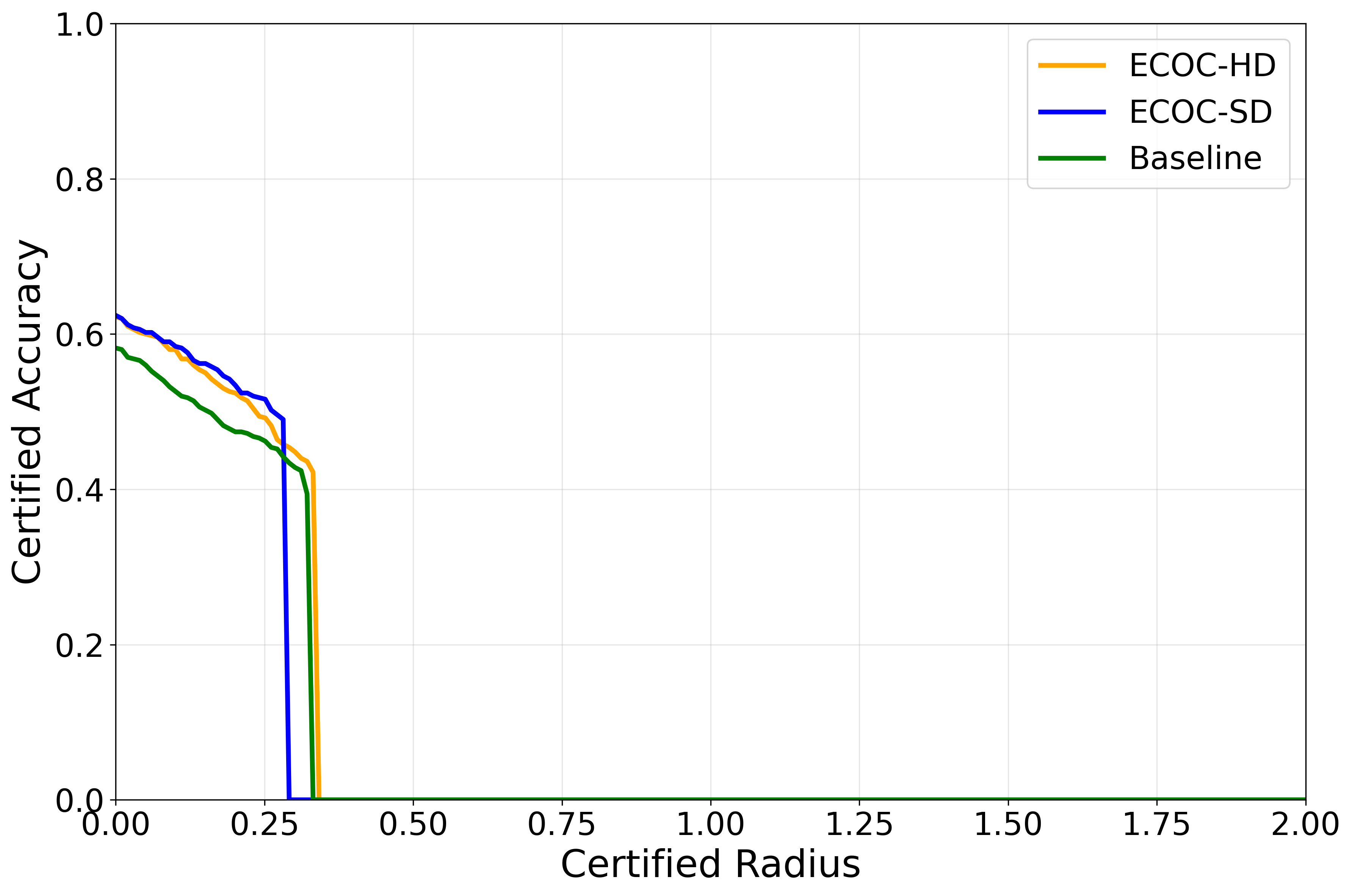}}
  \end{subcaptionbox}
  \hfill
  \begin{subcaptionbox}{$code=512$, $\sigma=0.3$\label{fig:cifar100_r18_img8}}[0.32\textwidth]
    {\includegraphics[width=\linewidth]{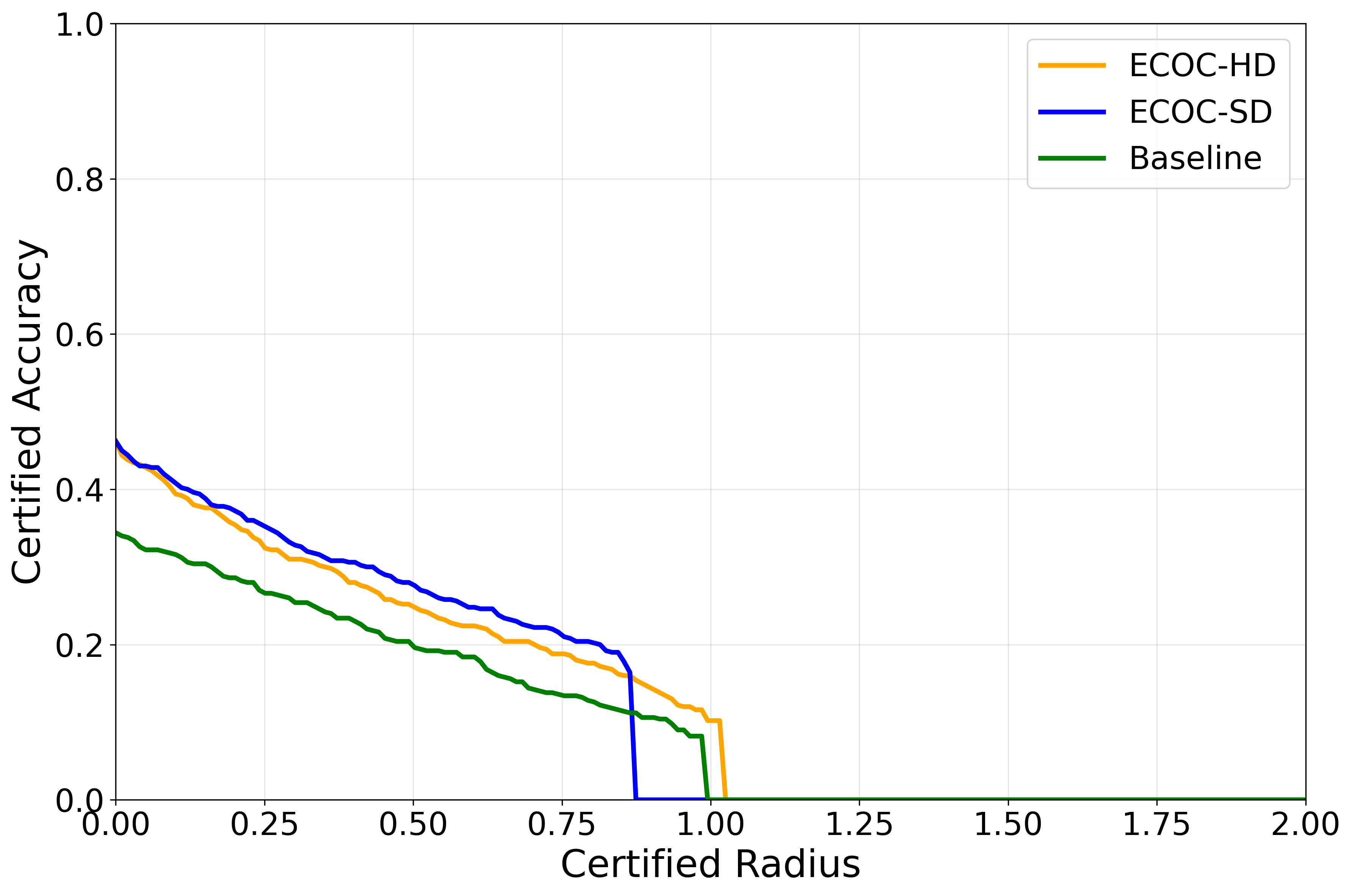}}
  \end{subcaptionbox}
  \hfill
  \begin{subcaptionbox}{$code=512$, $\sigma=0.5$\label{fig:cifar100_r18_img9}}[0.32\textwidth]
    {\includegraphics[width=\linewidth]{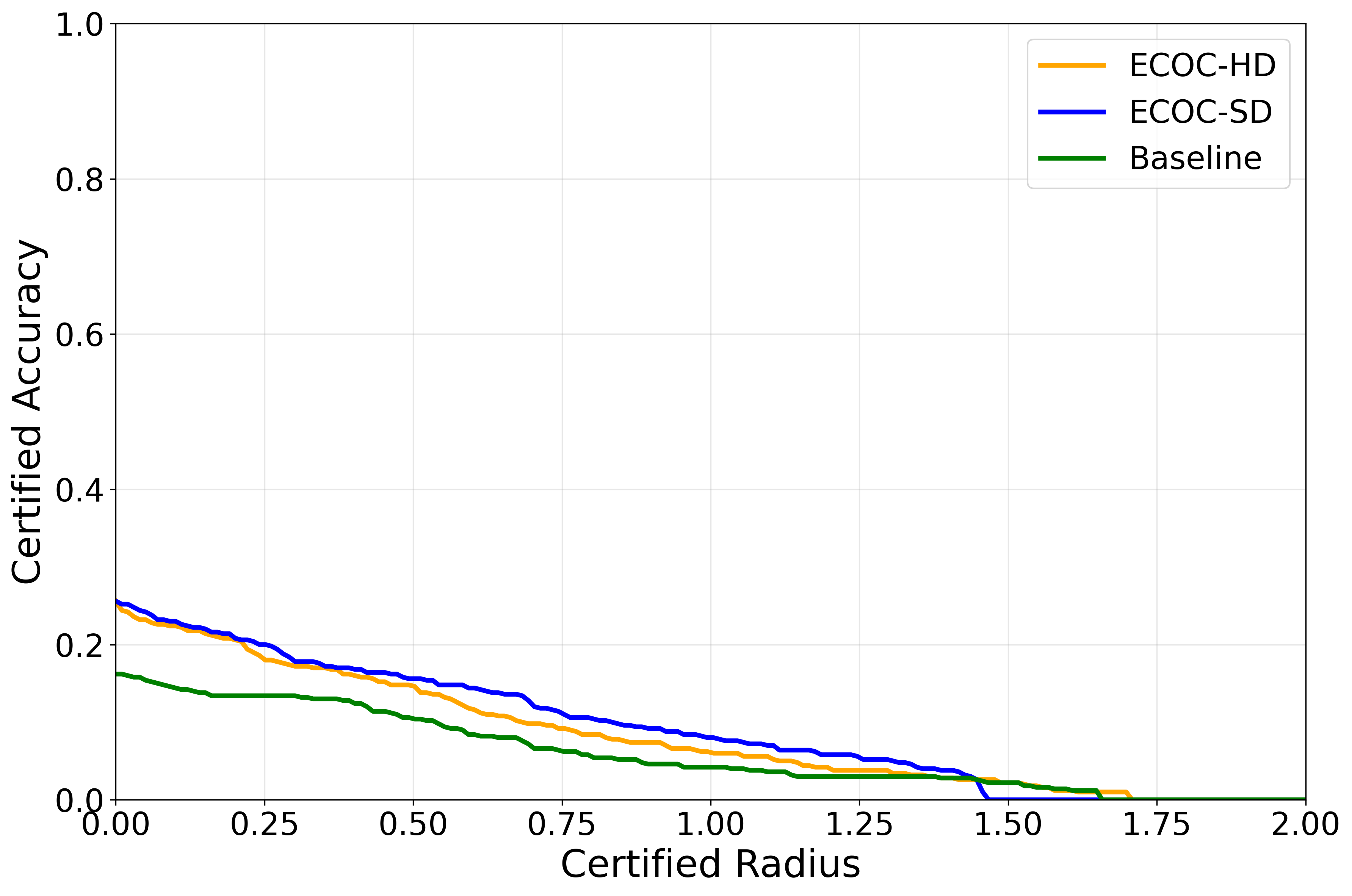}}
  \end{subcaptionbox}

  \caption{CIFAR-100 ResNet-18 Results.}
  \label{fig:cifar100_resnet18_results}
\end{figure}

\begin{figure}[htbp]
  \centering
  \begin{subcaptionbox}{$code=256$, $\sigma=0.1$\label{fig:tinyimagenet_r18_img4}}[0.32\textwidth]
    {\includegraphics[width=\linewidth]{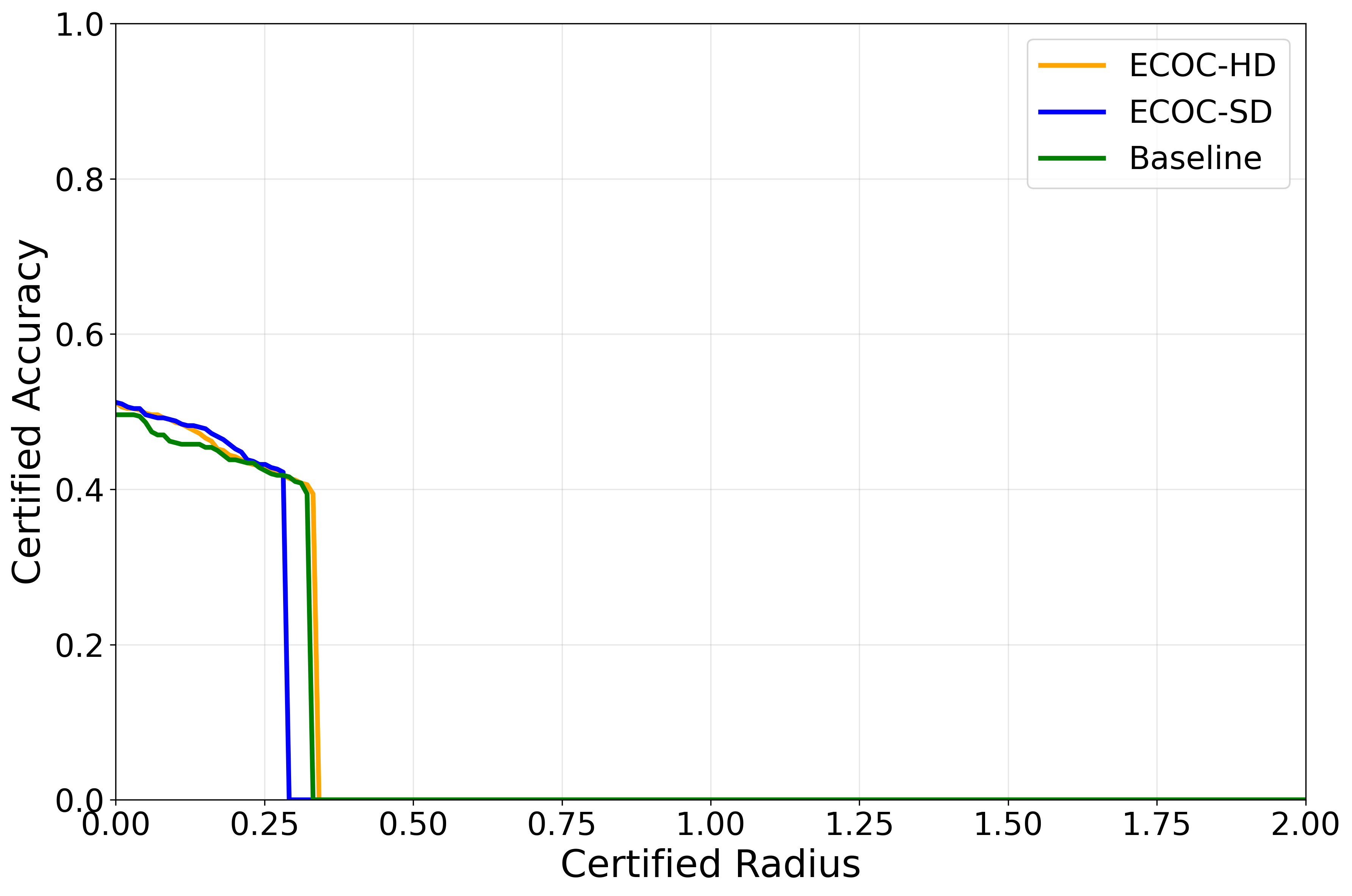}}
  \end{subcaptionbox}
  \hfill
  \begin{subcaptionbox}{$code=256$, $\sigma=0.3$\label{fig:tinyimagenet_r18_img5}}[0.32\textwidth]
    {\includegraphics[width=\linewidth]{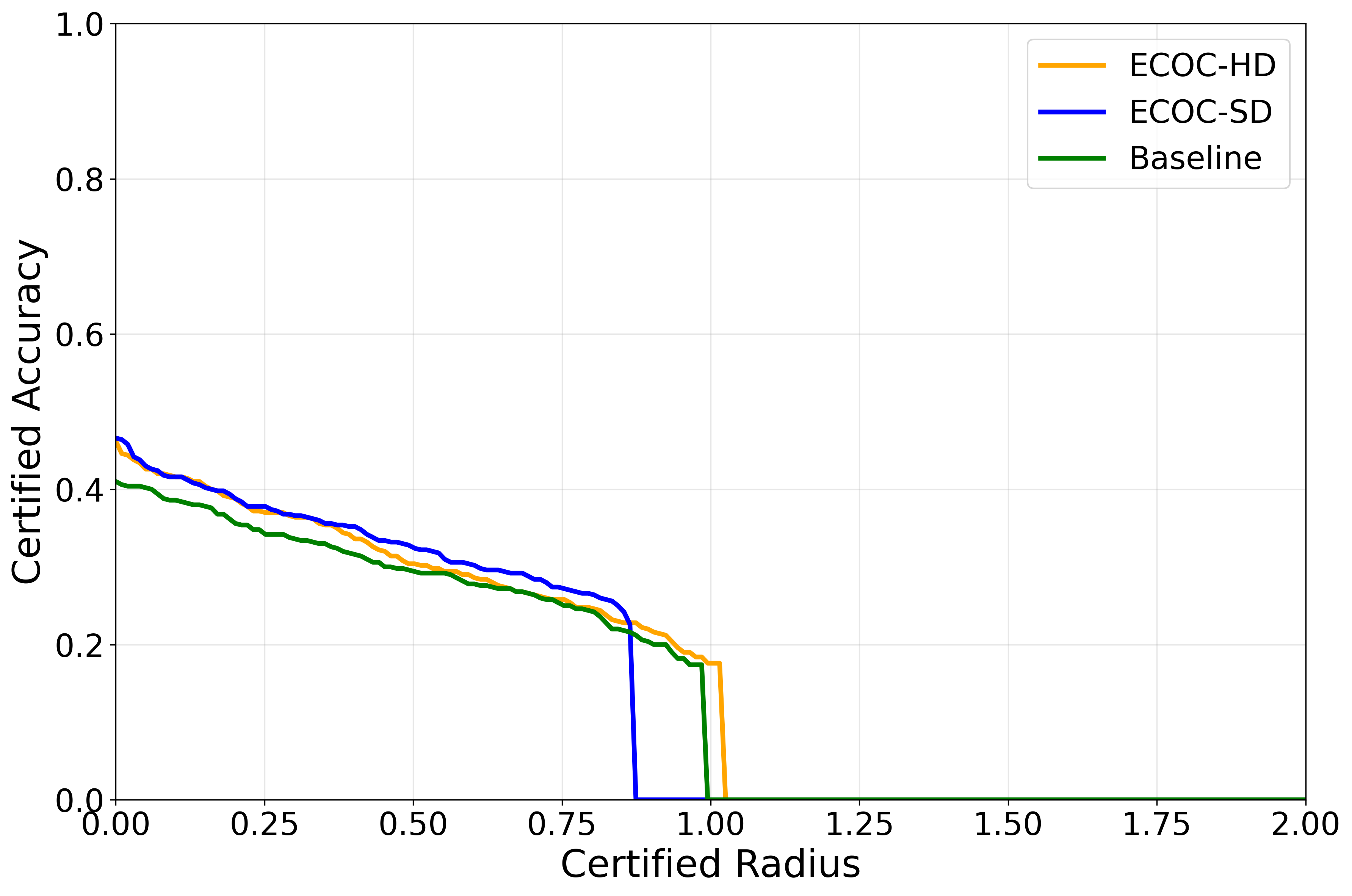}}
  \end{subcaptionbox}
  \hfill
  \begin{subcaptionbox}{$code=256$, $\sigma=0.5$\label{fig:tinyimagenet_r18_img6}}[0.32\textwidth]
    {\includegraphics[width=\linewidth]{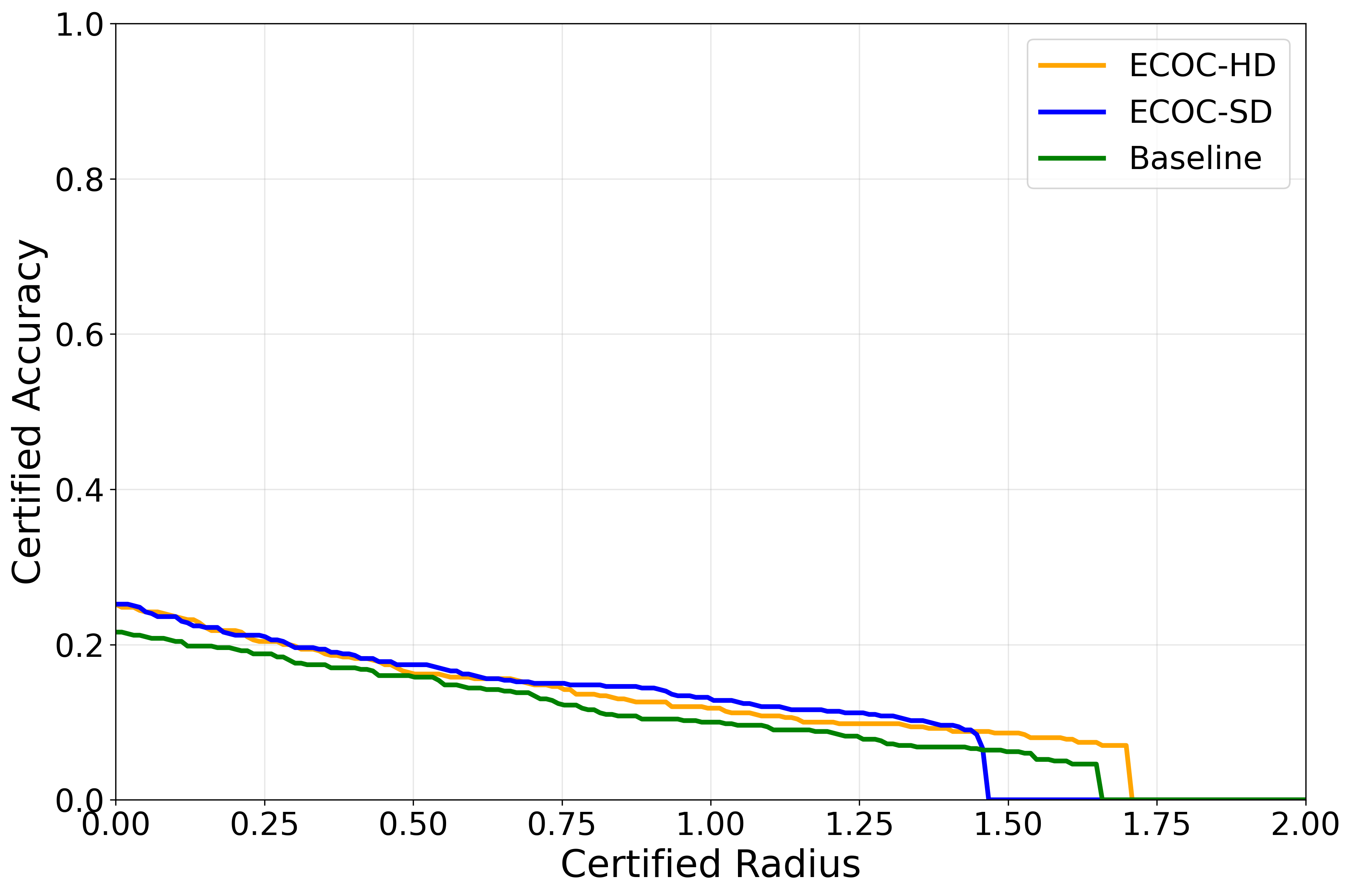}}
  \end{subcaptionbox}

  \vspace{1em}

  \begin{subcaptionbox}{$code=512$, $\sigma=0.1$\label{fig:tinyimagenet_r18_img7}}[0.32\textwidth]
    {\includegraphics[width=\linewidth]{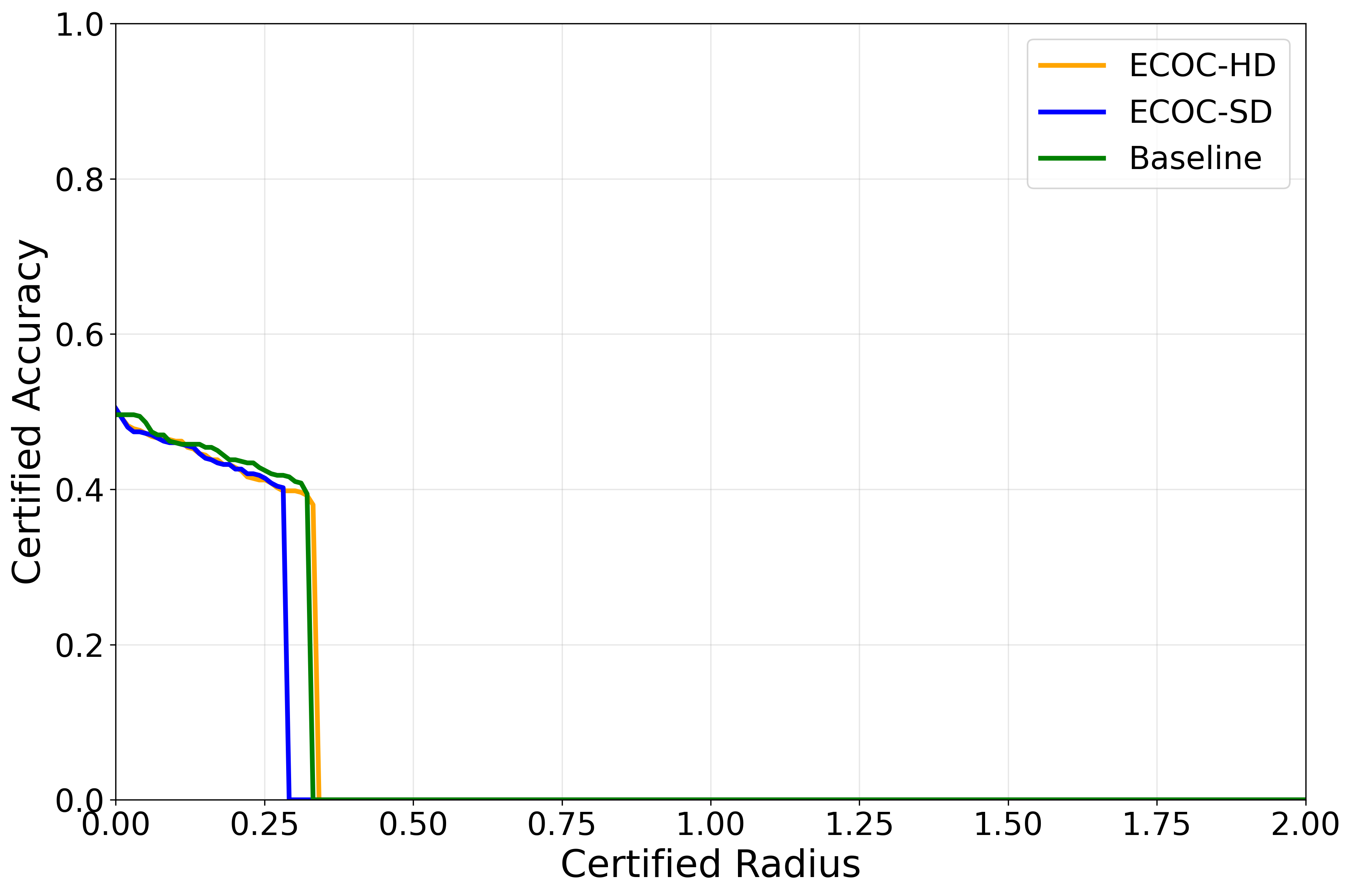}}
  \end{subcaptionbox}
  \hfill
  \begin{subcaptionbox}{$code=512$, $\sigma=0.3$\label{fig:tinyimagenet_r18_img8}}[0.32\textwidth]
    {\includegraphics[width=\linewidth]{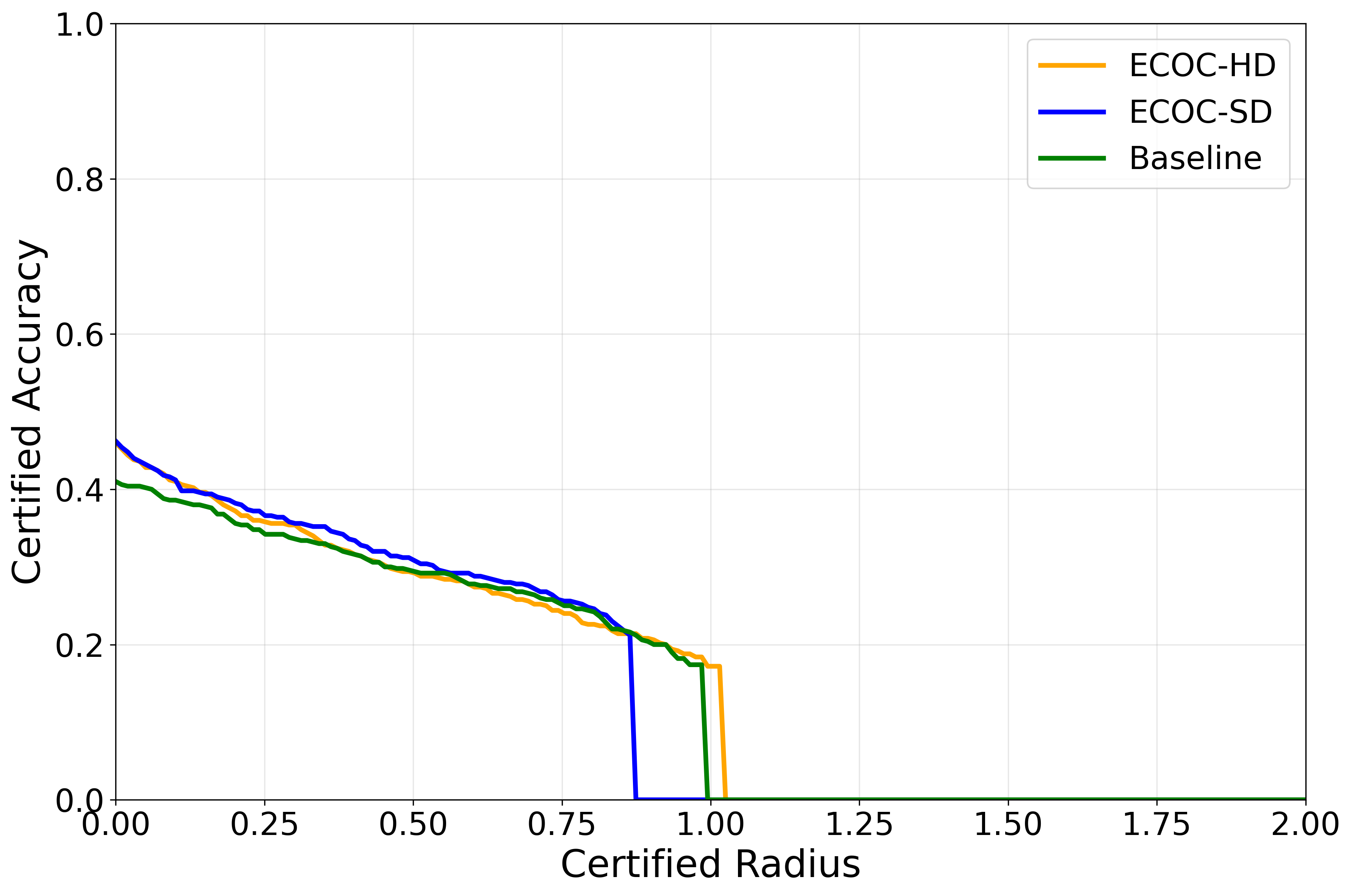}}
  \end{subcaptionbox}
  \hfill
  \begin{subcaptionbox}{$code=512$, $\sigma=0.5$\label{fig:tinyimagenet_r18_img9}}[0.32\textwidth]
    {\includegraphics[width=\linewidth]{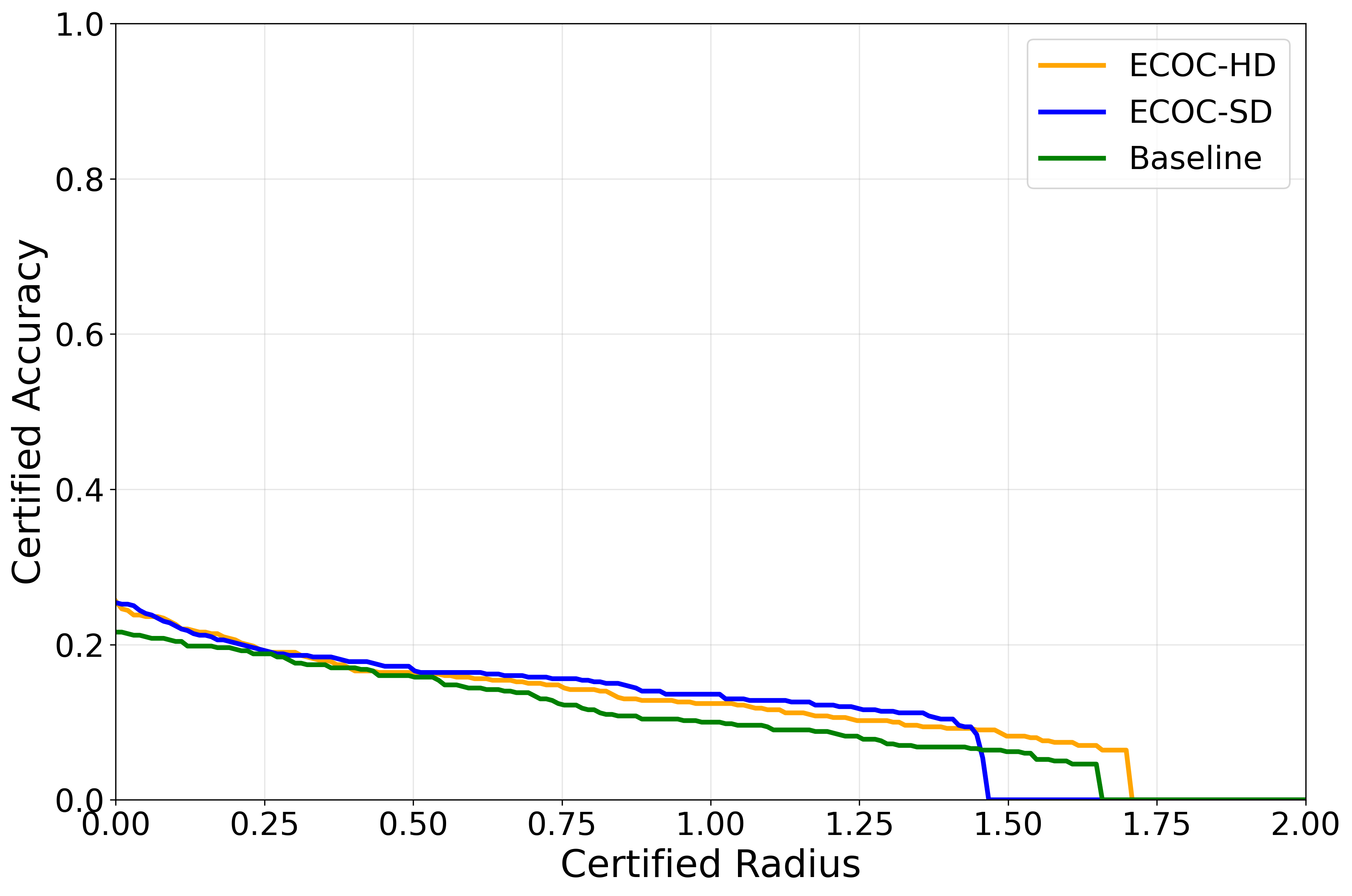}}
  \end{subcaptionbox}

  \caption{Tiny-ImageNet ResNet-18 Results.}
  \label{fig:tiny_imagenet_resnet18_results}
\end{figure}

\begin{figure}[htbp]
  \centering
  \begin{subcaptionbox}{$code=16$, $\sigma=0.1$\label{fig:mnist_r50_img1}}[0.32\textwidth]
    {\includegraphics[width=\linewidth]{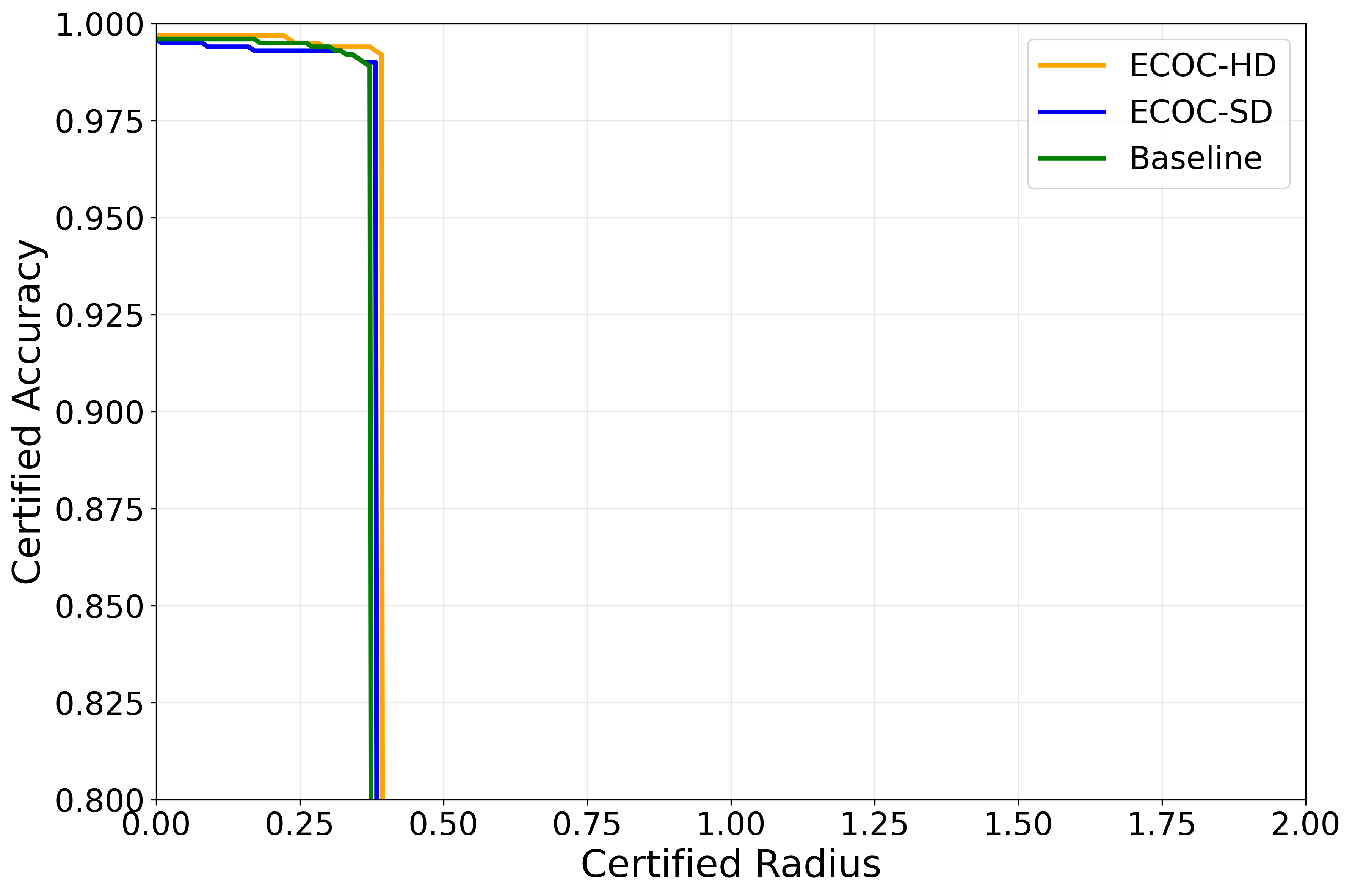}}
  \end{subcaptionbox}
  \hfill
  \begin{subcaptionbox}{$code=16$, $\sigma=0.3$\label{fig:mnist_r50_img2}}[0.32\textwidth]
    {\includegraphics[width=\linewidth]{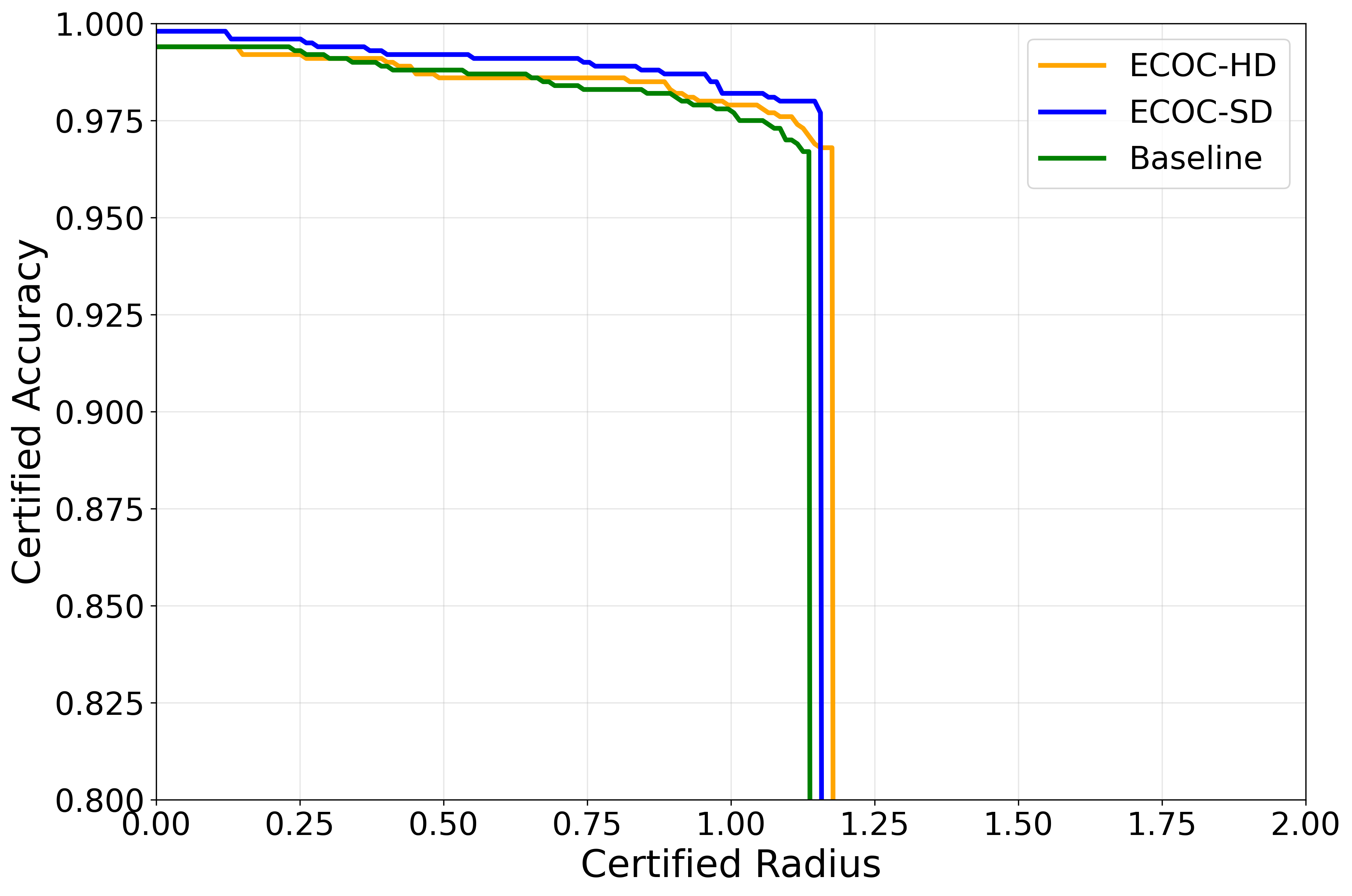}}
  \end{subcaptionbox}
  \hfill
  \begin{subcaptionbox}{$code=16$, $\sigma=0.5$\label{fig:mnist_r50_img3}}[0.32\textwidth]
    {\includegraphics[width=\linewidth]{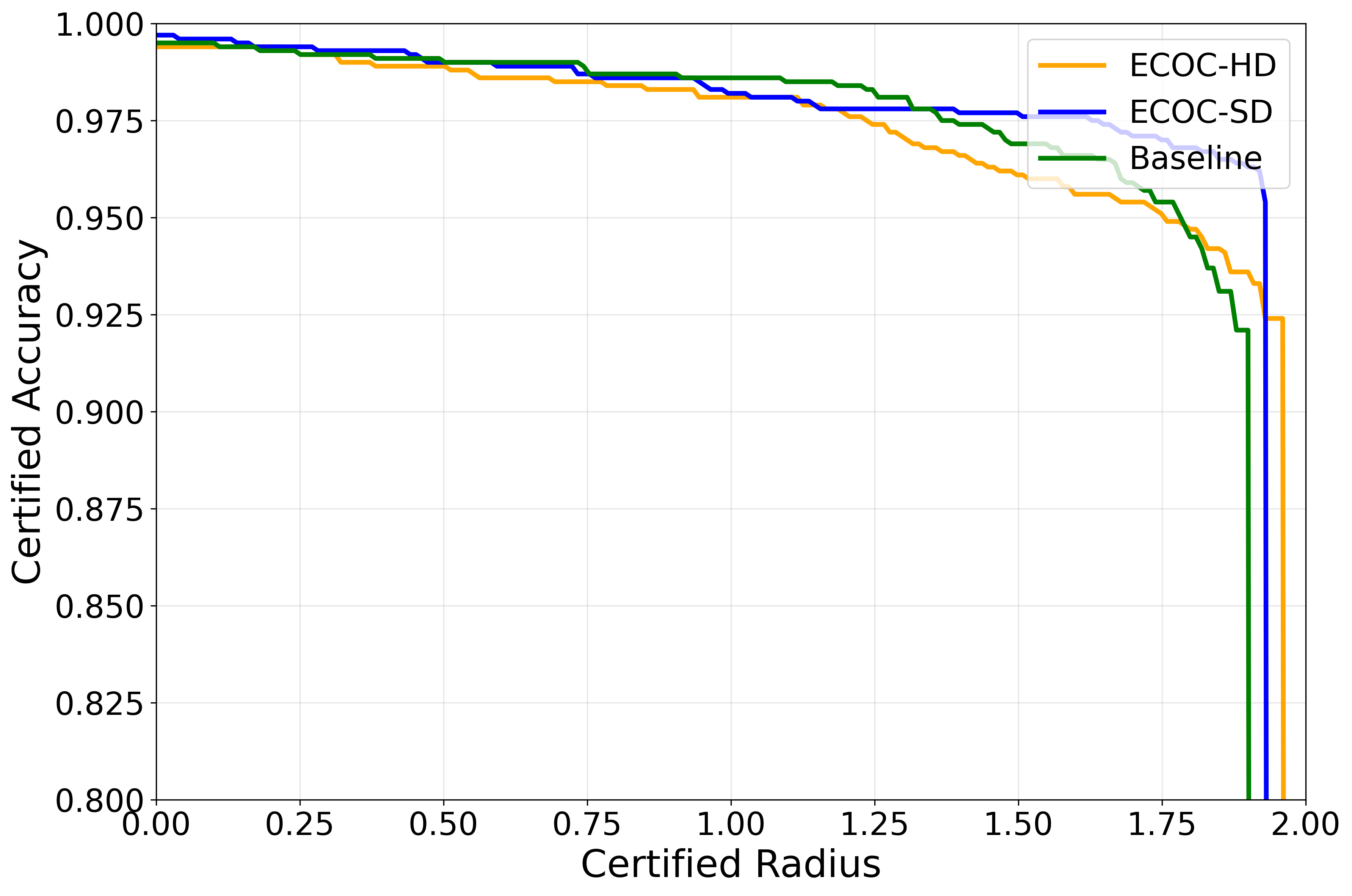}}
  \end{subcaptionbox}

  \vspace{1em} 

  \begin{subcaptionbox}{$code=32$, $\sigma=0.1$\label{fig:mnist_r50_img4}}[0.32\textwidth]
    {\includegraphics[width=\linewidth]{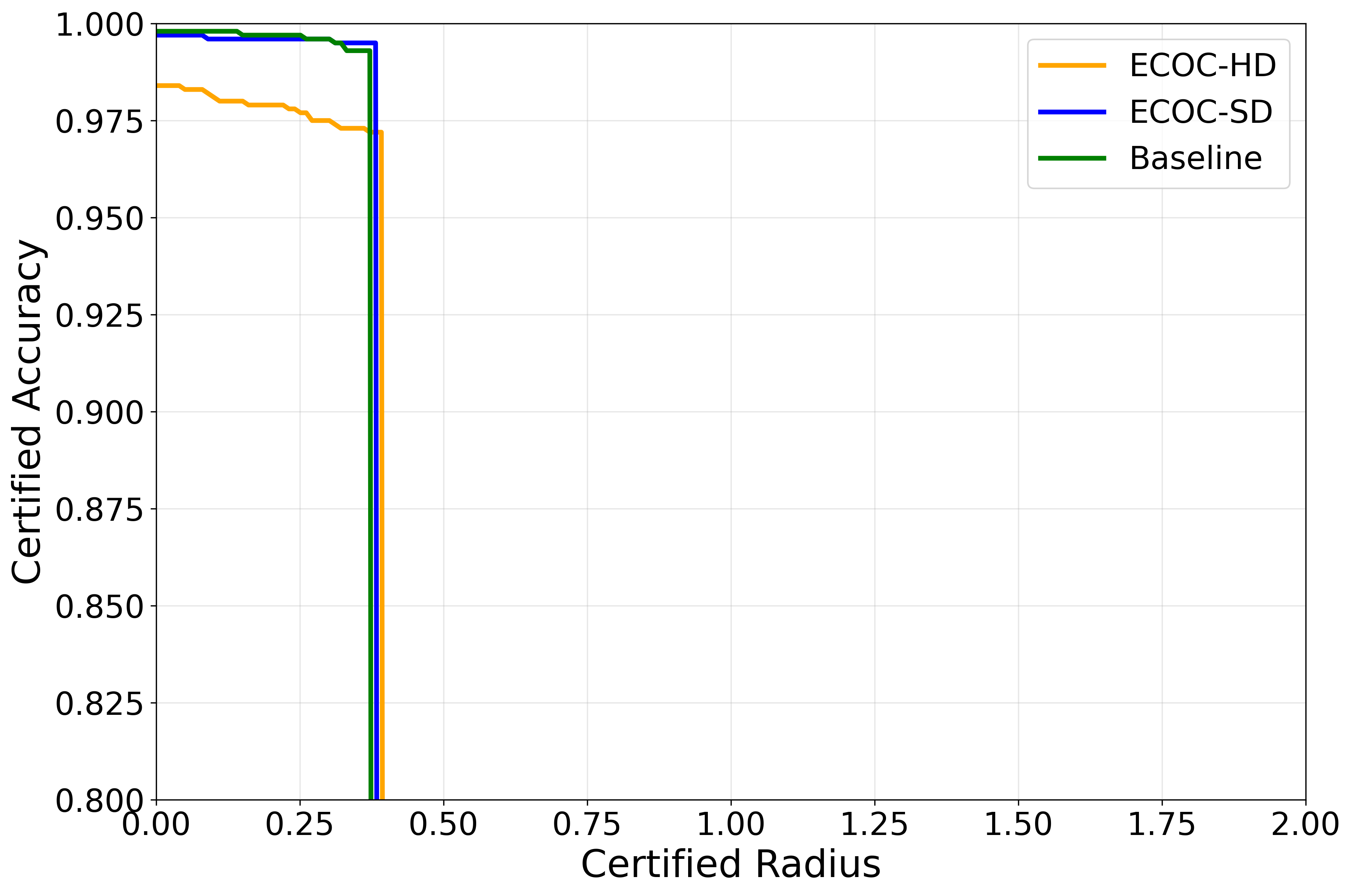}}
  \end{subcaptionbox}
  \hfill
  \begin{subcaptionbox}{$code=32$, $\sigma=0.3$\label{fig:mnist_r50_img5}}[0.32\textwidth]
    {\includegraphics[width=\linewidth]{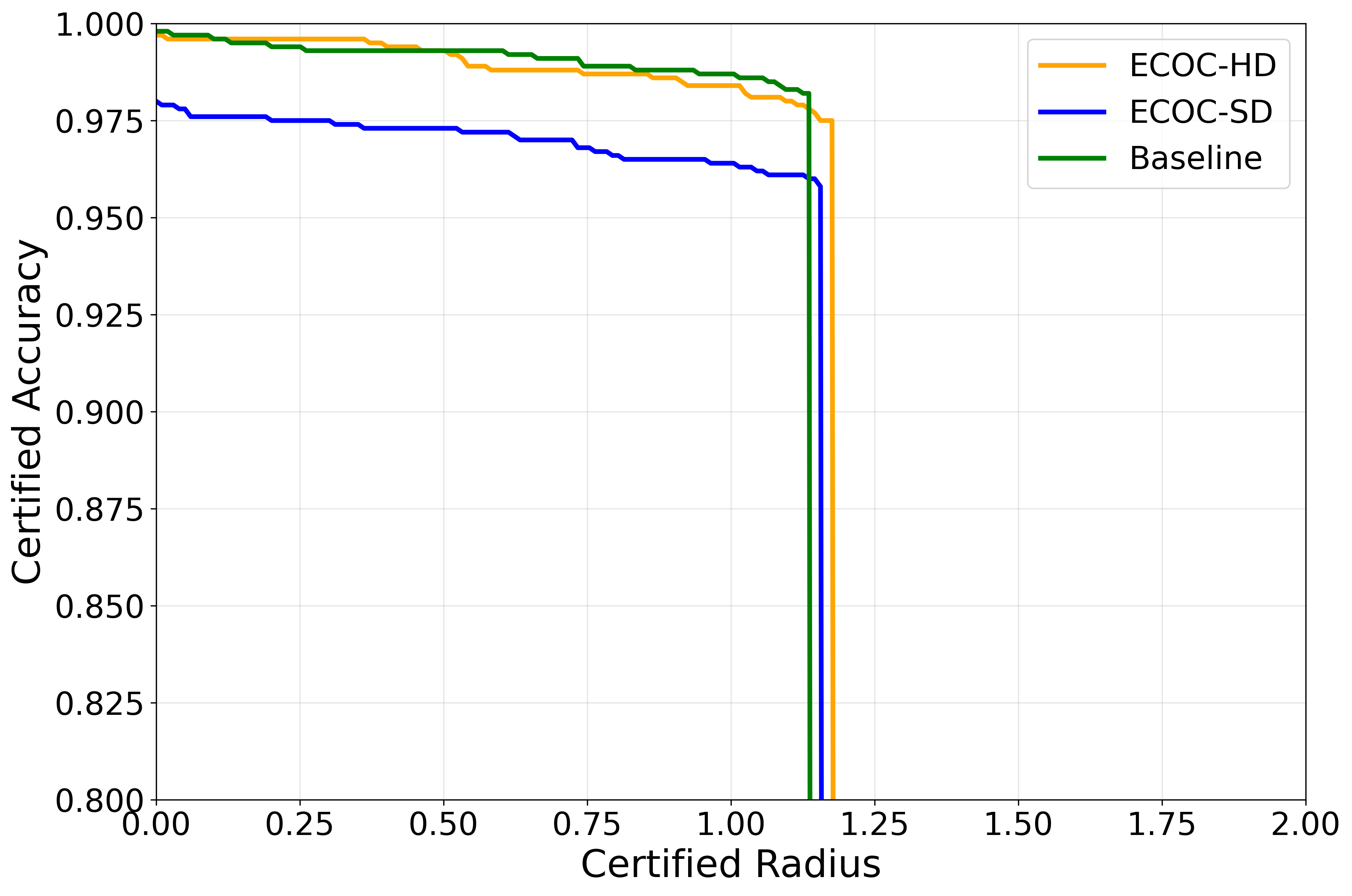}}
  \end{subcaptionbox}
  \hfill
  \begin{subcaptionbox}{$code=32$, $\sigma=0.5$\label{fig:mnist_r50_img6}}[0.32\textwidth]
    {\includegraphics[width=\linewidth]{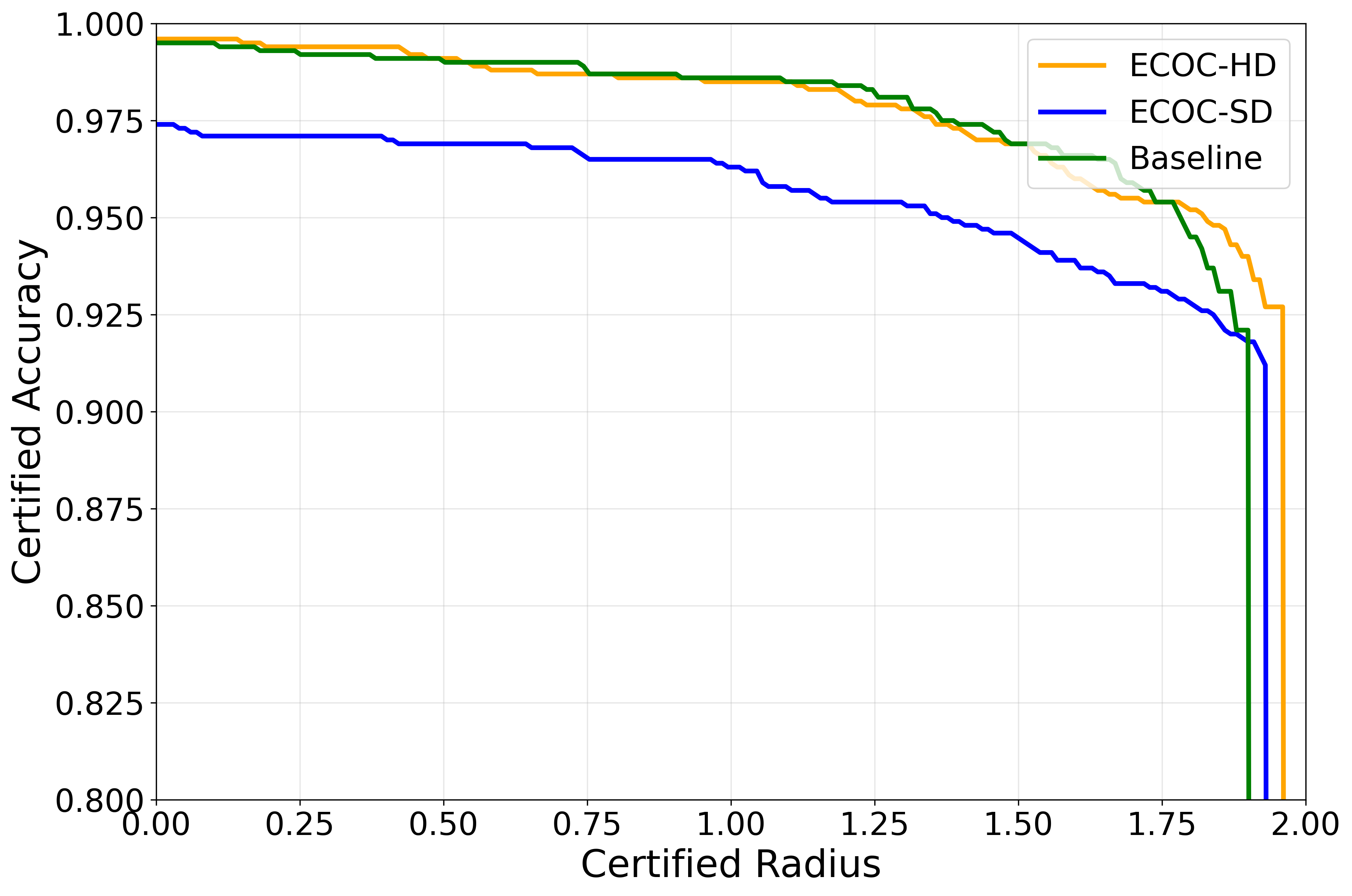}}
  \end{subcaptionbox}

  \vspace{1em}

  \begin{subcaptionbox}{$code=64$, $\sigma=0.1$\label{fig:mnist_r50_img7}}[0.32\textwidth]
    {\includegraphics[width=\linewidth]{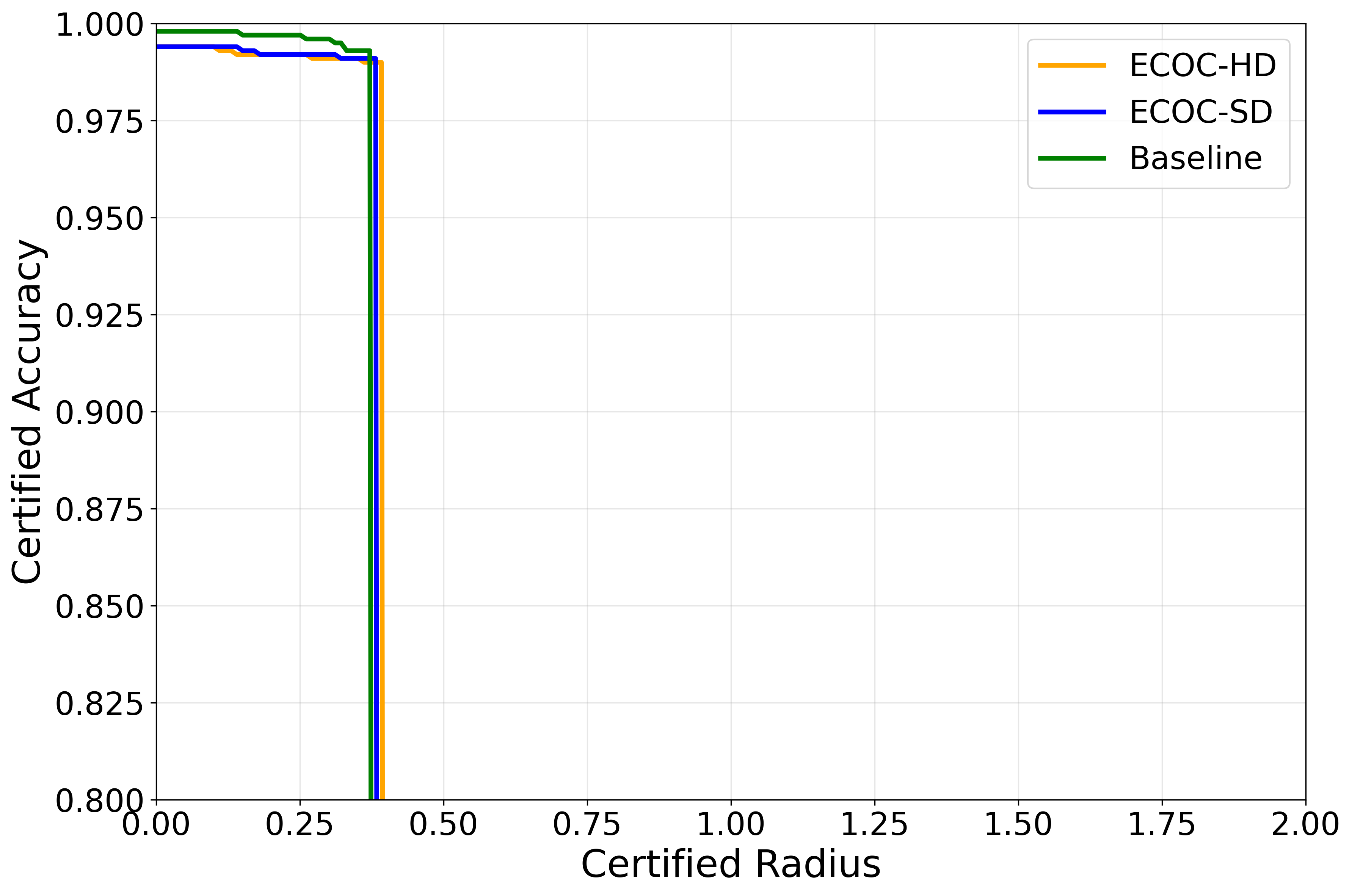}}
  \end{subcaptionbox}
  \hfill
  \begin{subcaptionbox}{$code=64$, $\sigma=0.3$\label{fig:mnist_r50_img8}}[0.32\textwidth]
    {\includegraphics[width=\linewidth]{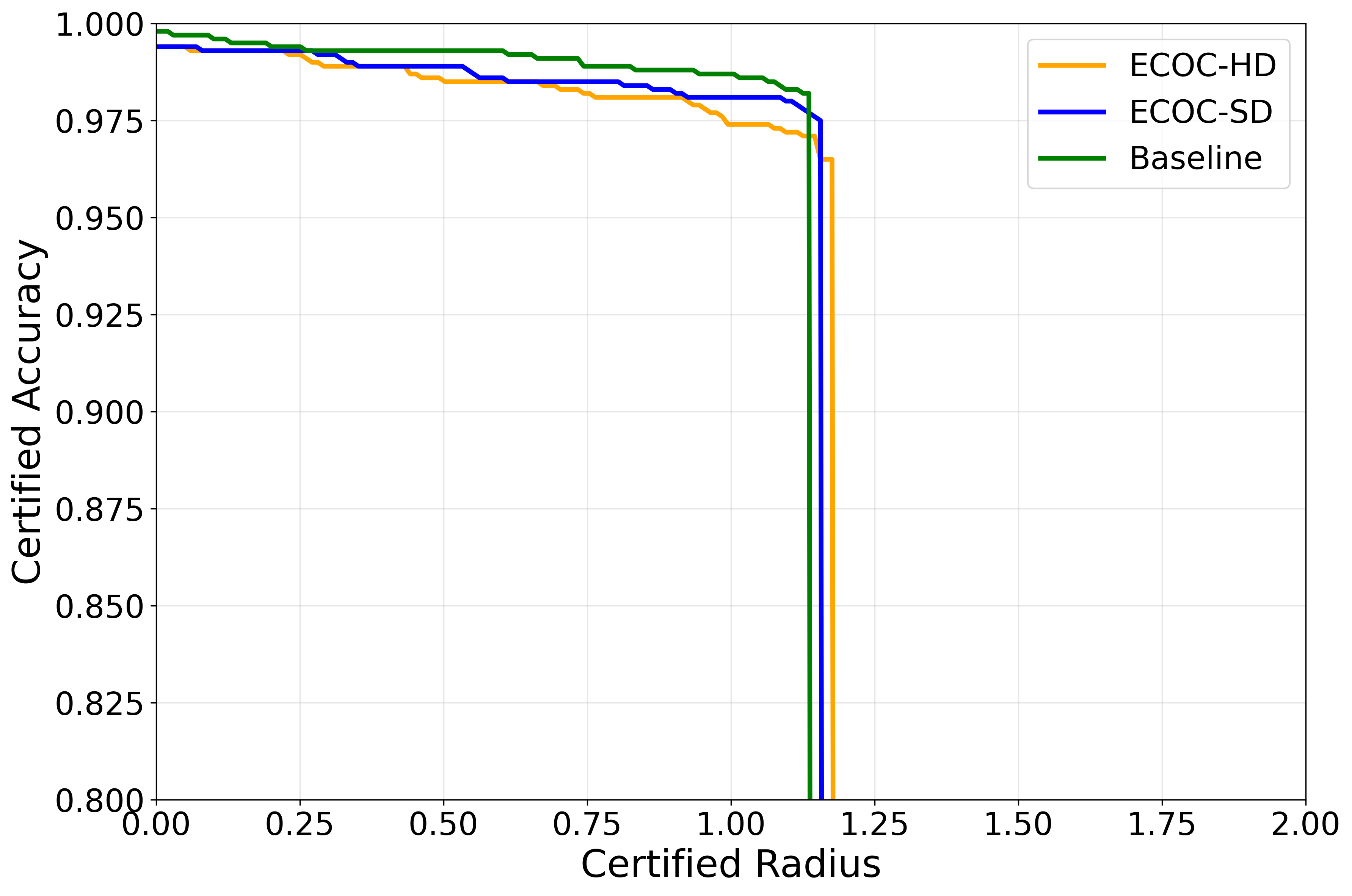}}
  \end{subcaptionbox}
  \hfill
  \begin{subcaptionbox}{$code=64$, $\sigma=0.5$\label{fig:mnist_r50_img9}}[0.32\textwidth]
    {\includegraphics[width=\linewidth]{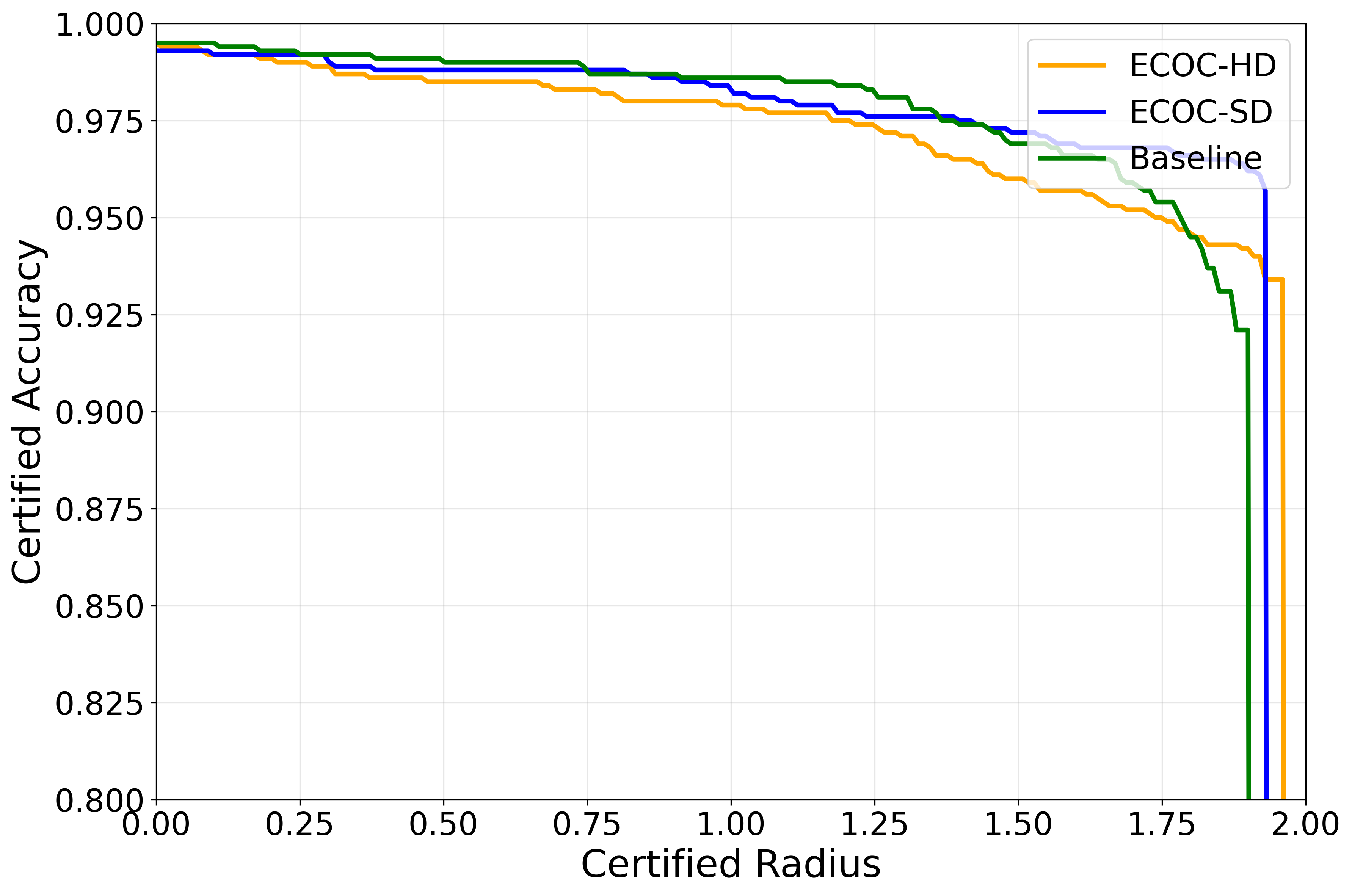}}
  \end{subcaptionbox}

  \caption{MNIST ResNet-50 Results.}
  \label{fig:mnist_resnet50_results}
\end{figure}

\begin{figure}[htbp]
  \centering
  \begin{subcaptionbox}{$code=16$, $\sigma=0.1$\label{fig:fmnist_r50_img1}}[0.32\textwidth]
    {\includegraphics[width=\linewidth]{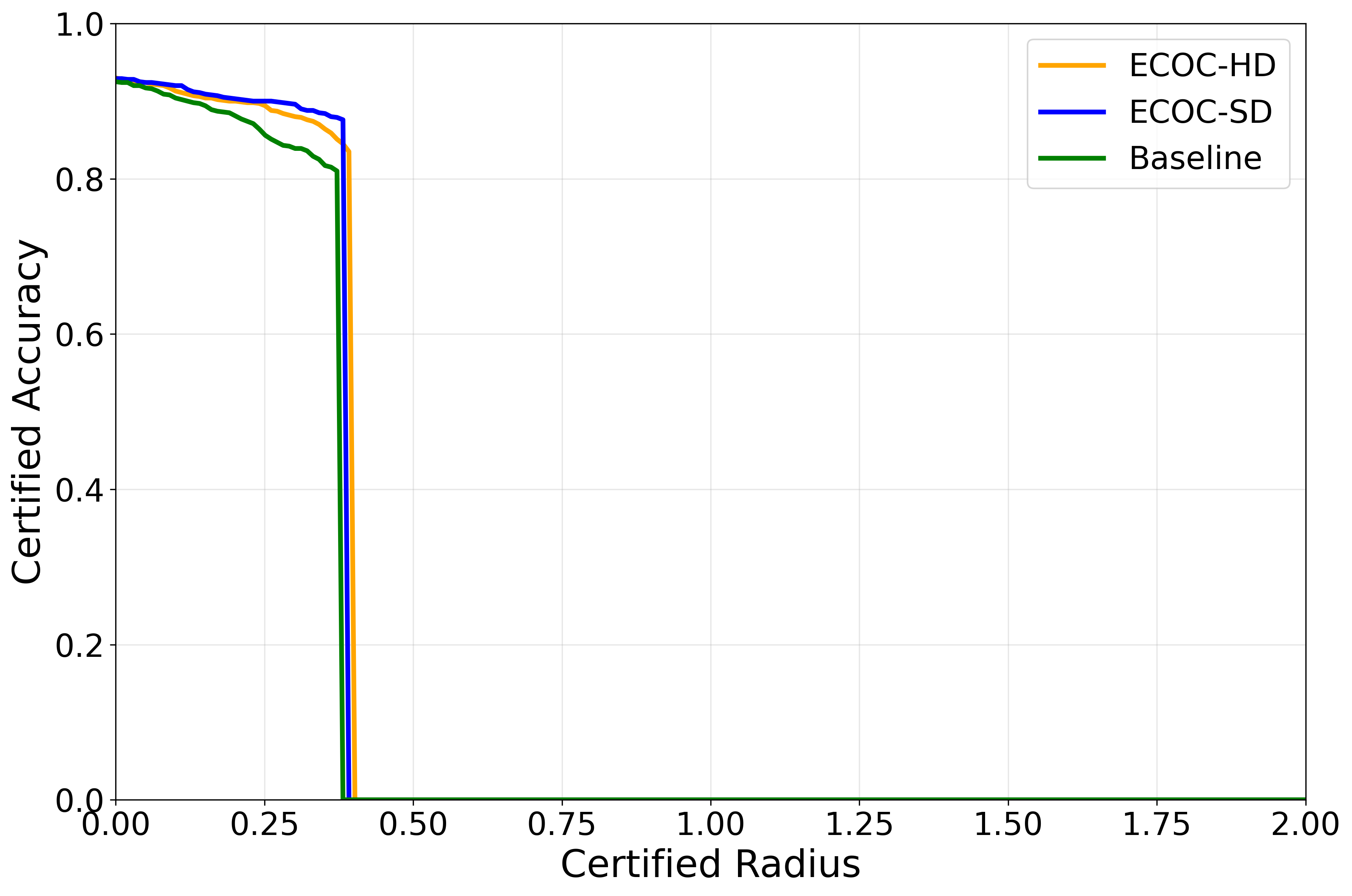}}
  \end{subcaptionbox}
  \hfill
  \begin{subcaptionbox}{$code=16$, $\sigma=0.3$\label{fig:fmnist_r50_img2}}[0.32\textwidth]
    {\includegraphics[width=\linewidth]{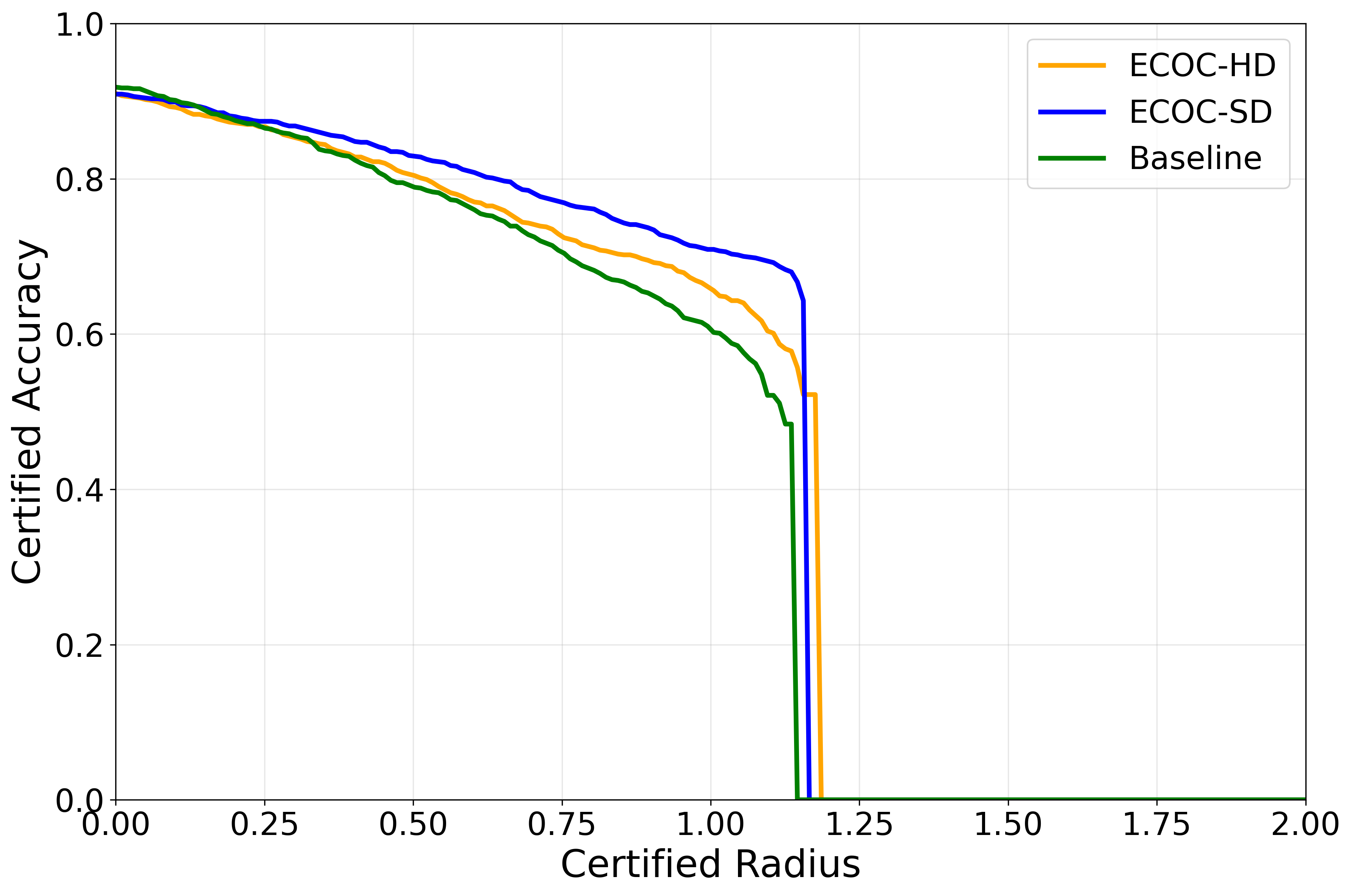}}
  \end{subcaptionbox}
  \hfill
  \begin{subcaptionbox}{$code=16$, $\sigma=0.5$\label{fig:fmnist_r50_img3}}[0.32\textwidth]
    {\includegraphics[width=\linewidth]{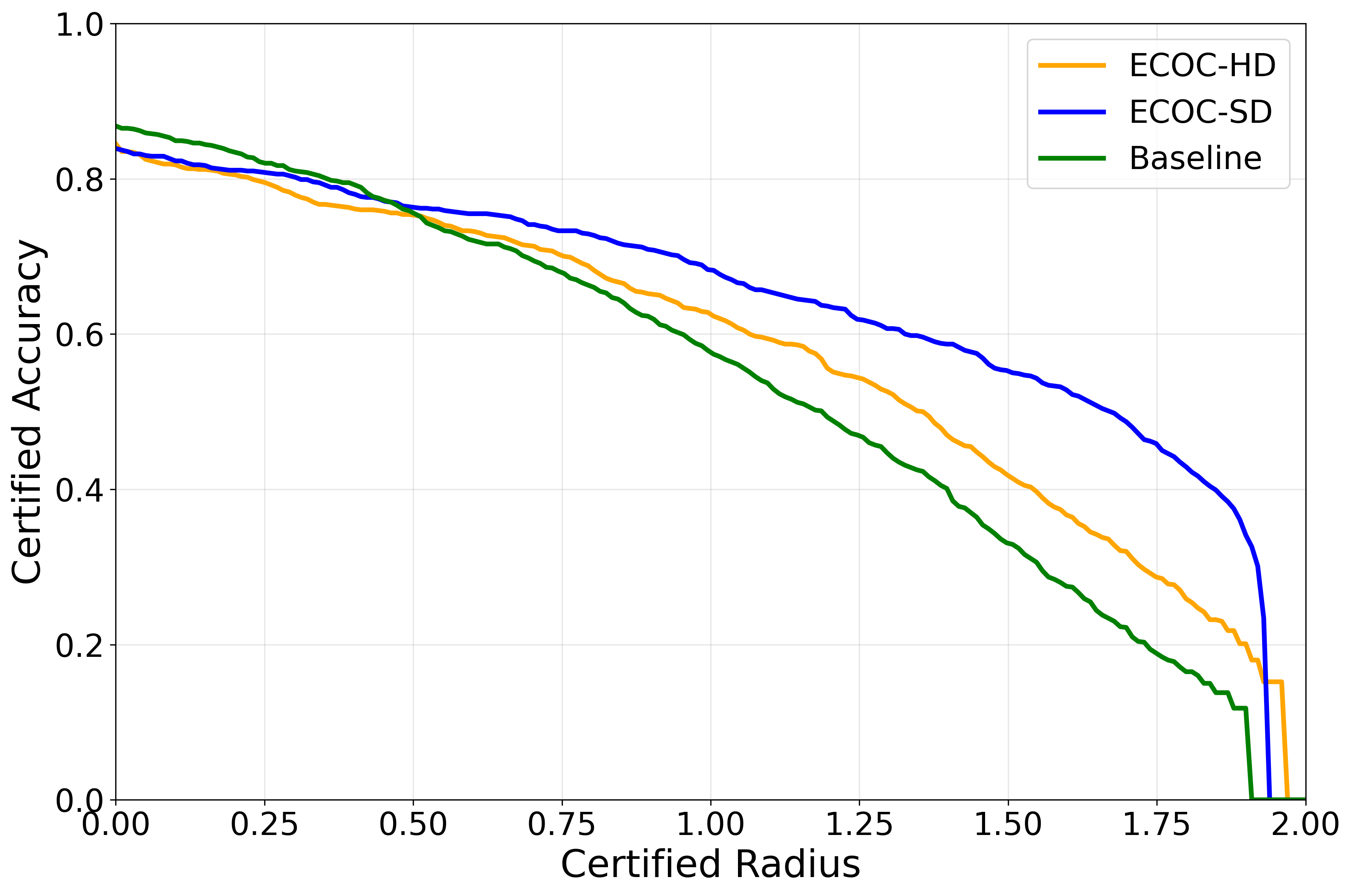}}
  \end{subcaptionbox}

  \vspace{1em} 

  \begin{subcaptionbox}{$code=32$, $\sigma=0.1$\label{fig:fmnist_r50_img4}}[0.32\textwidth]
    {\includegraphics[width=\linewidth]{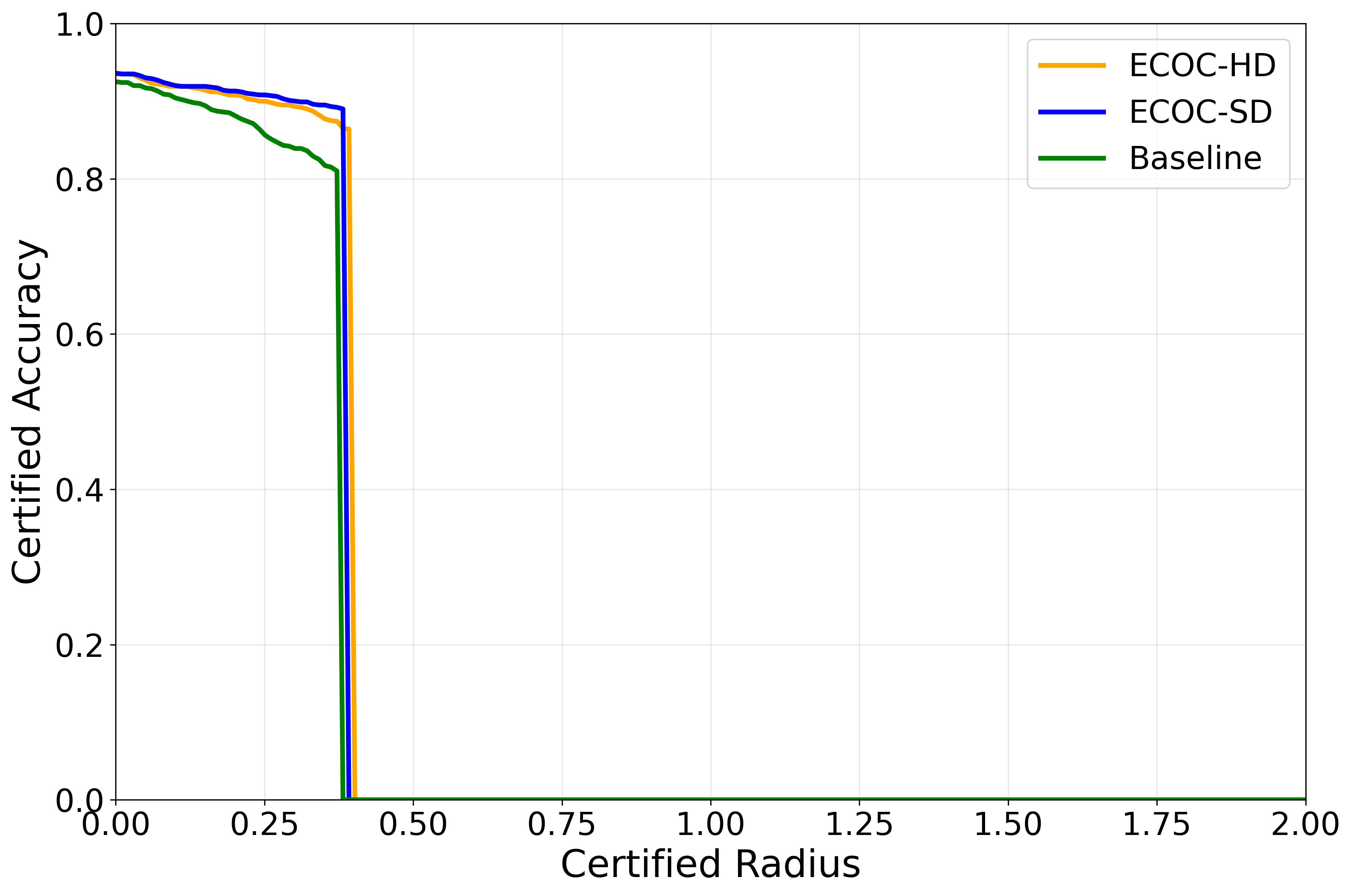}}
  \end{subcaptionbox}
  \hfill
  \begin{subcaptionbox}{$code=32$, $\sigma=0.3$\label{fig:fmnist_r50_img5}}[0.32\textwidth]
    {\includegraphics[width=\linewidth]{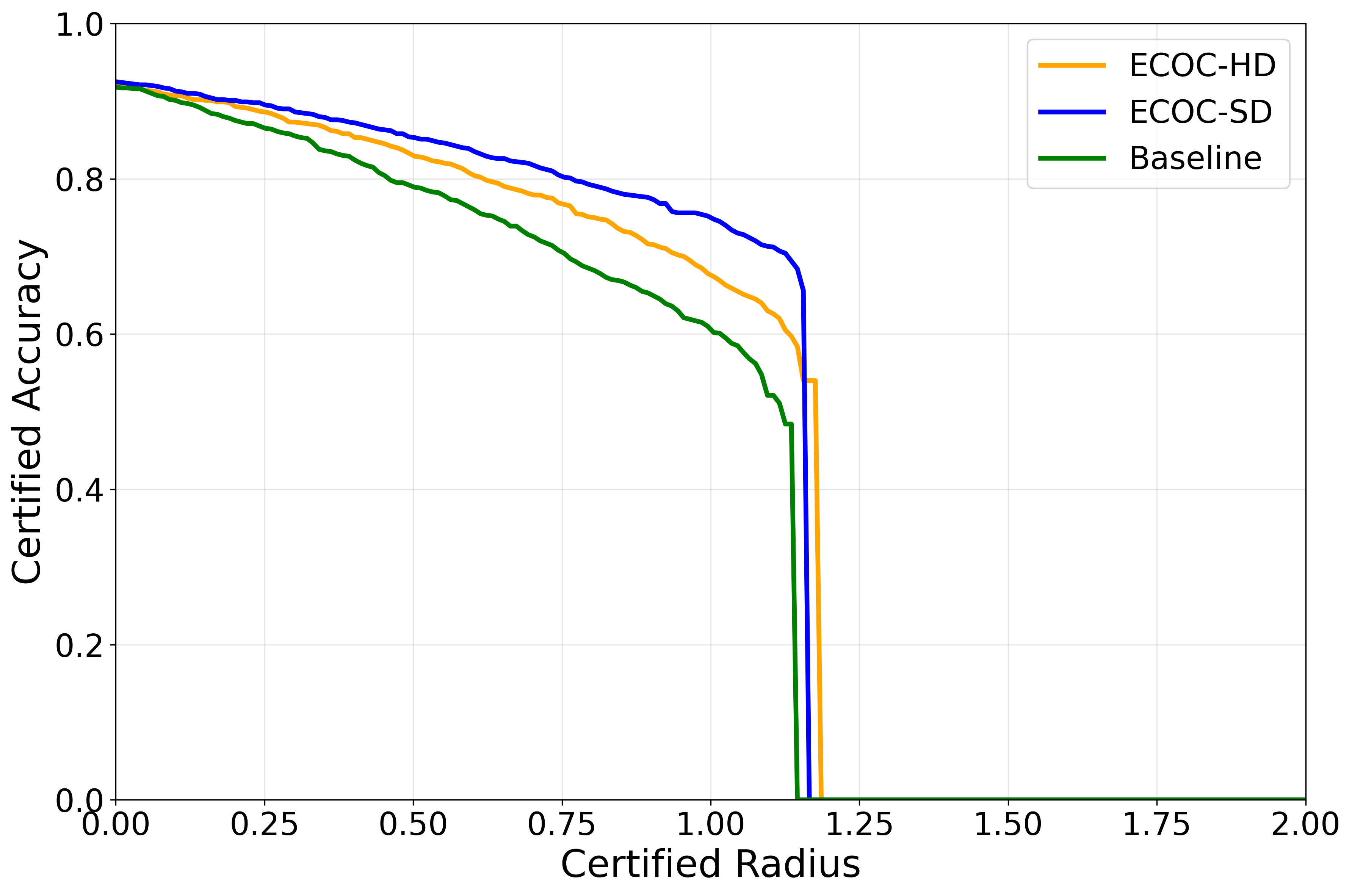}}
  \end{subcaptionbox}
  \hfill
  \begin{subcaptionbox}{$code=32$, $\sigma=0.5$\label{fig:fmnist_r50_img6}}[0.32\textwidth]
    {\includegraphics[width=\linewidth]{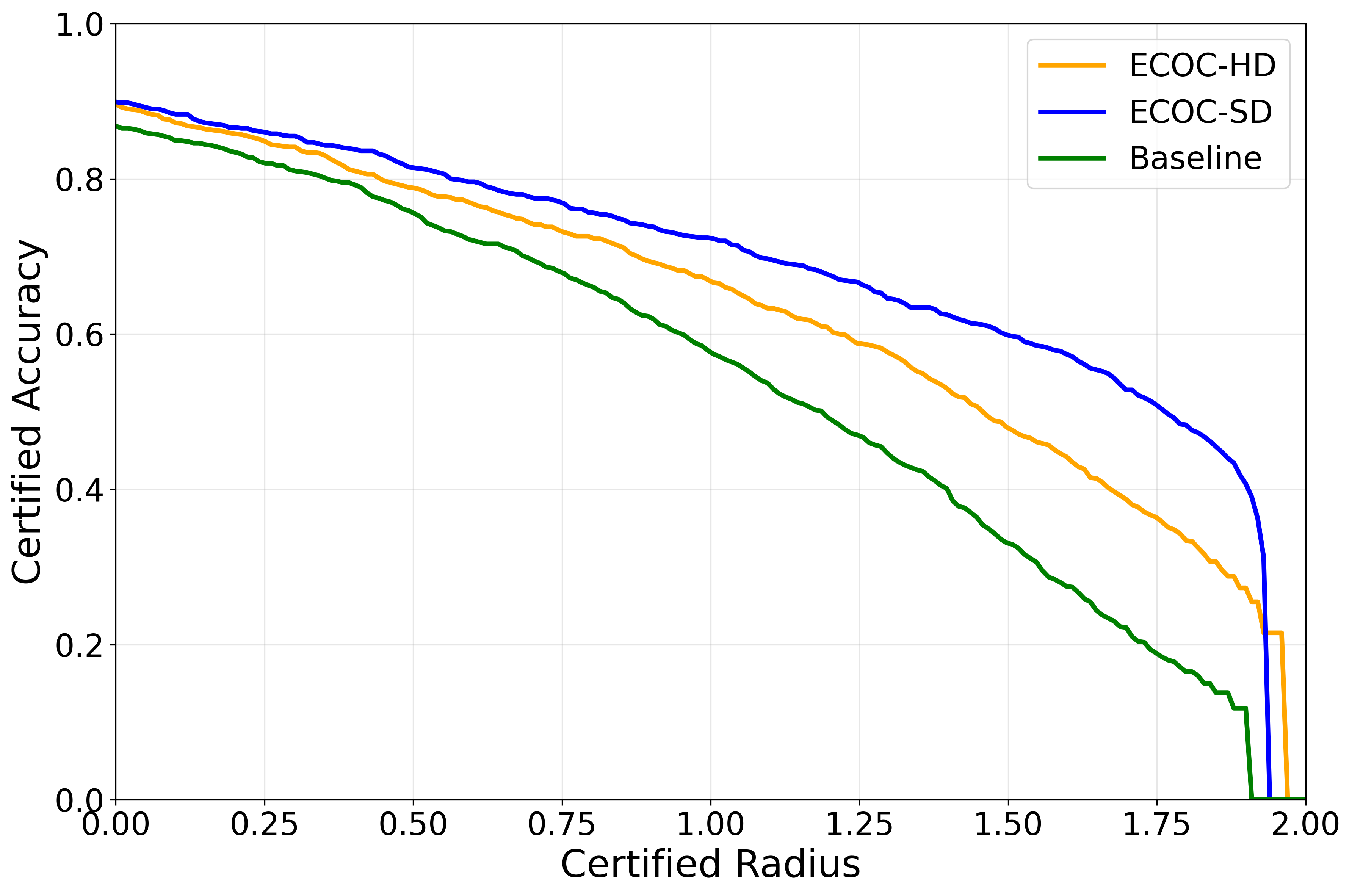}}
  \end{subcaptionbox}

  \vspace{1em}

  \begin{subcaptionbox}{$code=64$, $\sigma=0.1$\label{fig:fmnist_r50_img7}}[0.32\textwidth]
    {\includegraphics[width=\linewidth]{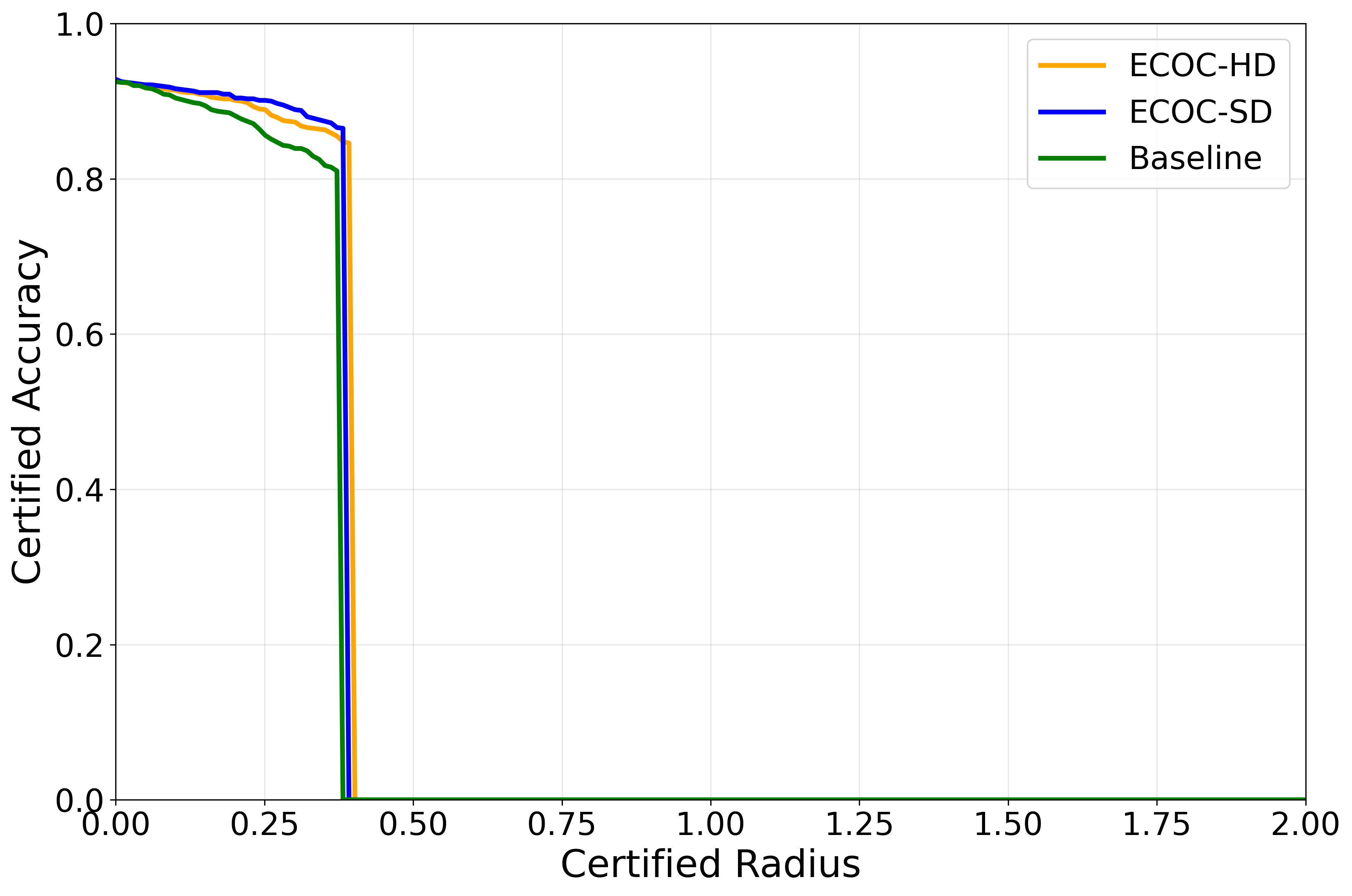}}
  \end{subcaptionbox}
  \hfill
  \begin{subcaptionbox}{$code=64$, $\sigma=0.3$\label{fig:fmnist_r50_img8}}[0.32\textwidth]
    {\includegraphics[width=\linewidth]{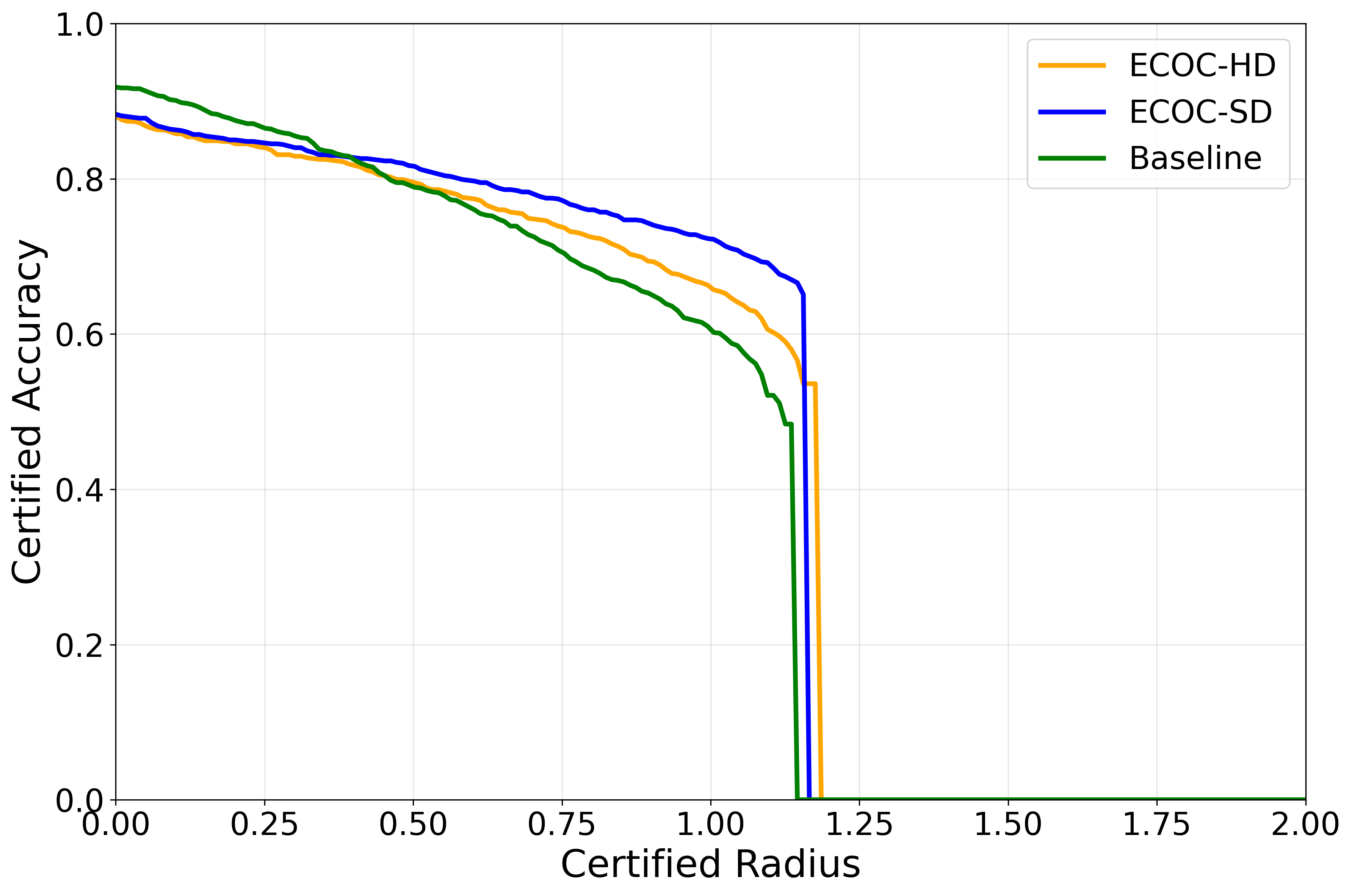}}
  \end{subcaptionbox}
  \hfill
  \begin{subcaptionbox}{$code=64$, $\sigma=0.5$\label{fig:fmnist_r50_img9}}[0.32\textwidth]
    {\includegraphics[width=\linewidth]{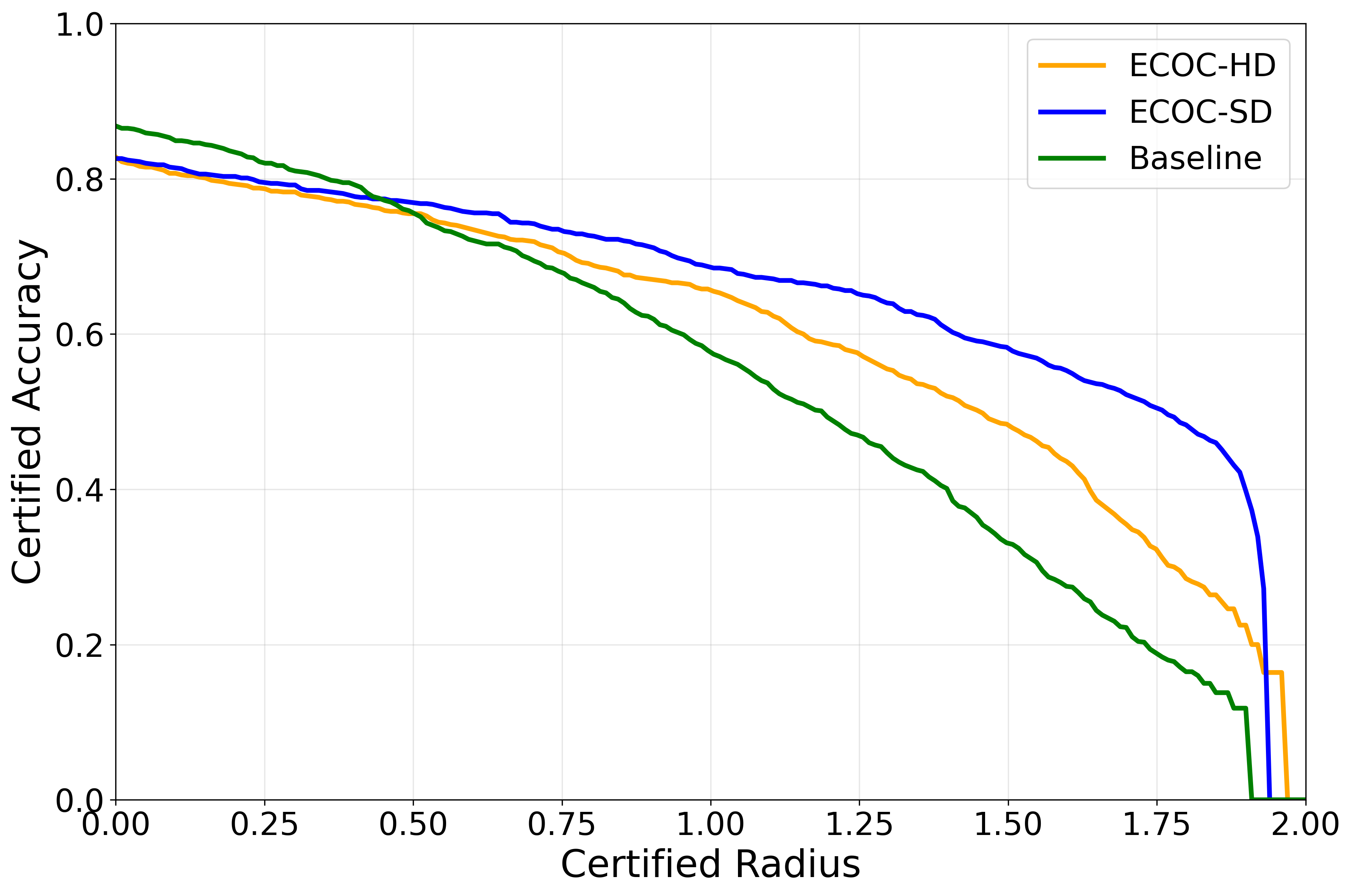}}
  \end{subcaptionbox}

  \caption{FMNIST ResNet-50 Results.}
  \label{fig:fashion_mnist_resnet50_results}
\end{figure}

\begin{figure}[htbp]
  \centering
  \begin{subcaptionbox}{$code=16$, $\sigma=0.1$\label{fig:cifar10_r50_img1}}[0.32\textwidth]
    {\includegraphics[width=\linewidth]{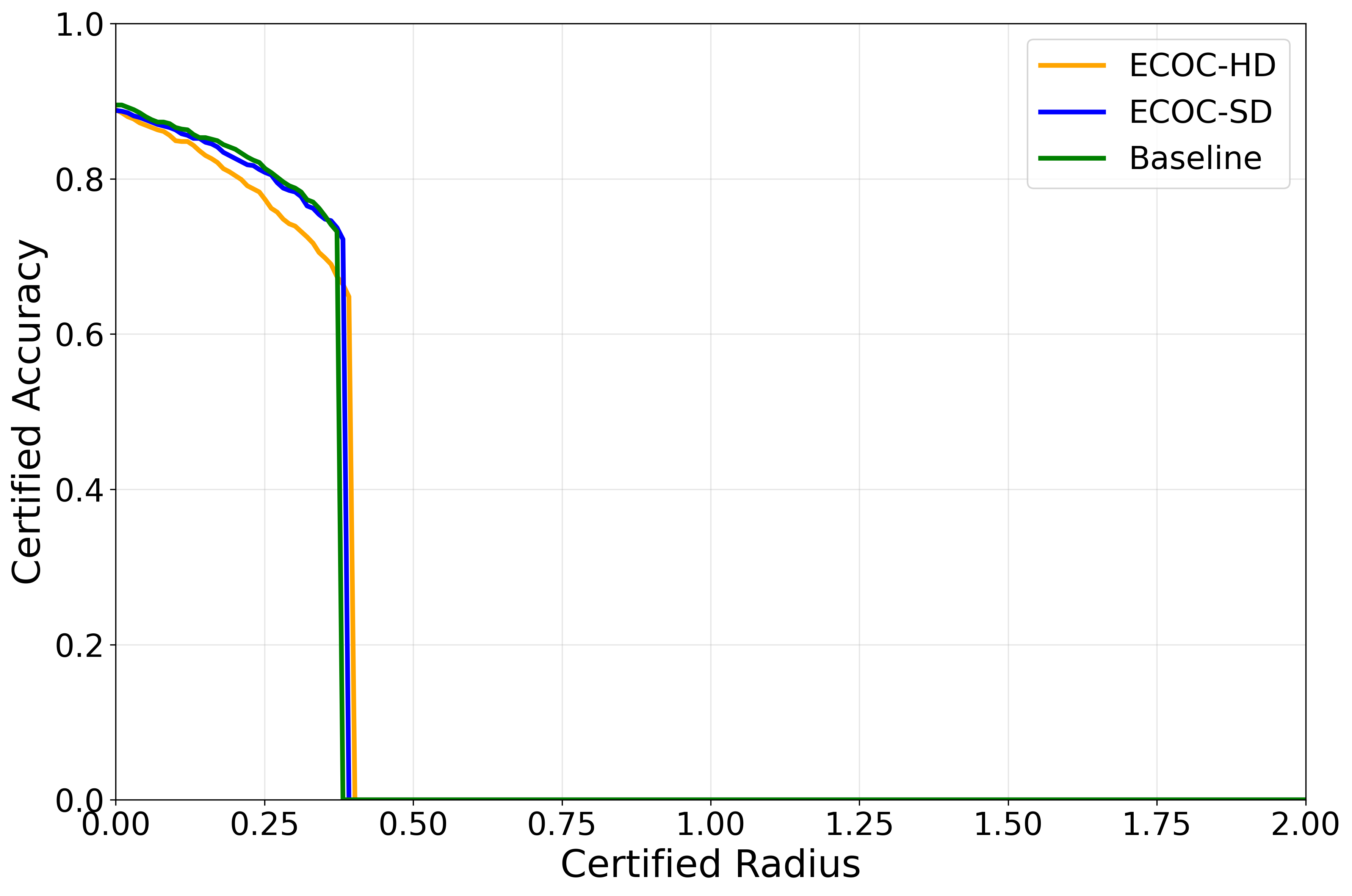}}
  \end{subcaptionbox}
  \hfill
  \begin{subcaptionbox}{$code=16$, $\sigma=0.3$\label{fig:cifar10_r50_img2}}[0.32\textwidth]
    {\includegraphics[width=\linewidth]{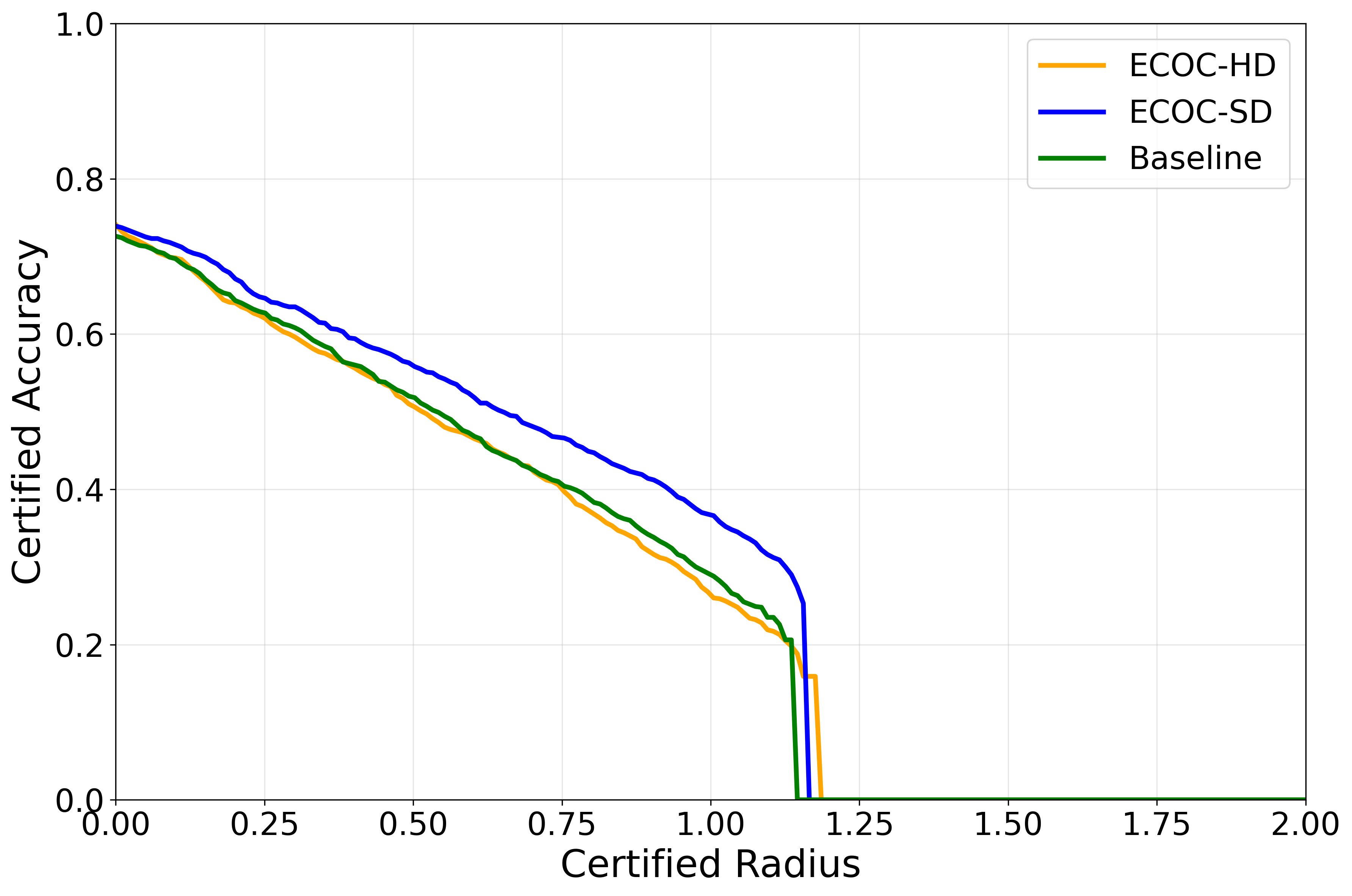}}
  \end{subcaptionbox}
  \hfill
  \begin{subcaptionbox}{$code=16$, $\sigma=0.5$\label{fig:cifar10_r50_img3}}[0.32\textwidth]
    {\includegraphics[width=\linewidth]{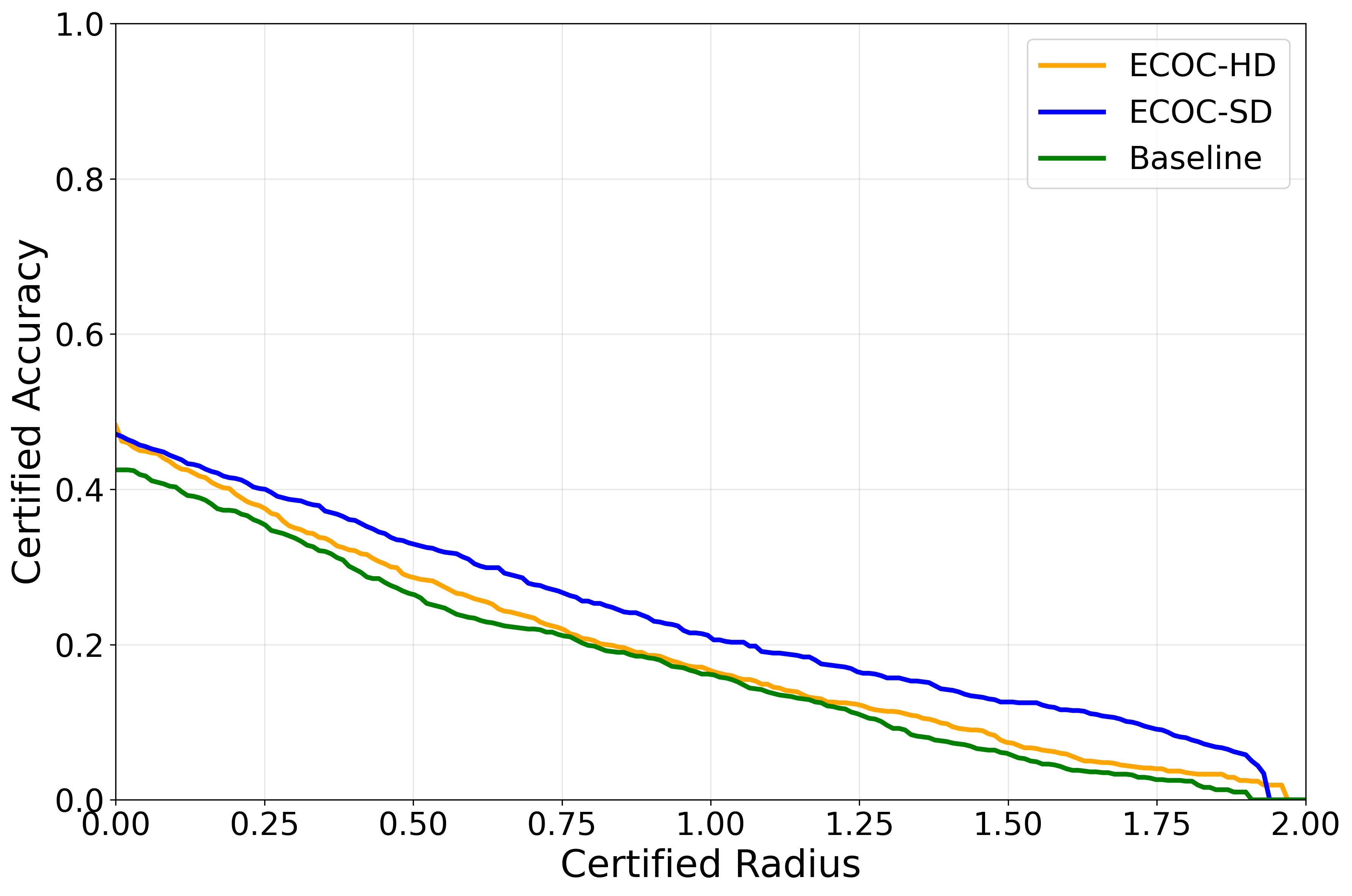}}
  \end{subcaptionbox}

  \vspace{1em} 

  \begin{subcaptionbox}{$code=32$, $\sigma=0.1$\label{fig:cifar10_r50_img4}}[0.32\textwidth]
    {\includegraphics[width=\linewidth]{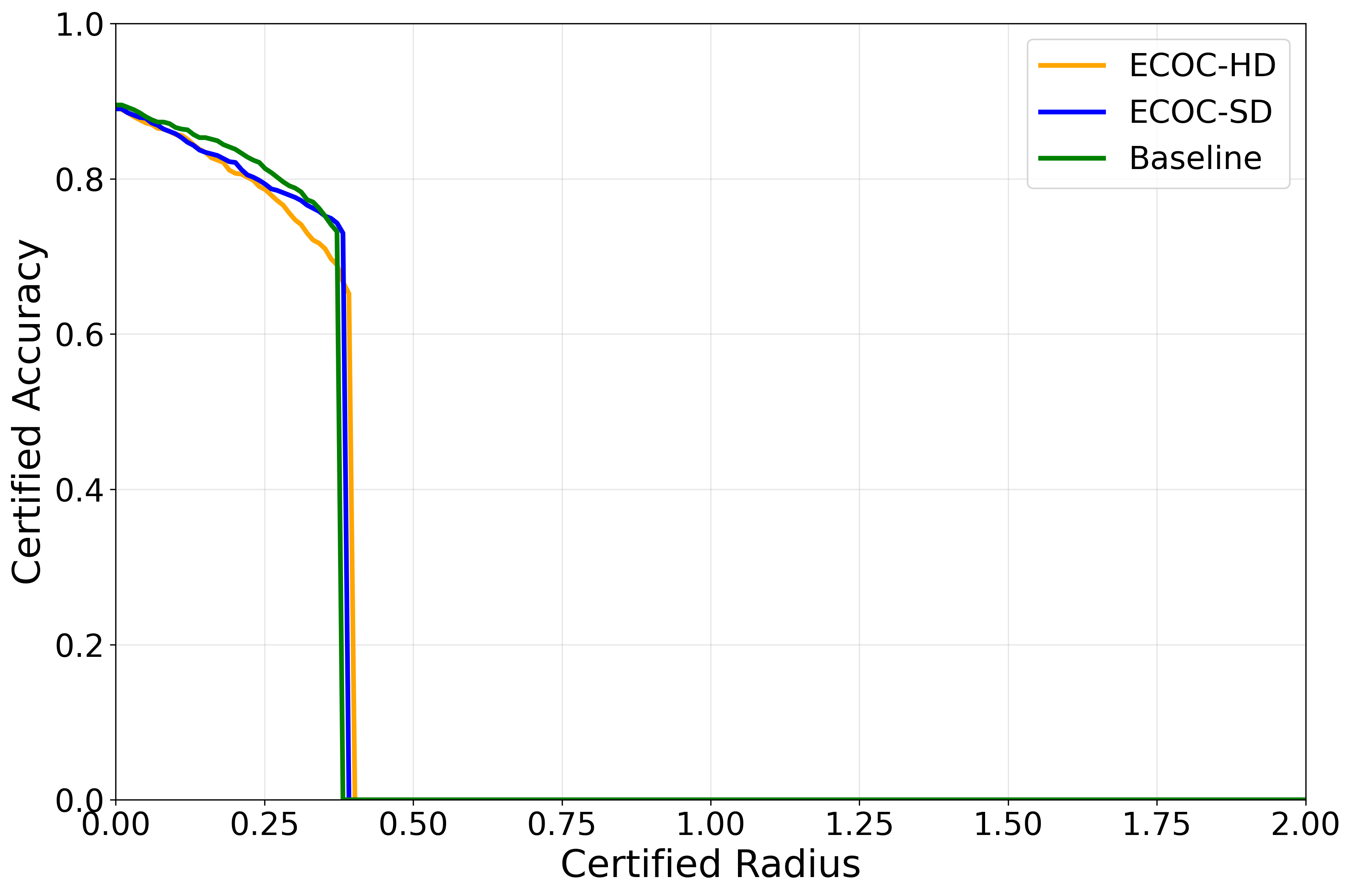}}
  \end{subcaptionbox}
  \hfill
  \begin{subcaptionbox}{$code=32$, $\sigma=0.3$\label{fig:cifar10_r50_img5}}[0.32\textwidth]
    {\includegraphics[width=\linewidth]{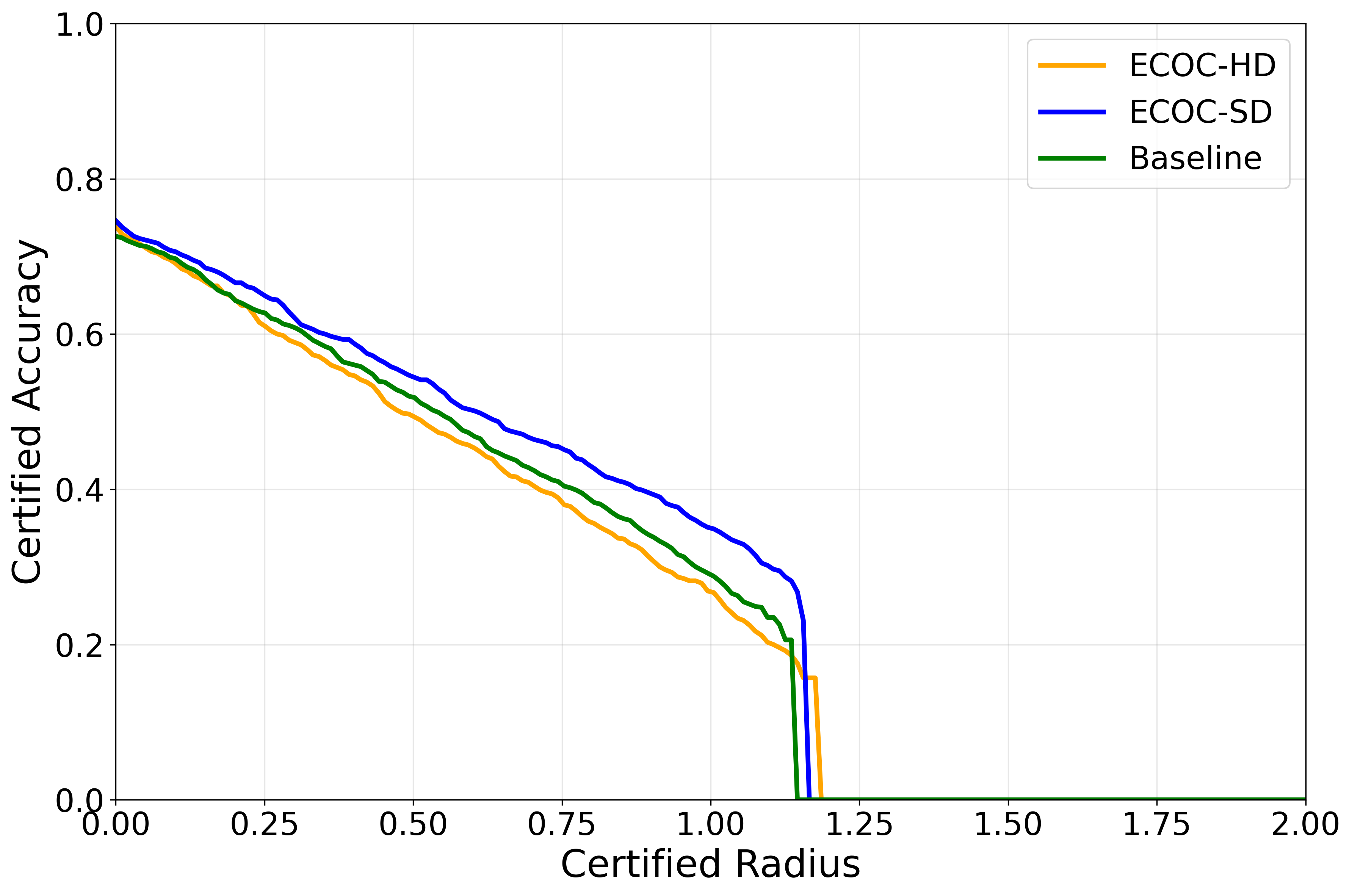}}
  \end{subcaptionbox}
  \hfill
  \begin{subcaptionbox}{$code=32$, $\sigma=0.5$\label{fig:cifar10_r50_img6}}[0.32\textwidth]
    {\includegraphics[width=\linewidth]{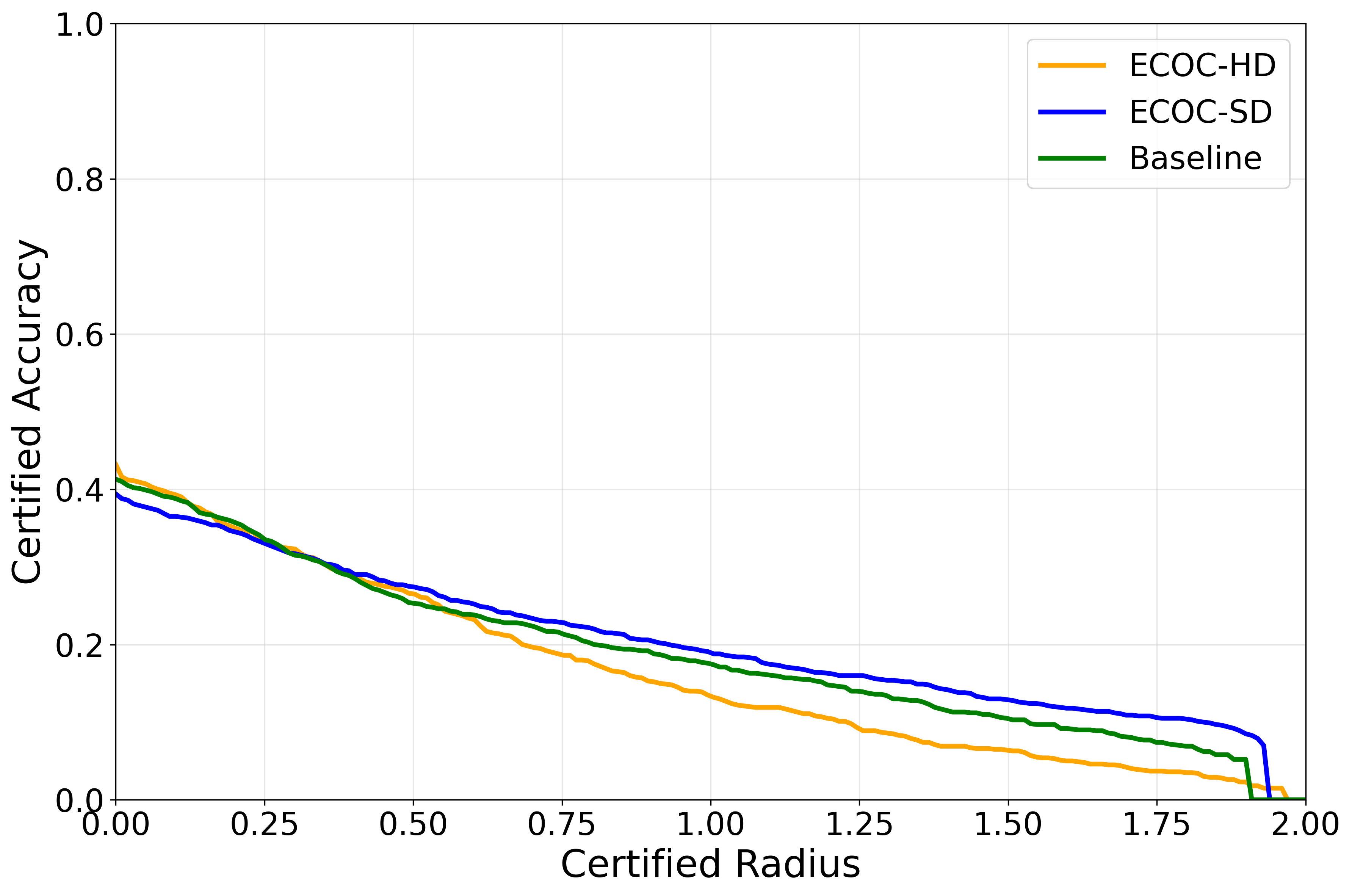}}
  \end{subcaptionbox}

  \vspace{1em}

  \begin{subcaptionbox}{$code=64$, $\sigma=0.1$\label{fig:cifar10_r50_img7}}[0.32\textwidth]
    {\includegraphics[width=\linewidth]{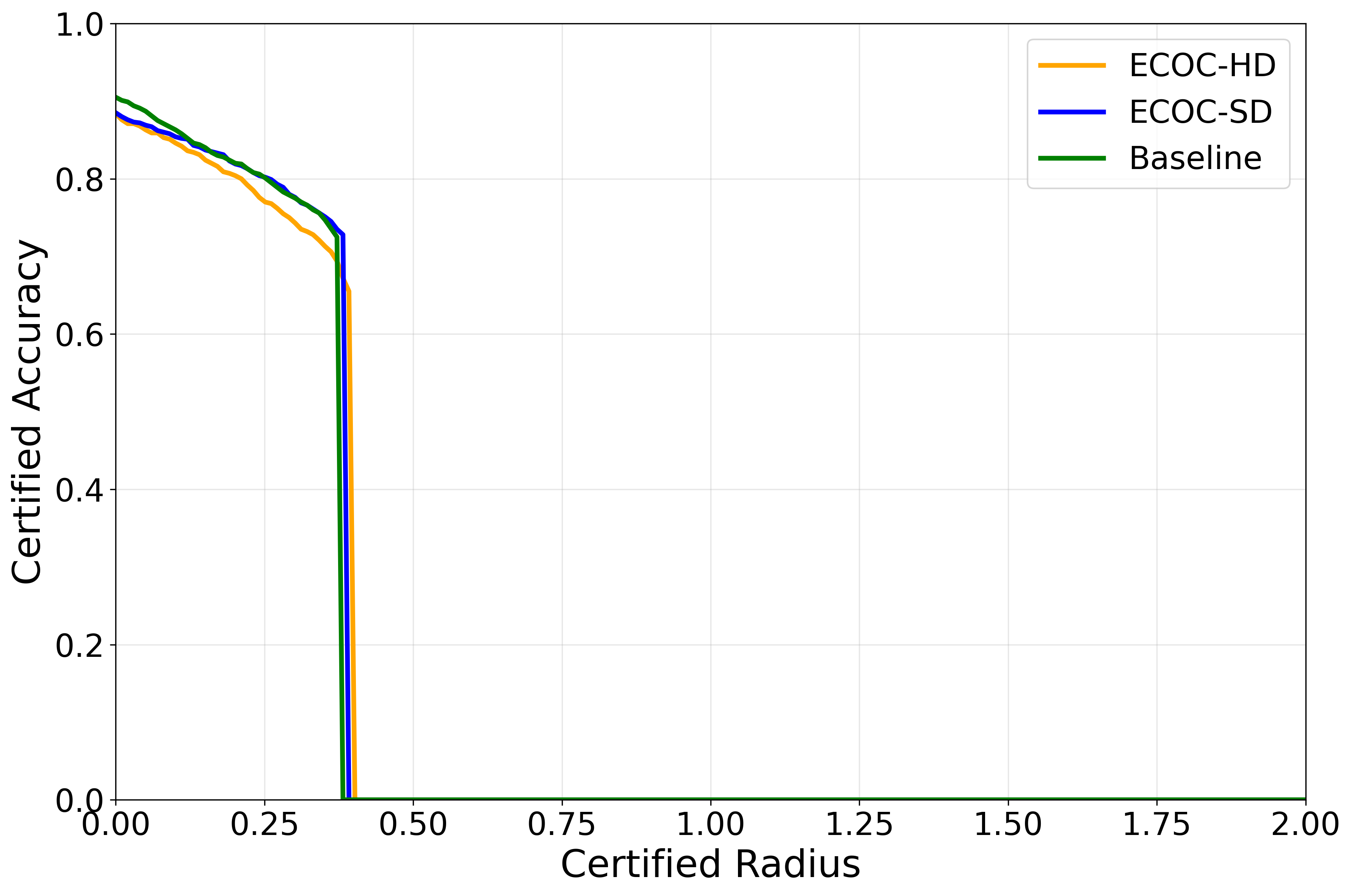}}
  \end{subcaptionbox}
  \hfill
  \begin{subcaptionbox}{$code=64$, $\sigma=0.3$\label{fig:cifar10_r50_img8}}[0.32\textwidth]
    {\includegraphics[width=\linewidth]{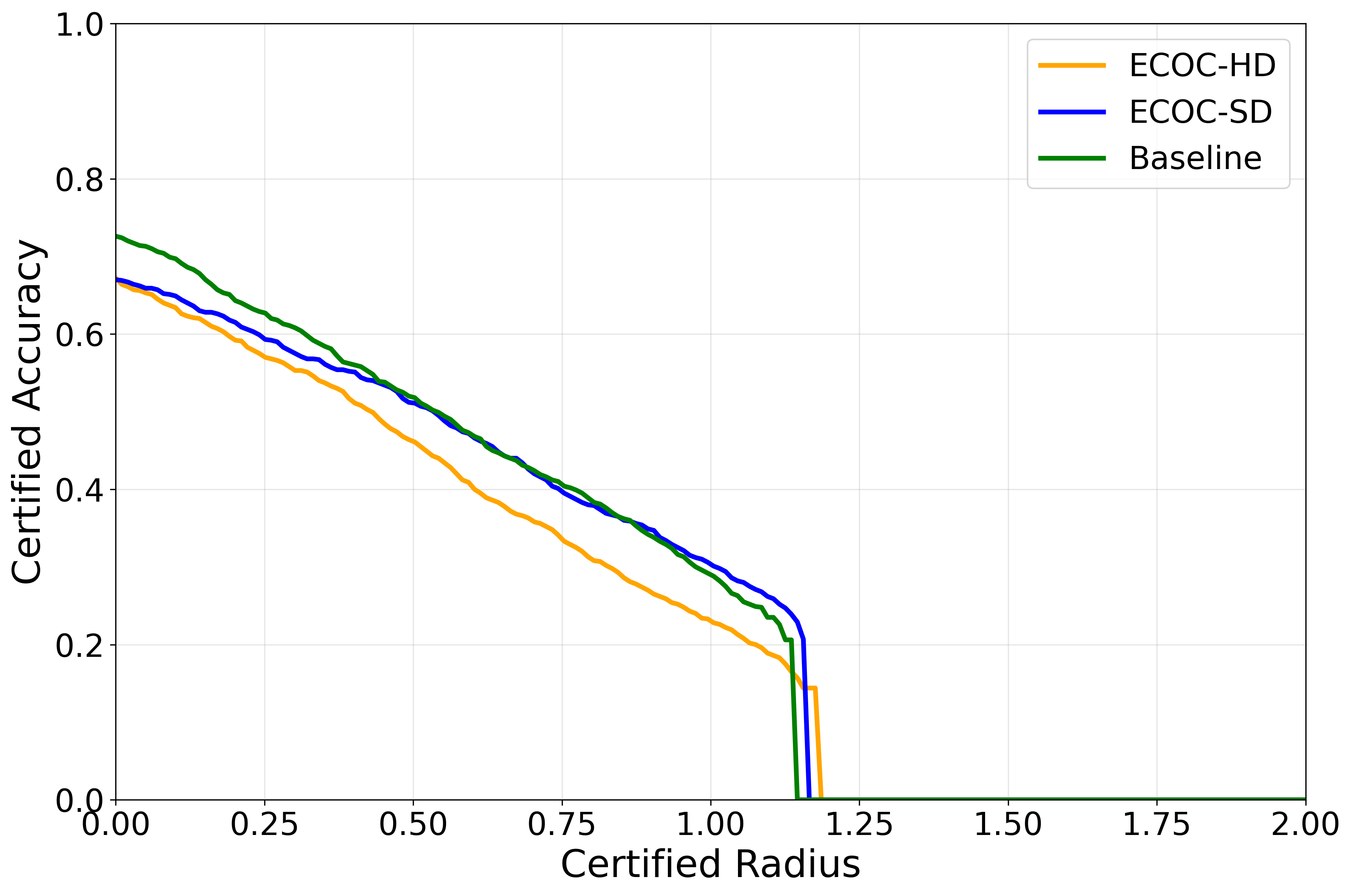}}
  \end{subcaptionbox}
  \hfill
  \begin{subcaptionbox}{$code=64$, $\sigma=0.5$\label{fig:cifar10_r50_img9}}[0.32\textwidth]
    {\includegraphics[width=\linewidth]{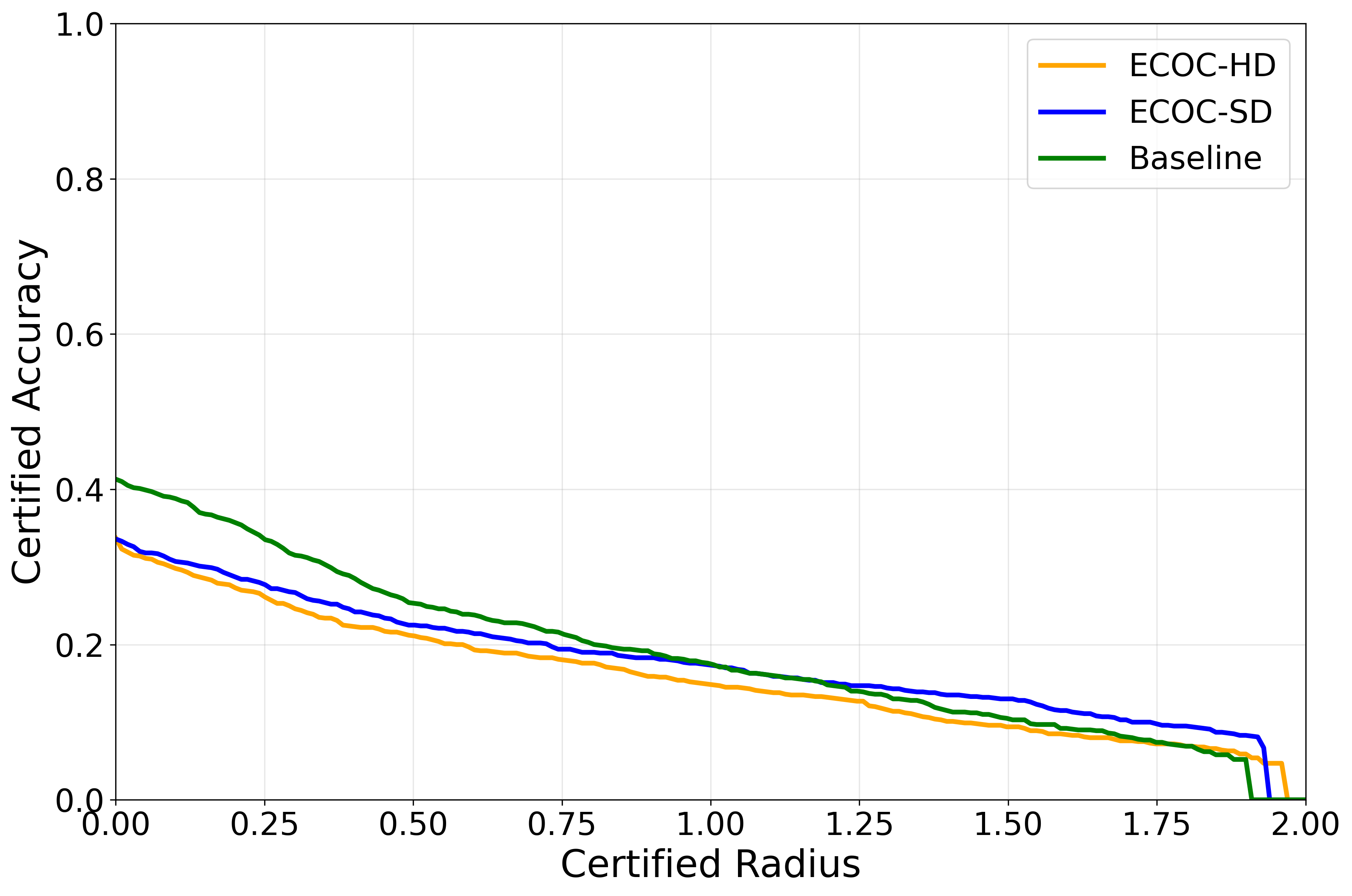}}
  \end{subcaptionbox}

  \caption{CIFAR-10 ResNet-50 Results.}
  \label{fig:cifar10_resnet50_results}
\end{figure}

\end{document}